\documentclass{article}

\usepackage{microtype}
\usepackage{graphicx}
\usepackage{subfigure}
\usepackage{booktabs} 
\usepackage{longtable} 
\usepackage{multirow}  
\usepackage{pdflscape} 

\usepackage{hyperref}

\usepackage[accepted]{lxai}

\usepackage{amsmath}
\usepackage{amssymb}
\usepackage{mathtools}
\usepackage{amsthm}

\usepackage[capitalize,noabbrev]{cleveref}

\theoremstyle{plain}

\theoremstyle{definition}

\theoremstyle{remark}

\usepackage[textsize=tiny]{todonotes}

\icmltitlerunning{SlumMapVisionBR: A Dataset for Mapping Slums with Medium-Resolution Satellite Imagery}

\begin{document}

\twocolumn[
\icmltitle{SlumMapVisionBR: A Dataset for Mapping Slums with Medium-Resolution Satellite Imagery}



\icmlsetsymbol{equal}{*}

\begin{icmlauthorlist}
\icmlauthor{Agatha Mattos}{ucd}
\icmlauthor{Michela Bertolotto}{ucd}
\icmlauthor{Gavin McArdle}{ucd}
\end{icmlauthorlist}

\icmlaffiliation{ucd}{School of Computer Science, University College Dublin, Dublin, Ireland}

\icmlcorrespondingauthor{Gavin McArdle}{gavin.mcardle@ucd.ie}
\icmlcorrespondingauthor{Michela Bertolotto}{michela.bertolotto@ucd.ie}

\icmlkeywords{Machine Learning, ICML}

\vskip 0.3in
]



\printAffiliationsAndNotice{} 

\begin{abstract}
In this paper, we introduce SlumMapVisionBR, a new dataset composed of freely available medium-resolution images of over one hundred municipalities in Brazil and ground-truth data with slum areas for each location. To allow comparison with future studies, we benchmark this dataset utilising two machine learning methods: multispectral data paired with a random forest classifier and deep learning convolutional neural networks. We report our results using common metrics in slum mapping: accuracy and mean Intersection over Union. Our experiments show that deep learning performs better, on average, than multispectral data classification when both are evaluated using the same experimental setting. The average accuracy and mean Intersection over Union are 0.89 and 0.47 for the deep learning method, and 0.77 and 0.42 for multispectral data classification. Our dataset is available at \href{https://zenodo.org/records/10073355}{https://zenodo.org/records/10073355} and our code is available at \href{https://github.com/ml-labs-crt/SlumMapVisionBR/}{https://github.com/ml-labs-crt/SlumMapVisionBR/}.  

\end{abstract}

\section{Introduction}
\label{sec_intro}

The United Nations Habitat estimates that over one billion people live in slums around the world; however, these numbers may not accurately reflect the reality of people living in these communities, as slums are often invisible in official statistics \cite{habitatTrackingProgressInclusive2018} and data is not kept up to date \cite{mahabirCriticalReviewHigh2018}. Knowing the location of slums and the population living in these communities is essential to improve the livelihoods of slum dwellers and to monitor Goal 11.1 of the Sustainable Development Goals. This goal states that adequate, safe, and affordable housing should be accessible for all and that slums should be upgraded by 2030 \cite{unitednationsTransformingOurWorld2015}.\par
In this scenario, passive forms of data collection such as satellite imagery could be beneficial \cite{burkeUsingSatelliteImagery2021}, as they can address under-reporting affordably and provide information between censuses. Yet, there are challenges in mapping slums using imagery. The boundaries between slums and non-slum areas can be fuzzy, and there may not be any clear visual distinction between them. Slums have high ``intraurban'' variability, so even within the same city, slums can have different morphological features \cite{starkSatelliteBasedMappingUrban2020}. Another challenge comes with the many differing definitions of what constitutes a slum \cite{lilfordBecauseSpaceMatters2019} and the interurban variability of slums, as this may cause machine learning models to not transfer well between locations; that is, models trained in one city may not work well in a different location. \par
Despite these challenges, many researchers investigate mapping slums with satellite imagery \cite{kufferSlumsSpace152016}; however, a systematic global slum inventory is still non-existent \cite{kochupillaiEarthObservationArtificial2022, kufferSpatialInformationGaps2021}. There are many reasons that hinder the broader application of this research in the real world. Firstly, models developed to date make use of high- or very-high-resolution imagery that is expensive to acquire and process \cite{demattosMappingSlumsMedium2021}. Very-high-resolution refers to images with a resolution/ground sample distance of less than four metres, high-resolution between four and ten metres, and medium-resolution above ten metres. Experiments conducted with high-resolution imagery tend to be small in scale, rarely cover an entire city, and do not provide an accurate estimate of how these models would perform in larger areas, such as a whole country. \par
Secondly, results are reported for diverse locations, using distinct metrics, and for datasets that are not publicly available. In many cases, datasets are manually labelled by researchers through visual inspection, which is not ideal as some of the characteristics of slums cannot be seen in images. Inconsistencies in evaluation standards, datasets, and baselines make it difficult to gauge current best practices \cite{burkeUsingSatelliteImagery2020}. In this work, we address the aforementioned issues. Our contributions are as follows:
\begin{itemize}
    \item Introduce SlumMapVisionBR, a new large-scale, freely available dataset for mapping slums with medium-resolution satellite imagery (Landsat images with 30-metre resolution) that contains data of 116 municipalities in Brazil with ground-truth data collected through census field surveys.  
    \item Benchmark this dataset on commonly used techniques to map slums: multispectral data paired with random forests (pixel-level classification) and semantic segmentation employing deep learning convolutional neural networks.
    \item Provide the code used to generate the dataset and obtain the results discussed in this paper.
\end{itemize}
To the best of our knowledge, our experiments are the largest in terms of area covered ever conducted to detect slums with satellite imagery, and hence are an important step towards evaluating the feasibility of using satellite imagery to detect slums at scale.\par
The remainder of this paper is structured as follows: the next section explains our methodology, Section 3 presents our results, Section 4 discusses them, and Section 5 concludes the paper and makes suggestions for future work.

\section{Methodology}
\label{sec:dataset_experiments}

This paper introduces the SlumMapVisionBR dataset and provides a benchmark for the dataset employing commonly used algorithms to detect slums. In our pipeline, we obtain satellite images with 30-metre resolution using the Landsat API and crop these images using data about slums (slum polygons obtained through census field surveys) and central locations within each municipality. We then develop machine learning models to detect slums in each of the locations in the dataset. Details of the data, pre-processing, models, and evaluation metrics are given below.\par

\subsection{Data}
\label{sec:dataset_experiments_data}
The images that make up the dataset belong to the Landsat 5 TM mission (Collection 2 Level-2) and are obtained using the Landsat API. There are 116 images (rasters), and each corresponds to one municipality in Brazil that contains slums. Each image/raster has seven bands: blue, green, red, near-infrared, thermal infrared, and two short-wave infrared bands. The average size of the rasters is $268 \pm 312$ pixels by $269 \pm 303$ pixels, which is equivalent to an area of approximately $65$ km$^2$.
The slums represent only a small fraction of the total area of the rasters in the SlumMapVisionBR dataset; on average, only $6.5 \pm 7.6\%$ of the pixels in the images are labelled as slum areas. \par

The main sources of freely available satellite imagery include the Sentinel Satellite Missions, sponsored by the European Space Agency (ESA), and the Landsat Missions, provided by the United States Geological Survey (USGS). The Sentinel mission has a higher resolution (ten metres) than the Landsat mission, which provides imagery at resolutions of fifteen and thirty metres. However, the first Sentinel satellite dates from 2014, four years after the ground-truth data are collected, and hence Landsat imagery with a 30-metre resolution is chosen, since it is the only freely available satellite imagery captured during the census collection period and thus aligns with the ground-truth data. \par

\begin{figure}
    \centering
    \includegraphics[width=\columnwidth]{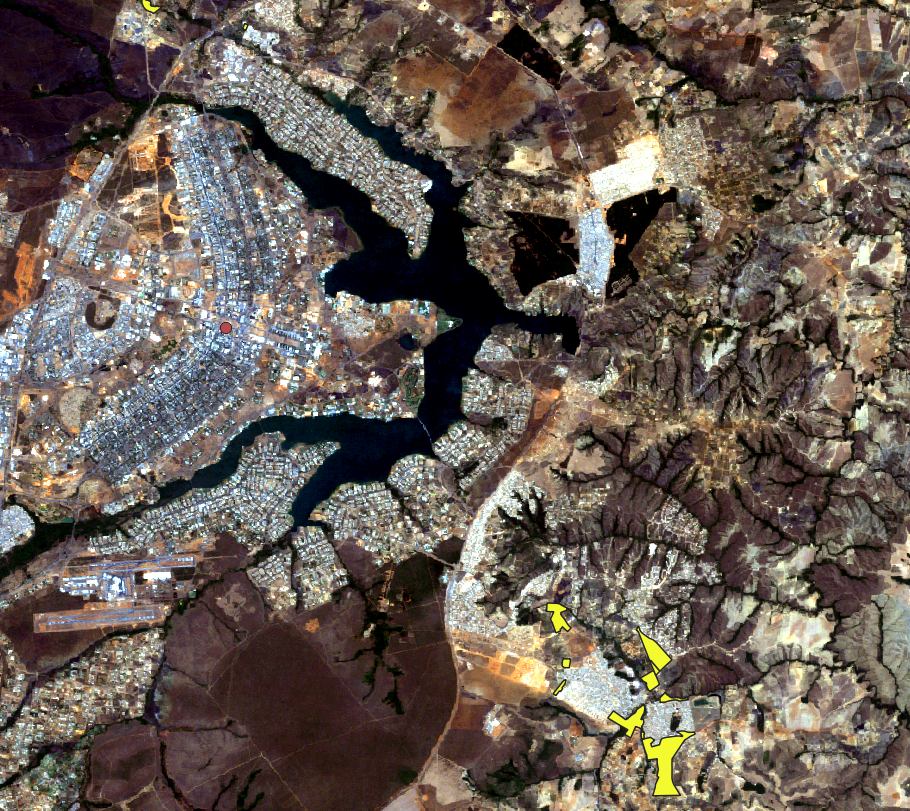}
    \caption{Part of the raster/image of Brasília in SlumMapVisionBR. Areas in yellow are slums, and the central point for the location is indicated by a red dot in the top left-hand corner of the image. Original Landsat rasters are cropped to ensure that the central point (red dot) of each municipality and all slums in that municipality are included in the image that is part of the dataset.}
    \label{fig:part_raster}
\end{figure}
 
Only images with zero cloud cover are downloaded, and no other transformation is applied, as these images are already processed for atmospheric effects. All bands are stacked and cropped using the boundaries of the slums and a central point for each municipality. This ensures that the centre of the municipality is included in the raster, even if slums are only present on the outskirts of the municipality. This central point is obtained by downloading an auxiliary dataset provided by the Brazilian Statistics Authority \cite{ibgeLocalidadesIBGE2010}. Refer to Figure \ref{fig:part_raster} for an example of the central location and raster of the municipality of Brasília.\par
All imagery is captured during the period of the 2010 Census, between August and October of that year, to match the ground-truth data. 
The provenance of the satellite data is available as metadata with the dataset at \href{https://zenodo.org/records/10073355}{https://zenodo.org/records/10073355}.

\begin{figure}
  \centering
  \includegraphics[width=\columnwidth]{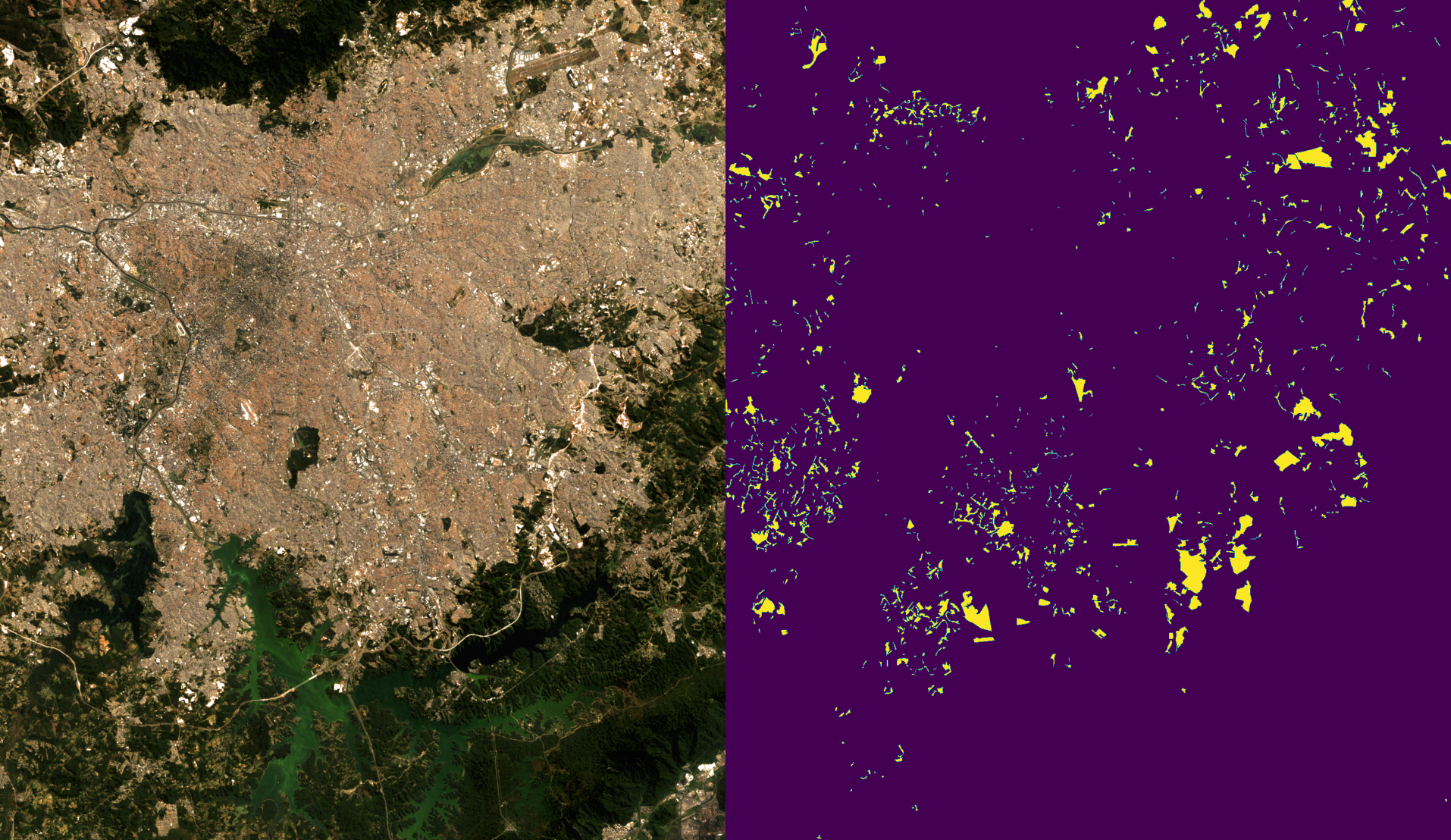}
  \caption{\textbf{Left:} Landsat image with thirty-metre resolution of São Paulo, Brazil. \textbf{Right:} Ground Truth/Reference Map for the same location. The yellow polygons are annotated as slum areas and used as ground truth in the supervised model.}
\label{fig:sao_paulo_merged}
\end{figure}

\textbf{Ground-truth data:} The ground truth is composed of images (masks) with the same dimensions as the images described above, but annotated with zero and one labels representing the binary classification of non-slum areas and slum areas. The masks are generated by processing shapefiles (obtained from \cite{ibgeAglomeradosSubnormais2010}) containing the locations of the slums. The data are made available as part of the Brazilian Census of 2010, and field surveys obtain the geographical locations of slums. For an area to be labelled as a slum, over half of the dwellings have to meet the following conditions: lack of tenure of the land, either presently or until recently, and at least one of the following: non-standard housing, non-standard access to the dwelling, or lack of access to public services such as water, sanitation, waste collection, or electricity. 
Figure \ref{fig:sao_paulo_merged} shows a visualisation of the RGB (red, green, and blue) bands of the original imagery (outlier pixels are clipped) and the ground-truth data of one of the largest locations in our dataset. A visualisation of the RGB bands of all 116 locations is available in Appendix \ref{appendix}. \par

\subsection{Data Pre-Processing and Modelling}
\label{data-preprocessing-modelling}
As mentioned previously, in addition to introducing a new dataset, we also benchmark the dataset with models commonly used to detect slums: multispectral data classification with random forests and semantic segmentation with convolutional neural networks (deep learning). Firstly, rasters are evaluated in terms of raster size (dimensions) and percentage of slums on each side of the image. Secondly, rasters are divided into one of three groups depending on their dimensions and the presence or absence of slums on each side of the raster. Different methods and sampling strategies are applied to each group of rasters, as we explain in the next section. Thirdly, models are trained for each location. Lastly, results are reported using metrics commonly employed in slum mapping.

\textbf{Split of the Data:} As mentioned, the locations are divided into groups depending on the size of the raster and the location of slums in the image. In particular, the percentage of slum pixels on each side of the imagery is computed, as well as the general dimensions of the raster. In the first group, with 84 locations, rasters are either small or slums are highly concentrated on only one side of the imagery (visualisations in Appendix \ref{appendix} -- Section \ref{vis-84-locations}). This group is evaluated using multispectral data classification with random forests. Pixels are selected for training/testing using random sampling (MS + RF + Random Sampling) because, due to the small size of the rasters and the distribution of slums within the raster, it would not be possible to train models with half of the image and test the model with the other half. Similarly to \citet{gram-hansenMappingInformalSettlements2019}, pixels are randomly sampled from the whole imagery for training and testing. However, in our case, 50\% of the pixels are used for training and the remainder for testing (as opposed to 80\% for training as in \citet{gram-hansenMappingInformalSettlements2019}'s work). It is desirable to train models with less labelled data \cite{leonitaMachineLearningBasedSlum2018}, and for that reason, a smaller percentage of the total data is used for training in our experiment.\par
In the second group, with 28 locations, rasters have slums on both sides of the image (Appendix \ref{appendix} -- Section \ref{vis-28-locations}). In this group, we test two approaches.
In the first one, pixels are randomly selected from the image (MS + RF + Random Sampling)---the same method as described above for the group with 84 locations---and in the second approach, one half of the image is used for training and the other half for testing (MS + RF + Geographical Sampling). It is usual in the remote sensing literature to subdivide a large raster into grids and sample tiles for training, validation, and testing from these larger grids \cite{starkSatelliteBasedMappingUrban2020,wangWeaklySupervisedDeep2020}. However, due to the dimensions of the rasters in the SlumMapVisionBR dataset, which are less than 300 by 300 pixels on average (Section \ref{sec:dataset_experiments_data}), half of the image is used for training and half for testing. This process is repeated for both halves, resulting in two models per location. \par
The third group includes four locations: São Paulo, Brasília, Cuiabá, and Belo Horizonte (Appendix \ref{appendix} -- Section \ref{vis-capitals}). These locations are state capitals in Brazil and the country's capital. Due to their large dimensions and the presence of a significant amount of slums, they can be evaluated with the two methods described above (MS + RF + Random Sampling and MS + RF + Geographical Sampling) and also with convolutional neural networks, an approach that requires more training data than MS + RF. As we discuss below, even for these larger locations, data augmentation techniques are needed to ensure there is enough data per location for training the deep learning models. \par
 
The models are trained as a binary classification task in which the minority class is the slum class. Each model is trained for each location using only data available for that location. In the case of convolutional neural networks, the rasters are cut into patches/tiles with dimensions of 64 by 64 pixels, which are appropriate considering the extent of the rasters. \par

\textbf{Multispectral data classification with Random Forests (MS + RF):} This method involves training a classifier with the absolute values of the pixels in each band of the image/raster to perform a pixel-wise classification. The seven bands available for Landsat 5 imagery (blue, green, red, near-infrared, thermal infrared, and two short-wave infrared bands with different wavelengths) are used.
Features are paired with a random forest algorithm with 100 trees and class weight set to `balanced' to account for the imbalance in the dataset. The choice of the classifier is based on results obtained by \cite{matariraTextureAnalysisApproaches2022}. To avoid overfitting, a grid search finds the optimal value for the minimum samples per leaf parameter. Also, given the imbalance in the dataset, the scoring metric for the grid search is set to `Jaccard' so that despite the imbalance in the dataset, the best parameters for the random forest would give equal importance to correctly classifying slums and non-slums.  \par

\textbf{Convolutional Neural Networks:} The semantic segmentation (classification at pixel level) uses a U-Net architecture with an EfficientNetB3 encoder and ImageNet pre-trained weights. The model architecture is chosen because it allows patches with the dimension of our patches/tiles (64 by 64 pixels). The models are trained using TensorFlow and the Segmentation Models package. \par
The network is adapted to seven bands by duplicating the pre-trained weights of the RGB (red, green, and blue) bands for the other four bands. Half of the image is used for training and validation and half for testing (geographical sampling). Considering only the half of the image used for training and validation, 50\% of the tiles are used for training and 50\% for validation. Training data is augmented by randomly cutting 100 tiles from the half of the image used for training and validation, with 10\% of these tiles set to contain slums. Tiles/patches are further augmented with a random flip to help prevent overfitting. Other parameters are set as follows: a learning rate of 0.001, as this is the TensorFlow default parameter and appropriate in many cases. We use the AdamW optimiser with a weight decay of 0.5, which is tested as a strategy to overcome overfitting. The batch size is set to 8, and epochs are set to 100 with an early stopping patience of 20 epochs to minimise wasting computational resources. The batch size remains low due to the reduced number of tiles available for training. The loss function used to train the model is a sum of dice loss plus focal loss, as it is recommended in highly imbalanced problems such as classification in the SlumMapVisionBR dataset where, on average, only 6\% of the pixels are slums (positive class).\par

\subsection{Evaluation Metrics}

The results are compared using accuracy, the most common metric used to measure results in slum classification, and Intersection over Union (IoU), recommended when significant imbalances in the data exist. Due to the large number of locations, we present the average results for each location. 
When treating the problem of slum mapping as a binary problem---that is, assigning all other possible classes (vegetation, water, formal buildings) as non-slums---accuracy can be expressed as in Equation \ref{exp:accuracy}. \(TP\), \(FP\), \(TN\), and \(FN\) stand for true positive, false positive, true negative, and false negative, respectively.
The mathematical expressions for the evaluation metrics can be found below: 

   \begin{equation} 
   \label{exp:accuracy}
   Accuracy_{binary}= \frac{TP+TN}{TP+TN+FP+FN}
   \end{equation}
   
   \begin{equation} 
   \label{exp:IOU_binary}
   IoU_{binary}= \frac{TP}{(TP+FP+FN)}
   \end{equation}

The mean Intersection over Union (mIoU) takes the average across all classes present in the imagery:

   \begin{equation} 
   \label{exp:mIOU}
   mIoU= \frac{1}{n_{cl}}\sum_{i}\frac{n_{ii}}{t_{i}+\sum_{j}n_{ji}-n_{ii}}
   \end{equation}
\par
Where \(n_{cl}\) is the number of classes, \(n_{ii}\) is the number of pixels of class \(i\) predicted to belong to class \(i\), \(t_{i}\) is the total number of pixels of class \(i\), and \(n_{ji}\) is the number of pixels of class \(j\) predicted to belong to class \(i\). In our case, there are two classes: slums and non-slums. \par

\section{Results}

\begin{table*}
\centering
\resizebox{\textwidth}{!}{%
\begin{tabular}{cccccc}
\#   locations &
  Method &
  \begin{tabular}[c]{@{}c@{}}Average\\  Accuracy\end{tabular} &
  \begin{tabular}[c]{@{}c@{}}Average \\ IoU Non-slum\end{tabular} &
  \begin{tabular}[c]{@{}c@{}}Average \\ IoU Slum\end{tabular} &
  \begin{tabular}[c]{@{}c@{}}Average \\ mIoU\end{tabular} \\
\hline
84                  & \begin{tabular}[c]{@{}c@{}}MS + RF \\ with random sampling\end{tabular}                & 0.92±0.07 & 0.92±0.08 & 0.25±0.16 & 0.58±0.07 \\
\hline
\multirow{2}{*}{28} & \begin{tabular}[c]{@{}c@{}}MS + RF \\ with random sampling\end{tabular}                & 0.9±0.05  & 0.89±0.05 & 0.23±0.12 & 0.56±0.06 \\
                    & \begin{tabular}[c]{@{}c@{}}MS + RF \\ with geographical sampling\end{tabular}          & 0.74±0.15 & 0.73±0.17 & 0.09±0.05 & 0.41±0.08 \\
\hline
\multirow{3}{*}{4}  & \begin{tabular}[c]{@{}c@{}}MS + RF \\ with random sampling\end{tabular}                & 0.94±0.04 & 0.94±0.05 & 0.2±0.1   & 0.57±0.04 \\
                    & \begin{tabular}[c]{@{}c@{}}MS + RF \\ with geographical sampling\end{tabular}          & 0.77±0.18 & 0.76±0.19 & 0.07±0.05 & 0.42±0.08 \\
                    & \begin{tabular}[c]{@{}c@{}}Convolutional Neural Networks \\ with geographical sampling\end{tabular} & 0.89±0.11 & 0.89±0.12 & 0.06±0.04 & 0.47±0.06 \\
                    \hline
\end{tabular}%
}
\caption{Results for 1) multispectral data classification with random forests (MS + RF) with random sampling of pixels for training; 2) MS + RF with geographical sampling - half of the image used for training and the other half for testing; 3) convolutional neural networks with geographical sampling. The average is calculated considering the number of locations in which each method is tested. Accuracy, Intersection over Union (IoU), and mean Intersection over Union (mIoU) are shown.}
\label{tab:results_benchmark_new}
\end{table*}

As mentioned in the introduction, along with our dataset, we benchmark the SlumMapVisionBR dataset with two models commonly used to detect slums: multispectral data classification with random forests (MS + RF) and semantic segmentation with convolutional neural networks. As discussed in Section \ref{data-preprocessing-modelling}, we analyse different methods depending on the size of the raster/image and the location of slums within the image. All 116 locations are evaluated with MS + RF with random sampling of pixels for training, 32 locations are analysed with MS + RF and using half of the imagery for training (geographical sampling), and four locations, capitals, with convolutional neural networks (geographical sampling). In Table \ref{tab:results_benchmark_new}, we show the average results and standard deviation for each group of locations organised by the methods and in Appendix \ref{appendix}, we show disaggregated results for each method and location (Section \ref{appendix-results}) and the visualisation of the predictions made by the models for all locations (Section \ref{appendix-vis}). 
\par

Our results show that MS + RF with random sampling has the highest average accuracy and average mean Intersection over Union (mIoU) compared to other methods and performs equally well across all groups. The average accuracy is 0.92, 0.9 and 0.94 for the 84-location, 28-location and 4-location (capital) groups, respectively. The average mean Intersection over Union is 0.58, 0.56 and 0.57 for the same groups. However, the same method (MS + RF) yields lower average accuracy and mean Intersection over Union when training data is geographically isolated from the testing data. The average accuracy in this case is 0.74 and 0.77 for the 28-location and capital groups, respectively. The average mean Intersection over Union for the same groups is 0.41 and 0.42, respectively. \par

\begin{figure}
\centering\includegraphics[width=1\linewidth]{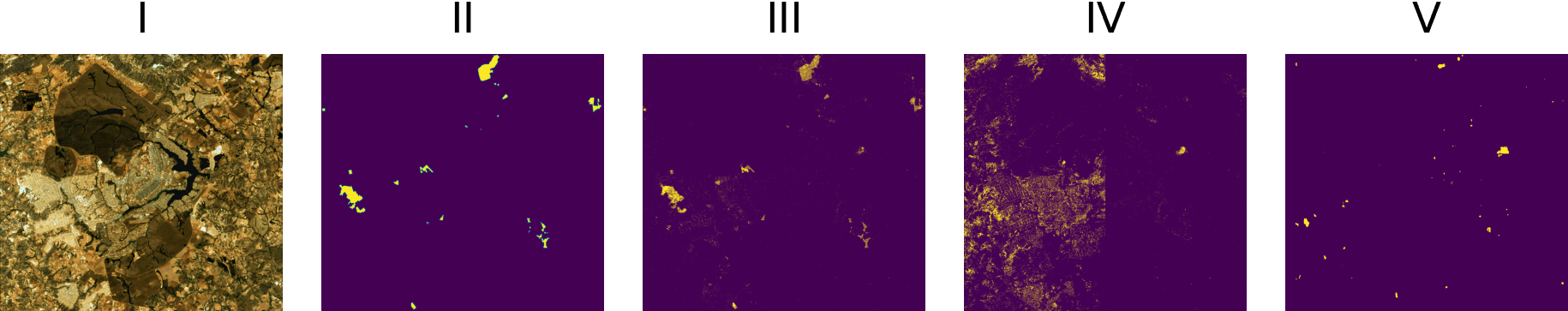}
\caption{Results for Brasília, DF (5300108). \textbf{I}: Visualisation of the RGB (red, green and blue) bands of the original imagery (outlier pixels are clipped). \textbf{II}: Ground truth \textbf{III}: Multispectral data classification with random sampling \textbf{IV}: Multispectral data classification with geographical sampling. Models are trained with half of the imagery and tested on the other half. This process is repeated for each half. \textbf{V}: Convolutional neural networks use geographical sampling with a methodology similar to IV.}
\label{fig:capital_brasilia}
\end{figure}

\begin{figure}
\centering
    \includegraphics[width=1\linewidth]{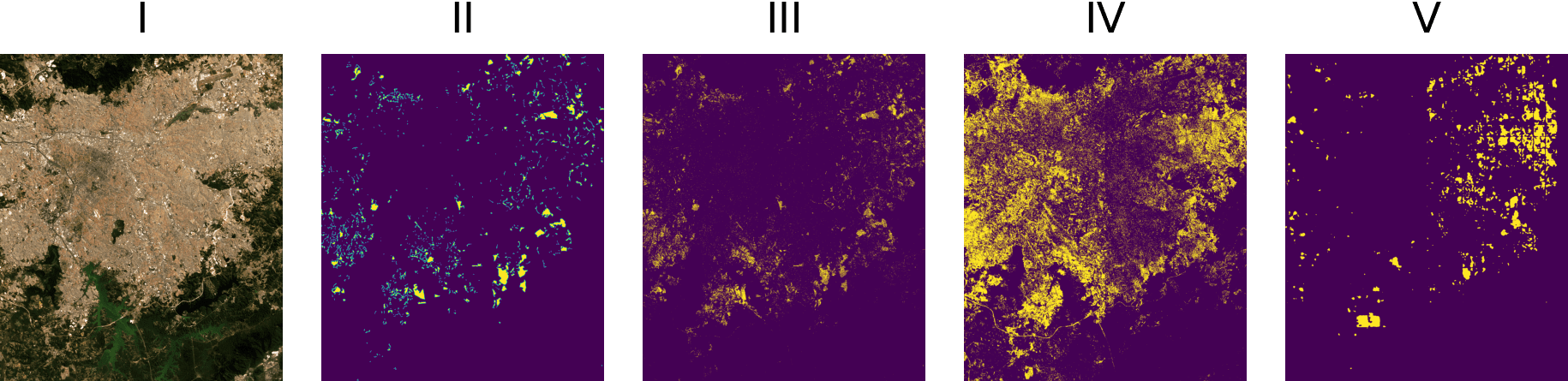}
    \caption{Results for São Paulo, SP (3550308).}
\label{fig:capital_saopaulo}
\end{figure}

Figures \ref{fig:capital_brasilia} and \ref{fig:capital_saopaulo} illustrate these results. Image III shows MS + RF with random sampling, and image IV shows MS + RF with geographical sampling. As can be seen, due to the different percentages of slums in each location and ``intraurban'' variability, models trained on each half perform differently. 

\begin{table*}
\centering
\resizebox{0.8\textwidth}{!}{%
\begin{tabular}{ccccccc}
\begin{tabular}[c]{@{}c@{}}Municipality\\ Code\end{tabular} &
  \begin{tabular}[c]{@{}c@{}}Municipality Name\\ (NM\_MUNICIP)\end{tabular} &
  \begin{tabular}[c]{@{}c@{}}Training \\ set\end{tabular} &
  Accuracy &
  \begin{tabular}[c]{@{}c@{}}IoU \\ Non-slums\end{tabular} &
  \begin{tabular}[c]{@{}c@{}}IoU \\ Slums\end{tabular} &
  mIoU \\
\hline
3106200 & Belo Horizonte & Right & 0.89 & 0.89 & 0.1  & 0.49 \\
3106200 & Belo Horizonte & Left  & 0.96 & 0.96 & 0.04 & 0.5  \\
5300108 & Brasília       & Right & 0.99 & 0.99 & 0.0  & 0.49 \\
5300108 & Brasília       & Left  & 0.98 & 0.98 & 0.02 & 0.5  \\
5103403 & Cuiabá         & Right & 0.7  & 0.7  & 0.05 & 0.37 \\
5103403 & Cuiabá         & Left  & 0.72 & 0.71 & 0.06 & 0.39 \\
3550308 & São Paulo      & Right & 0.96 & 0.96 & 0.08 & 0.52 \\
3550308 & São Paulo      & Left  & 0.9  & 0.9  & 0.12 & 0.51 \\
\hline
\end{tabular}%
}
\caption{Results obtained with Convolutional Neural Networks.}
\label{tab:cnn_slummapvision}
\end{table*}

In the case of Brasília (Figure \ref{fig:capital_brasilia}) and São Paulo (Figure \ref{fig:capital_saopaulo}), slums are overestimated when models are trained on the right half of the imagery. Interestingly, this phenomenon is attenuated in the case of convolutional neural networks in Brasília and inverted in the case of São Paulo, where convolutional neural networks overestimate slum when the model is trained with the left half of the image. \par

When comparing results where geographical sampling is employed, convolutional neural networks perform better than multispectral data classification in terms of average accuracy and average mean Intersection over Union. In the capitals (4-location group), the average accuracy values are 0.89 and 0.77 for convolutional neural networks and multispectral data classification, respectively. The average mean Intersection over Union is 0.47 and 0.42 for the same methods. MS + RF with geographical sampling has a standard deviation higher than convolutional neural networks. The accuracy standard deviation is 0.18 and 0.11, respectively, and 0.08 and 0.06 for mean Intersection over Union. Hence, a difference in accuracy of 0.12 is observed when comparing results achieved with MS + RF and convolutional neural networks when tested using the same experimental setting.\par

\begin{table*}[h!]
\centering
\resizebox{1\textwidth}{!}{%
\begin{tabular}{cccc|cc|cc|cc}
\multicolumn{2}{c}{\multirow{3}{*}{}} & \multicolumn{2}{c}{Brasília Right} & \multicolumn{2}{c}{Brasília Left} & \multicolumn{2}{c}{São Paulo Right} & \multicolumn{2}{c}{São Paulo Left} \\
\multicolumn{2}{c}{} & \multicolumn{2}{c}{Predicted} & \multicolumn{2}{c}{Predicted} & \multicolumn{2}{c}{Predicted} & \multicolumn{2}{c}{Predicted} \\
\multicolumn{2}{c}{} & Non-slum & Slum & Non-slum & Slum & Non-slum & Slum & Non-slum & Slum \\ \hline
\multirow{2}{*}{\begin{tabular}[c]{@{}c@{}}Ground \\ truth\end{tabular}} &
Non-slum & 1,698,466 & 3,848 & 1,692,950 & 6,536 & 1,163,661 & 16,325 & 1,083,874 & 87,304 \\
                                                                        & Slum    
                                                                        
                                                                        & 18,006    & -     & 20,350    & 484   & 32,056    & 4,470  & 29,856    & 15,478\\
 \hline
\end{tabular}%
}
\caption{Confusion Matrix obtained using Convolutional Neural Networks.}
\label{tab:confusion_cnn}
\end{table*}

To further investigate the performance of convolutional neural networks, the best-performing method when geographical sampling is applied, we detail the results found in each capital in Table \ref{tab:cnn_slummapvision}. As can be seen, accuracies range from 0.7 in Cuiabá to 0.99 in Brasília. However, when it comes to Intersection over Union, values range from 0.0 in the worst-performing location (Brasília Right - model is trained with the right side of the image) to 0.12 in the best-performing location (São Paulo Left - model is trained with the left side of the imagery). \par

Confusion matrices for São Paulo and Brasília are given in Table \ref{tab:confusion_cnn}. From Table \ref{tab:confusion_cnn}, it is possible to observe that the number of false negatives is higher in most cases. For example, in the case of São Paulo Right (model trained with the right side of the image), there are 16,325 false positives and 32,056 false negatives. In Brasília Right, there are 18,006 false negatives but only 3,848 false positives, over four times as many false negatives. This means that the model underestimates the slum areas. As mentioned, visualisations of the model predictions for all 116 locations are available in Appendix \ref{appendix}. In the next section, a discussion of the results is provided.

\section{Discussion}
\label{sec_dataset_discussion}

In this paper, we introduce the SlumMapVisionBR dataset and benchmark it with models commonly used to detect slums: multispectral data classification paired with random forests (MS + RF) and semantic segmentation with convolutional neural networks. Both methods perform classification at the pixel level. 
Individual classification of pixels with MS + RF works best when pixels are randomly selected from the whole imagery (image III in Figures \ref{fig:capital_brasilia} and \ref{fig:capital_saopaulo}). That is likely due to satellite readings being highly correlated in space \cite{wangWeaklySupervisedDeep2020}. If focusing only on results obtained with geographical sampling, then the best results are achieved by the deep learning model (average accuracy of 0.89 and average mIoU of 0.47). This improved performance may be attributed to convolutional neural networks using neighbouring pixels to perform the pixel classification (tiles have a dimension of 64 by 64 pixels).\par
The aggregate accuracies of the six experimental settings range from 0.74 to 0.94, which is positive as it is in line with results found by \cite{burkeUsingSatelliteImagery2021} when using high-resolution imagery. However, as can be observed in the experiments described in this paper, the methodology used to split the data from training and testing can change model performance. For instance, with MS + RF, there is a drop from 0.94 to 0.77 in average accuracy when moving from random sampling to geographical sampling in the capital group of locations. This highlights the importance of working with standard datasets and using the same training and testing data to compare approaches. \par
Slum mapping can be an imbalanced problem, where the minority class is only present in a small fraction of the pixels as the percentage of the slum population can be small compared to the total urban population. The estimated percentage of the urban population living in slums varies from 
0 to 100\% across the globe, in cases where that slum percentage is small, and the percentage of slum pixels in the imagery is also small and hence accuracy may not be a sensible metric as it tends to over-value the always-negative classifier \cite{flachPrecisionRecallGainCurvesPR2015}. Other metrics, such as Intersection over Union, may be more appropriate as they ignore or give less importance to true negatives. \par
In this regard, testing the results on half of the image has the advantage of giving a more realistic performance of how models would perform in the real world where ``intraurban'' variability is present. Testing the model on a large area, half of the image, also allows for a fairer estimate of the performance of the model as it offers the possibility of quantifying the impact of false positives in the metrics. This is especially true in regions like Brazil, where only a small area of the cities contains slums. As mentioned, in the SlumMapVisionBR dataset, the percentage of slums is around 6\%, much lower than that found in \citet{gram-hansenMappingInformalSettlements2019}. In those locations, the proportion of slums ranges from 22\% to 43\%. \par
In comparison with other work found in the literature, the experiments in this paper are the first, to the best of our knowledge, to develop a pipeline to process medium-resolution imagery with deep learning convolutional neural networks for semantic segmentation. Also, our experiments have the advantage of being of a much larger scale, the provenance of the data is given, and there is clarity about the criteria used to label areas as slums. Moreover, the training and testing geographical sampling provides a better indication of how machine learning models to detect slums with satellite imagery would perform if deployed at scale to even larger regions. \par
While deep learning convolutional neural networks perform best, training deep learning models for such an imbalanced dataset comes with challenges: choosing from the many options for hyperparameters and possible augmentation strategies, models being data hungry and requiring more computational resources than traditional machine learning methods such as random forests. For this experiment, a large selection of models, learning rates, regularisation and augmentation strategies are investigated, but they do not produce satisfactory results. Additionally, the same model, augmentation, and hyperparameters do not yield similar results for different locations. For example, in Belo Horizonte Right, the Intersection over Union (IoU) for the slum class is 0.1 and in Belo Horizonte Left, it is 0.04. Similarly, Brasília Right has an Intersection over Union (IoU) for the slum class of 0.0 and 0.02 for Brasília Left. \par
However, the number of false positives is low for Brasília, as can be observed in the confusion matrix (Table \ref{tab:confusion_cnn}), which suggests that despite the low Intersection over Union for the slum class, the model is capable of separating slum from non-slum areas. Still, the low IoU for slums raises doubts on whether these results can be of practical use, something that will depend on stakeholders' needs. \par
Hyperparameter tuning, augmentation and regularisation are active areas of research in deep learning \cite{zhangUnderstandingDeepLearning2021}. We believe future work could focus on investigating the impact of different regularisation and augmentation strategies on the performance of models and the ability to capture the ``intraurban'' and ``interurban'' variability of slums. The hyperparameters and data augmentation presented in our experiments may be a useful starting point for other researchers working with the SlumMapVisionBR data. On the other hand, multispectral data paired with random forests perform worse than image segmentation with convolutional neural networks but has the advantage of requiring less data for training and fewer computational resources. \par
One of the limitations of our work is that our data collection is restricted to areas with zero cloud cover and imagery captured during the census period. Also, some areas in our study are very small. Despite selecting images with zero cloud cover, some locations do seem to contain clouds. Depending on the coordinates of the slum polygons, a black line is created when clipping the rasters to adjust the coordinates. Being a real-world dataset, we believe future work could expand the processing of the data to improve data quality. \par
Another limitation is that all images are from a single country (Brazil). As mentioned previously, most studies on slum mapping employ high-resolution imagery and are small in scale (94\% of studies covered only a city or an even smaller area) \cite{kufferSlumsSpace152016}; we hope that by releasing SlumMapVisionBR other researchers will feel compelled to do the same and that larger and more diverse datasets become available. Also, having a larger dataset to train models will facilitate the assessment of different techniques for mapping slums and, as a result, accelerate the development of a global slum inventory that can be used to keep track of goal 11.1 of the Sustainable Development Goals and ultimately improve the lives of people living in slums across the world. 

\section{Conclusions}

In this paper, we introduce SlumMapVisionBR, a new and larger dataset for training and evaluating methods for mapping slums using satellite imagery. We benchmark this dataset using algorithms commonly used in the slum mapping literature: multispectral data classification with random forests and semantic segmentation using convolutional neural networks. Results are presented in aggregate in this paper and disaggregate in Appendix \ref{appendix}. These experiments are of a much larger scale than the ones found in the literature and, therefore, allow us to have a better understanding of the limitations of models when applied to large areas, an important step towards developing a global slum inventory.\par
Our results show that multispectral data classification with random forests (MS + RF) and random sampling of pixels for training and testing performs better in terms of accuracy and Intersection over Union. However, when comparing models trained with geographical sampling, that is, when half of the imagery is used for training and the other half for testing, convolutional neural networks achieve accuracy 0.12 higher than MS + RF with geographical sampling.  \par
Our contribution is a novel dataset for detecting slums with Landsat images, which are freely available. We also benchmark this dataset with commonly used methods to detect slums. We make our code (\href{https://github.com/ml-labs-crt/SlumMapVisionBR/}{https://github.com/ml-labs-crt/SlumMapVisionBR/}) and dataset (\href{https://zenodo.org/records/10073355}{https://zenodo.org/records/10073355}) publicly available to facilitate further studies.
Importantly, we also share the code to generate the dataset, which can assist other researchers working with the Landsat API. Openly sharing data and code and developing approaches that work well at scale is essential to the development of a global slum inventory, and the SlumMapVisionBR dataset and accompanying benchmark results are an important step towards a tool that can be used to keep track of slums at scale and promote sustainable development.\par

\section*{Impact Statement}

Slum mapping research raises many ethical implications that need to be considered. Firstly, there is no unique definition of what a slum is \cite{lilfordBecauseSpaceMatters2019} and deprivation perception is relative to surrounding areas \cite{thomsonCriticalCommentaryNeed2019}. Secondly, terms used to describe these places vary \cite{kufferSlumsSpace152016} and come with specific political and social history \cite{thomsonCriticalCommentaryNeed2019}. Thirdly, some of the criteria used to define slums cannot be seen on satellite imagery, such as tenure of the land, so there is an intrinsic limitation in using proxies to detect these places. \par

Approaches to mapping slums with passive forms of data collection are, quite literally, top-down as they do not engage with the local communities, who may not be pleased to have their areas labelled as slums by an algorithm. However, approaches using remote sensing have the advantage of being inexpensive compared to ground surveys and, due to satellite images being constantly updated, can allow more frequent updates. \par
In this article, we do not publicly release newer information on the locations of slums (the location data used in the SlumMapVisionBR dataset is already publicly available as part of the Brazilian Census), but it is possible that with the development of a global slum inventory, newer areas will be identified as slums and could further expose these communities and even potentially make them the target of eviction policies. On the other hand, such approaches also have the potential to assist in detecting such evictions and may indeed be used to benefit these communities and assist in keeping track of the upgrade of slums and advancement towards the UN Sustainable Development Goals.

\section*{Acknowledgments}
This paper is adapted from Chapter 5 of the first author's PhD thesis (\href{https://arxiv.org/abs/2612.00453}{arXiv:2612.00453}) and includes text, tables, and figures from that chapter. We would like to thank Kevin McGuinness for his valuable contributions to this project. Science Foundation Ireland supported this research through the SFI Centre for Research Training in Machine Learning (18/CRT/6183).

\bibliography{my_references_claude}

@techreport{habitatTrackingProgressInclusive2018,
  ids = {habitatTrackingProgressInclusive2018a},
  title = {Tracking Progress towards Inclusive, Safe, Resilient and Sustainable Cities and Human Settlements},
  author = {Habitat, U. N.},
  year = {2018},
  month = jul,
  institution = {{United Nations Habitat}},
  urldate = {2020-01-12},
  langid = {english}
}

@article{mahabirCriticalReviewHigh2018,
  ids = {mahabirCriticalReviewHigh2018a},
  title = {A {{Critical Review}} of {{High}} and {{Very High-Resolution Remote Sensing Approaches}} for {{Detecting}} and {{Mapping Slums}}: {{Trends}}, {{Challenges}} and {{Emerging Opportunities}}},
  shorttitle = {A {{Critical Review}} of {{High}} and {{Very High-Resolution Remote Sensing Approaches}} for {{Detecting}} and {{Mapping Slums}}},
  author = {Mahabir, Ron and Croitoru, Arie and Crooks, Andrew T. and Agouris, Peggy and Stefanidis, Anthony},
  year = {2018},
  month = mar,
  journal = {Urban Science},
  volume = {2},
  number = {1},
  pages = {8},
  doi = {10.3390/urbansci2010008},
  urldate = {2020-02-03},
  copyright = {http://creativecommons.org/licenses/by/3.0/},
  langid = {english}
}

@misc{unitednationsTransformingOurWorld2015,
  title = {Transforming Our World: The 2030 {{Agenda}} for {{Sustainable Development}}. {{Sustainable Development Knowledge Platform}}},
  author = {United Nations},
  year = {2015},
  urldate = {2020-05-15},
  howpublished = {https://sustainabledevelopment.un.org/post2015/transformingourworld}
}

@article{burkeUsingSatelliteImagery2021,
  title = {Using Satellite Imagery to Understand and Promote Sustainable Development},
  author = {Burke, Marshall and Driscoll, Anne and Lobell, David B. and Ermon, Stefano},
  year = {2021},
  month = mar,
  journal = {Science},
  volume = {371},
  number = {6535},
  pages = {eabe8628},
  publisher = {{American Association for the Advancement of Science}},
  doi = {10.1126/science.abe8628},
  urldate = {2023-05-22}
}

@article{starkSatelliteBasedMappingUrban2020,
  ids = {starkSatelliteBasedMappingUrban2020a},
  title = {Satellite-{{Based Mapping}} of {{Urban Poverty With Transfer-Learned Slum Morphologies}}},
  author = {Stark, T. and Wurm, M. and Zhu, X. X. and Taubenb{\"o}ck, H.},
  year = {2020},
  journal = {IEEE Journal of Selected Topics in Applied Earth Observations and Remote Sensing},
  volume = {13},
  pages = {5251--5263},
  issn = {2151-1535},
  doi = {10.1109/JSTARS.2020.3018862}
}

@article{lilfordBecauseSpaceMatters2019,
  title = {Because Space Matters: Conceptual Framework to Help Distinguish Slum from Non-Slum Urban Areas},
  shorttitle = {Because Space Matters},
  author = {Lilford, Richard and Kyobutungi, Catherine and Ndugwa, Robert and Sartori, Jo and Watson, Samuel I. and Sliuzas, Richard and Kuffer, Monika and Hofer, Timothy and de Albuquerque, Joao Porto and Ezeh, Alex},
  year = {2019},
  month = apr,
  journal = {BMJ Global Health},
  volume = {4},
  number = {2},
  pages = {e001267},
  publisher = {{BMJ Specialist Journals}},
  issn = {2059-7908},
  doi = {10.1136/bmjgh-2018-001267},
  urldate = {2020-05-13},
  chapter = {Analysis},
  copyright = {{\textcopyright} Author(s) (or their employer(s)) 2019. Re-use permitted under CC BY. Published by BMJ.. This is an open access article distributed in accordance with the Creative Commons Attribution 4.0 Unported (CC BY 4.0) license, which permits others to copy, redistribute, remix, transform and build upon this work for any purpose, provided the original work is properly cited, a link to the licence is given, and indication of whether changes were made. See: https://creativecommons.org/licenses/by/4.0/.},
  langid = {english},
  pmid = {31139443}
}

@article{kufferSlumsSpace152016,
  title = {Slums from {{Space}}{\textemdash}15 {{Years}} of {{Slum Mapping Using Remote Sensing}}},
  author = {Kuffer, Monika and Pfeffer, Karin and Sliuzas, Richard},
  year = {2016},
  month = jun,
  journal = {Remote Sensing},
  volume = {8},
  number = {6},
  pages = {455},
  doi = {10.3390/rs8060455},
  urldate = {2019-12-11},
  copyright = {http://creativecommons.org/licenses/by/3.0/},
  langid = {english}
}

@article{kochupillaiEarthObservationArtificial2022,
  title = {Earth {{Observation}} and {{Artificial Intelligence}}: {{Understanding}} Emerging Ethical Issues and Opportunities},
  shorttitle = {Earth {{Observation}} and {{Artificial Intelligence}}},
  author = {Kochupillai, Mrinalini and Kahl, Matthias and Schmitt, Michael and Taubenb{\"o}ck, Hannes and Zhu, Xiao Xiang},
  year = {2022},
  month = dec,
  journal = {IEEE Geoscience and Remote Sensing Magazine},
  volume = {10},
  number = {4},
  pages = {90--124},
  issn = {2168-6831},
  doi = {10.1109/MGRS.2022.3208357},
  urldate = {2023-10-15}
}

@article{kufferSpatialInformationGaps2021,
  title = {Spatial {{Information Gaps}} on {{Deprived Urban Areas}} ({{Slums}}) in {{Low-and-Middle-Income-Countries}}: {{A User-Centered Approach}}},
  shorttitle = {Spatial {{Information Gaps}} on {{Deprived Urban Areas}} ({{Slums}}) in {{Low-and-Middle-Income-Countries}}},
  author = {Kuffer, Monika and Wang, Jon and Thomson, Dana R. and Georganos, Stefanos and Abascal, Angela and Owusu, Maxwell and Vanhuysse, Sabine},
  year = {2021},
  month = dec,
  journal = {Urban Science},
  volume = {5},
  number = {4},
  pages = {72},
  publisher = {{Multidisciplinary Digital Publishing Institute}},
  issn = {2413-8851},
  doi = {10.3390/urbansci5040072},
  urldate = {2023-12-28},
  copyright = {http://creativecommons.org/licenses/by/3.0/},
  langid = {english}
}

@misc{demattosMappingSlumsMedium2021,
  title = {Mapping {{Slums}} with {{Medium Resolution Satellite Imagery}}: A {{Comparative Analysis}} of {{Multi-Spectral Data}} and {{Grey-level Co-occurrence Matrix Techniques}}},
  shorttitle = {Mapping {{Slums}} with {{Medium Resolution Satellite Imagery}}},
  author = {{de Mattos}, Agatha C. H. and McArdle, Gavin and Bertolotto, Michela},
  year = {2021},
  month = jun,
  number = {arXiv:2106.11395},
  eprint = {2106.11395},
  primaryclass = {cs},
  institution = {{arXiv}},
  doi = {10.48550/arXiv.2106.11395},
  urldate = {2022-05-31},
  archiveprefix = {arxiv}
}

@techreport{burkeUsingSatelliteImagery2020,
  type = {Working {{Paper}}},
  title = {Using {{Satellite Imagery}} to {{Understand}} and {{Promote Sustainable Development}}},
  author = {Burke, Marshall and Driscoll, Anne and Lobell, David and Ermon, Stefano},
  year = {2020},
  month = oct,
  series = {Working {{Paper Series}}},
  number = {27879},
  institution = {{National Bureau of Economic Research}},
  doi = {10.3386/w27879},
  urldate = {2022-05-31}
}

@inproceedings{gram-hansenMappingInformalSettlements2019,
  title = {Mapping {{Informal Settlements}} in {{Developing Countries}} Using {{Machine Learning}} and {{Low Resolution Multi-spectral Data}}},
  booktitle = {Proceedings of the 2019 {{AAAI}}/{{ACM Conference}} on {{AI}}, {{Ethics}}, and {{Society}}},
  author = {{Gram-Hansen}, Bradley J. and Helber, Patrick and Varatharajan, Indhu and Azam, Faiza and {Coca-Castro}, Alejandro and Kopackova, Veronika and Bilinski, Piotr},
  year = {2019},
  month = jan,
  series = {{{AIES}} '19},
  pages = {361--368},
  publisher = {{Association for Computing Machinery}},
  address = {{New York, NY, USA}},
  doi = {10.1145/3306618.3314253},
  urldate = {2020-08-20},
  isbn = {978-1-4503-6324-2}
}

@misc{ibgeLocalidadesIBGE2010,
  title = {Localidades | {{IBGE}}},
  author = {IBGE},
  year = {2010},
  urldate = {2023-03-11},
  howpublished = {\url{https://www.ibge.gov.br/geociencias/organizacao-do-territorio/estrutura-territorial/27385-localidades.html}}
}

@misc{ibgeAglomeradosSubnormais2010,
  title = {Aglomerados {{Subnormais}}},
  author = {IBGE},
  year = {2010},
  urldate = {2019-11-03},
  howpublished = {\url{https://www.ibge.gov.br/geociencias/organizacao-do-territorio/tipologias-do-territorio/15788-aglomerados-subnormais.html}}
}

@article{wangWeaklySupervisedDeep2020,
  title = {Weakly {{Supervised Deep Learning}} for {{Segmentation}} of {{Remote Sensing Imagery}}},
  author = {Wang, Sherrie and Chen, William and Xie, Sang Michael and Azzari, George and Lobell, David B.},
  year = {2020},
  month = jan,
  journal = {Remote Sensing},
  volume = {12},
  number = {2},
  pages = {207},
  publisher = {{Multidisciplinary Digital Publishing Institute}},
  issn = {2072-4292},
  doi = {10.3390/rs12020207},
  urldate = {2023-07-11},
  copyright = {http://creativecommons.org/licenses/by/3.0/},
  langid = {english}
}

@article{leonitaMachineLearningBasedSlum2018,
  title = {Machine {{Learning-Based Slum Mapping}} in {{Support}} of {{Slum Upgrading Programs}}: {{The Case}} of {{Bandung City}}, {{Indonesia}}},
  shorttitle = {Machine {{Learning-Based Slum Mapping}} in {{Support}} of {{Slum Upgrading Programs}}},
  author = {Leonita, Gina and Kuffer, Monika and Sliuzas, Richard and Persello, Claudio},
  year = {2018},
  month = oct,
  journal = {Remote Sensing},
  volume = {10},
  number = {10},
  pages = {1522},
  publisher = {{Multidisciplinary Digital Publishing Institute}},
  doi = {10.3390/rs10101522},
  urldate = {2020-05-14},
  copyright = {http://creativecommons.org/licenses/by/3.0/},
  langid = {english}
}

@article{matariraTextureAnalysisApproaches2022,
  title = {Texture Analysis Approaches in Modelling Informal Settlements: A Review},
  shorttitle = {Texture Analysis Approaches in Modelling Informal Settlements},
  author = {Matarira, D. and Mutanga, O. and Naidu, M.},
  year = {2022},
  month = dec,
  journal = {Geocarto International},
  volume = {37},
  number = {26},
  pages = {13451--13478},
  publisher = {{Taylor \& Francis}},
  issn = {1010-6049},
  doi = {10.1080/10106049.2022.2082541},
  urldate = {2023-10-15}
}

@inproceedings{flachPrecisionRecallGainCurvesPR2015,
  title = {Precision-{{Recall-Gain Curves}}: {{PR Analysis Done Right}}},
  shorttitle = {Precision-{{Recall-Gain Curves}}},
  booktitle = {Advances in {{Neural Information Processing Systems}}},
  author = {Flach, Peter and Kull, Meelis},
  year = {2015},
  volume = {28},
  publisher = {{Curran Associates, Inc.}},
  urldate = {2023-03-09}
}

@article{zhangUnderstandingDeepLearning2021,
  title = {Understanding Deep Learning (Still) Requires Rethinking Generalization},
  author = {Zhang, Chiyuan and Bengio, Samy and Hardt, Moritz and Recht, Benjamin and Vinyals, Oriol},
  year = {2021},
  month = mar,
  journal = {Commun. ACM},
  volume = {64},
  number = {3},
  pages = {107--115},
  issn = {0001-0782, 1557-7317},
  doi = {10.1145/3446776},
  urldate = {2023-12-21},
  langid = {english}
}

@article{thomsonCriticalCommentaryNeed2019,
  title = {Critical {{Commentary}}: {{Need}} for an {{Integrated Deprived Area}} \&ldquo;{{Slum}}\&rdquo; {{Mapping System}} ({{IDeAMapS}}) in {{LMICs}}},
  shorttitle = {Critical {{Commentary}}},
  author = {Thomson, Dana and Kuffer, Monika and Boo, Gianluca and Hati, Beatrice and Grippa, Tais and Elsey, Helen and Linard, Catherine and Mahabir, Ron and Kyobutungi, Catherine and Maviti, Joshua and Mwaniki, Dennis and Ndugwa, Robert and Makau, Jack and Sliuzas, Richard and Cheruiyot, Salome and Nyambuga, Kilion and Mboga, Nicholus and Wanjiru, Nicera and Albuquerque, Joao Porto De and Kabaria, Caroline},
  year = {2019},
  month = oct,
  publisher = {{Preprints}},
  doi = {10.20944/preprints201910.0242.v2},
  urldate = {2020-05-14},
  langid = {english}
}
\bibliographystyle{icml2025}


\newpage
\appendix
\onecolumn
\section{Appendix}
\label{appendix}

This appendix contains the complete results and visualisation for each of the 116 locations in the SlumMapVisionBR dataset. 

\subsection{Results}
\label{appendix-results}
\subsubsection{Multispectral Data Classification with Random Sampling}

\begin{longtable}[c]{ccccrc}
\multicolumn{6}{c}{Multispectral Data Classification with Random Sampling}     \\
\begin{tabular}[c]{@{}c@{}}Municipality\\ Code\end{tabular} &
  \begin{tabular}[c]{@{}c@{}}Municipality Name\\ (NM\_MUNICIP)\end{tabular} &
  Accuracy &
  \begin{tabular}[c]{@{}c@{}}IoU \\ Non-slums\end{tabular} &
  \begin{tabular}[c]{@{}r@{}}IoU \\ Slums\end{tabular} &
  mIoU \\
\endhead
\hline
3101508  & Além Paraíba          & 0.83     & 0.82          & 0.34      & 0.58 \\
5201108  & Anápolis              & 0.9      & 0.89          & 0.29      & 0.59 \\
1702109  & Araguaína             & 0.84     & 0.83          & 0.35      & 0.59 \\
3300209  & Araruama              & 0.97     & 0.97          & 0.14      & 0.55 \\
3300233  & Armação Dos Búzios    & 0.99     & 0.99          & 0.27      & 0.63 \\
3300258  & Arraial Do Cabo       & 0.81     & 0.74          & 0.57      & 0.66 \\
3504107  & Atibaia               & 0.93     & 0.93          & 0.25      & 0.59 \\
1300508  & Barreirinha           & 0.85     & 0.8           & 0.58      & 0.69 \\
3505708  & Barueri               & 0.95     & 0.95          & 0.07      & 0.51 \\
3506003  & Bauru                 & 0.96     & 0.96          & 0.08      & 0.52 \\
3106200  & Belo Horizonte        & 0.95     & 0.95          & 0.14      & 0.54 \\
3506359  & Bertioga              & 0.97     & 0.97          & 0.46      & 0.72 \\
3106705  & Betim                 & 0.98     & 0.98          & 0.24      & 0.61 \\
1300706  & Boca Do Acre          & 0.85     & 0.83          & 0.44      & 0.64 \\
3107802  & Bom Jesus Do Galho    & 1.0      & 1.0           & 0.25      & 0.62 \\
5300108  & Brasília              & 0.99     & 0.99          & 0.19      & 0.59 \\
3300704  & Cabo Frio             & 0.92     & 0.92          & 0.32      & 0.62 \\
3509007  & Caieiras              & 0.97     & 0.97          & 0.04      & 0.5  \\
3509205  & Cajamar               & 0.99     & 0.99          & 0.16      & 0.57 \\
3509502  & Campinas              & 0.95     & 0.95          & 0.18      & 0.57 \\
3111200  & Campo Belo            & 0.99     & 0.99          & 0.6       & 0.8  \\
5002704  & Campo Grande          & 0.97     & 0.97          & 0.29      & 0.63 \\
3301009  & Campos Dos Goytacazes & 0.99     & 0.99          & 0.16      & 0.57 \\
3510401  & Capivari              & 0.84     & 0.84          & 0.1       & 0.47 \\
3510609  & Carapicuíba           & 0.85     & 0.85          & 0.09      & 0.47 \\
3113404  & Caratinga             & 0.78     & 0.75          & 0.35      & 0.55 \\
3301306  & Casimiro De Abreu     & 1.0      & 1.0           & 0.48      & 0.74 \\
3508504  & Caçapava              & 0.91     & 0.91          & 0.28      & 0.6  \\
3118601  & Contagem              & 0.94     & 0.94          & 0.19      & 0.57 \\
3119401  & Coronel Fabriciano    & 0.83     & 0.82          & 0.25      & 0.54 \\
3512803  & Cosmópolis            & 0.83     & 0.82          & 0.23      & 0.53 \\
3513009  & Cotia                 & 0.97     & 0.97          & 0.02      & 0.5  \\
1200203  & Cruzeiro Do Sul       & 0.77     & 0.71          & 0.45      & 0.58 \\
5103403  & Cuiabá                & 0.88     & 0.88          & 0.35      & 0.61 \\
3513801  & Diadema               & 0.91     & 0.91          & 0.16      & 0.54 \\
1301407  & Eirunepé              & 0.9      & 0.89          & 0.52      & 0.7  \\
3515004  & Embu                  & 0.8      & 0.79          & 0.11      & 0.45 \\
1301506  & Envira                & 0.86     & 0.85          & 0.33      & 0.59 \\
3124104  & Esmeraldas            & 0.99     & 0.99          & 0.2       & 0.59 \\
3515707  & Ferraz De Vasconcelos & 0.94     & 0.94          & 0.16      & 0.55 \\
3516309  & Francisco Morato      & 0.85     & 0.85          & 0.06      & 0.45 \\
3516408  & Franco Da Rocha       & 0.92     & 0.92          & 0.2       & 0.56 \\
5208707  & Goiânia               & 0.99     & 0.99          & 0.08      & 0.53 \\
1301654  & Guajará               & 0.83     & 0.81          & 0.43      & 0.62 \\
3518800  & Guarulhos             & 0.93     & 0.93          & 0.2       & 0.57 \\
3519071  & Hortolândia           & 0.98     & 0.98          & 0.11      & 0.55 \\
3519501  & Ibirarema             & 0.96     & 0.96          & 0.34      & 0.65 \\
3129806  & Ibirité               & 0.89     & 0.88          & 0.28      & 0.58 \\
1301803  & Ipixuna               & 0.82     & 0.75          & 0.6       & 0.67 \\
3131703  & Itabira               & 0.93     & 0.93          & 0.2       & 0.57 \\
3522208  & Itapecerica Da Serra  & 0.99     & 0.99          & 0.1       & 0.54 \\
3522505  & Itapevi               & 0.99     & 0.99          & 0.26      & 0.62 \\
3523107  & Itaquaquecetuba       & 0.94     & 0.94          & 0.2       & 0.57 \\
3523909  & Itu                   & 1.0      & 1.0           & 0.2       & 0.6  \\
3524402  & Jacareí               & 0.98     & 0.98          & 0.14      & 0.56 \\
3525003  & Jandira               & 0.88     & 0.88          & 0.05      & 0.47 \\
3135209  & Januária              & 0.9      & 0.9           & 0.19      & 0.55 \\
4112702  & Jataizinho            & 0.9      & 0.89          & 0.26      & 0.58 \\
3136702  & Juiz De Fora          & 1.0      & 1.0           & 0.08      & 0.54 \\
3525904  & Jundiaí               & 0.98     & 0.98          & 0.08      & 0.53 \\
3526407  & Laranjal Paulista     & 0.84     & 0.83          & 0.28      & 0.56 \\
1302405  & Lábrea                & 0.83     & 0.8           & 0.41      & 0.61 \\
3302403  & Macaé                 & 0.85     & 0.83          & 0.45      & 0.64 \\
3139409  & Manhuaçu              & 0.87     & 0.86          & 0.07      & 0.47 \\
3139508  & Manhumirim            & 0.86     & 0.85          & 0.35      & 0.6  \\
3529203  & Martinópolis          & 0.77     & 0.75          & 0.26      & 0.5  \\
3529005  & Marília               & 0.94     & 0.94          & 0.06      & 0.5  \\
3529401  & Mauá                  & 0.88     & 0.88          & 0.21      & 0.55 \\
3143302  & Montes Claros         & 0.94     & 0.94          & 0.09      & 0.51 \\
3303401  & Nova Friburgo         & 0.96     & 0.96          & 0.0       & 0.48 \\
5215231  & Novo Gama             & 0.94     & 0.93          & 0.53      & 0.73 \\
3534401  & Osasco                & 0.83     & 0.82          & 0.12      & 0.47 \\
3534609  & Osvaldo Cruz          & 0.95     & 0.95          & 0.18      & 0.56 \\
1303403  & Parintins             & 0.87     & 0.86          & 0.35      & 0.6  \\
3147105  & Pará De Minas         & 0.86     & 0.84          & 0.42      & 0.63 \\
3147907  & Passos                & 0.9      & 0.89          & 0.32      & 0.61 \\
3536505  & Paulínia              & 0.99     & 0.99          & 0.21      & 0.6  \\
3303955  & Pinheiral             & 0.96     & 0.96          & 0.2       & 0.58 \\
3538709  & Piracicaba            & 0.98     & 0.98          & 0.09      & 0.53 \\
3540705  & Porto Ferreira        & 0.92     & 0.92          & 0.15      & 0.54 \\
3541307  & Presidente Epitácio   & 0.93     & 0.93          & 0.29      & 0.61 \\
3154606  & Ribeirão Das Neves    & 0.98     & 0.98          & 0.12      & 0.55 \\
3543303  & Ribeirão Pires        & 0.93     & 0.92          & 0.19      & 0.56 \\
3543402  & Ribeirão Preto        & 0.97     & 0.97          & 0.06      & 0.52 \\
3304300  & Rio Bonito            & 0.99     & 0.99          & 0.07      & 0.53 \\
1200401  & Rio Branco            & 0.87     & 0.86          & 0.45      & 0.65 \\
3304524  & Rio Das Ostras        & 0.92     & 0.92          & 0.24      & 0.58 \\
3156700  & Sabará                & 0.95     & 0.95          & 0.37      & 0.66 \\
3545803  & Santa Bárbara D'Oeste & 0.99     & 0.99          & 0.32      & 0.66 \\
3157807  & Santa Luzia           & 0.9      & 0.9           & 0.33      & 0.61 \\
3547304  & Santana De Parnaíba   & 0.95     & 0.95          & 0.35      & 0.65 \\
3547809  & Santo André           & 0.87     & 0.86          & 0.32      & 0.59 \\
3551900  & Severínia             & 0.94     & 0.94          & 0.0       & 0.47 \\
3305604  & Silva Jardim          & 0.83     & 0.78          & 0.59      & 0.69 \\
3552403  & Sumaré                & 0.94     & 0.94          & 0.09      & 0.51 \\
3552502  & Suzano                & 0.96     & 0.96          & 0.13      & 0.55 \\
3548708  & São Bernardo Do Campo & 0.91     & 0.91          & 0.21      & 0.56 \\
3162955  & São José Da Lapa      & 0.99     & 0.99          & 0.18      & 0.58 \\
3549904  & São José Dos Campos   & 0.97     & 0.97          & 0.46      & 0.71 \\
3550308  & São Paulo             & 0.95     & 0.95          & 0.12      & 0.54 \\
3305208  & São Pedro Da Aldeia   & 0.98     & 0.98          & 0.25      & 0.62 \\
3552700  & Tabatinga             & 0.96     & 0.96          & 0.33      & 0.65 \\
3552809  & Taboão Da Serra       & 0.77     & 0.76          & 0.18      & 0.47 \\
3553401  & Tanabi                & 0.96     & 0.95          & 0.49      & 0.72 \\
4217907  & Tangará               & 0.86     & 0.84          & 0.47      & 0.65 \\
3305802  & Teresópolis           & 0.99     & 0.99          & 0.19      & 0.59 \\
3168705  & Timóteo               & 0.89     & 0.88          & 0.34      & 0.61 \\
4128104  & Umuarama              & 0.8      & 0.79          & 0.11      & 0.45 \\
3306107  & Valença               & 1.0      & 1.0           & 0.0       & 0.5  \\
5221858  & Valparaíso De Goiás   & 0.95     & 0.95          & 0.35      & 0.65 \\
3171204  & Vespasiano            & 0.86     & 0.85          & 0.29      & 0.57 \\
3306305  & Volta Redonda         & 0.91     & 0.91          & 0.19      & 0.55 \\
3557006  & Votorantim            & 0.97     & 0.97          & 0.06      & 0.51 \\
3557105  & Votuporanga           & 0.93     & 0.93          & 0.23      & 0.58 \\
5108402  & Várzea Grande         & 0.95     & 0.95          & 0.19      & 0.57 \\
3556503  & Várzea Paulista       & 0.88     & 0.88          & 0.29      & 0.58 \\
\hline
\caption{Results obtained with multispectral data classification. Models are trained by randomly selecting 50\% of the total pixels in the imagery.}
\label{tab:multi-random}
\end{longtable}

\subsubsection{Multispectral Data Classification with Geographical Sampling}

\begin{longtable}[c]{cccccc}
\multicolumn{6}{c}{Multispectral Data Classification with Geographical Sampling}                  \\
\endhead
\begin{tabular}[c]{@{}c@{}}Municipality\\ Code\end{tabular} &
  \begin{tabular}[c]{@{}c@{}}Training \\ set\end{tabular} &
  Accuracy &
  \begin{tabular}[c]{@{}c@{}}IoU \\ Non-slums\end{tabular} &
  \begin{tabular}[c]{@{}c@{}}IoU \\ Slums\end{tabular} &
  mIoU \\
  \hline
1702109 & Left  & 0.58 & 0.54 & 0.18 & 0.36 \\
1702109 & Right & 0.49 & 0.47 & 0.08 & 0.27 \\
3300209 & Left  & 0.91 & 0.91 & 0.06 & 0.49 \\
3300209 & Right & 0.69 & 0.69 & 0.05 & 0.37 \\
3106200 & Right & 0.75 & 0.74 & 0.07 & 0.4  \\
3106200 & Left  & 0.87 & 0.87 & 0.06 & 0.47 \\
5300108 & Right & 0.91 & 0.9  & 0.03 & 0.47 \\
5300108 & Left  & 0.99 & 0.99 & 0.01 & 0.5  \\
3300704 & Left  & 0.68 & 0.66 & 0.12 & 0.39 \\
3300704 & Right & 0.64 & 0.63 & 0.09 & 0.36 \\
3509502 & Right & 0.89 & 0.89 & 0.15 & 0.52 \\
3509502 & Left  & 0.82 & 0.82 & 0.07 & 0.44 \\
3510609 & Right & 0.85 & 0.85 & 0.05 & 0.45 \\
3510609 & Left  & 0.49 & 0.48 & 0.04 & 0.26 \\
3118601 & Left  & 0.53 & 0.51 & 0.08 & 0.29 \\
3118601 & Right & 0.84 & 0.84 & 0.1  & 0.47 \\
3119401 & Left  & 0.54 & 0.51 & 0.13 & 0.32 \\
3119401 & Right & 0.59 & 0.57 & 0.1  & 0.34 \\
5103403 & Left  & 0.69 & 0.67 & 0.17 & 0.42 \\
5103403 & Right & 0.4  & 0.36 & 0.1  & 0.23 \\
3513801 & Right & 0.79 & 0.79 & 0.09 & 0.44 \\
3513801 & Left  & 0.8  & 0.8  & 0.1  & 0.45 \\
1301407 & Left  & 0.83 & 0.83 & 0.04 & 0.43 \\
1301407 & Right & 0.79 & 0.78 & 0.09 & 0.44 \\
3515004 & Left  & 0.44 & 0.4  & 0.09 & 0.25 \\
3515004 & Right & 0.85 & 0.85 & 0.02 & 0.43 \\
3516309 & Left  & 0.91 & 0.91 & 0.03 & 0.47 \\
3516309 & Right & 0.75 & 0.75 & 0.03 & 0.39 \\
3516408 & Right & 0.93 & 0.93 & 0.03 & 0.48 \\
3516408 & Left  & 0.84 & 0.84 & 0.09 & 0.46 \\
3518800 & Left  & 0.6  & 0.58 & 0.09 & 0.34 \\
3518800 & Right & 0.78 & 0.78 & 0.08 & 0.43 \\
3129806 & Right & 0.84 & 0.83 & 0.16 & 0.49 \\
3129806 & Left  & 0.64 & 0.62 & 0.13 & 0.38 \\
3523107 & Right & 0.62 & 0.61 & 0.08 & 0.34 \\
3523107 & Left  & 0.85 & 0.85 & 0.05 & 0.45 \\
3302403 & Left  & 0.83 & 0.83 & 0.1  & 0.47 \\
3302403 & Right & 0.26 & 0.14 & 0.16 & 0.15 \\
3529401 & Left  & 0.82 & 0.81 & 0.1  & 0.46 \\
3529401 & Right & 0.77 & 0.76 & 0.09 & 0.42 \\
3143302 & Left  & 0.94 & 0.94 & 0.01 & 0.47 \\
3143302 & Right & 0.75 & 0.75 & 0.02 & 0.39 \\
3534401 & Right & 0.7  & 0.7  & 0.06 & 0.38 \\
3534401 & Left  & 0.7  & 0.7  & 0.07 & 0.38 \\
3154606 & Left  & 0.88 & 0.88 & 0.02 & 0.45 \\
3154606 & Right & 0.92 & 0.92 & 0.06 & 0.49 \\
1200401 & Right & 0.57 & 0.52 & 0.21 & 0.36 \\
1200401 & Left  & 0.58 & 0.55 & 0.12 & 0.34 \\
3156700 & Left  & 0.98 & 0.98 & 0.01 & 0.49 \\
3156700 & Right & 0.93 & 0.93 & 0.01 & 0.47 \\
3547809 & Left  & 0.67 & 0.64 & 0.21 & 0.42 \\
3547809 & Right & 0.78 & 0.77 & 0.18 & 0.47 \\
3552502 & Right & 0.85 & 0.85 & 0.05 & 0.45 \\
3552502 & Left  & 0.82 & 0.82 & 0.05 & 0.43 \\
3548708 & Right & 0.84 & 0.83 & 0.1  & 0.46 \\
3548708 & Left  & 0.87 & 0.86 & 0.17 & 0.52 \\
3550308 & Right & 0.72 & 0.71 & 0.07 & 0.39 \\
3550308 & Left  & 0.85 & 0.84 & 0.09 & 0.47 \\
3168705 & Left  & 0.65 & 0.64 & 0.06 & 0.35 \\
3168705 & Right & 0.59 & 0.57 & 0.11 & 0.34 \\
3171204 & Right & 0.54 & 0.51 & 0.12 & 0.31 \\
3171204 & Left  & 0.78 & 0.77 & 0.1  & 0.44 \\
3306305 & Left  & 0.89 & 0.89 & 0.08 & 0.48 \\
3306305 & Right & 0.9  & 0.9  & 0.08 & 0.49 \\
\hline
\caption{Results from multispectral data classification. Models are trained with half of the imagery and tested on the other half. This process is repeated for each half.}
\label{tab:multi_halves}
\end{longtable}

\subsubsection{Convolutional Neural Networks with Geographical Sampling}

\begin{longtable}[c]{cccccc}
\multicolumn{6}{c}{Convolutional Neural Networks with Geographical Sampling}                  \\
\endhead
\begin{tabular}[c]{@{}c@{}}Municipality\\ Code\end{tabular} &
  \begin{tabular}[c]{@{}c@{}}Training \\ set\end{tabular} &
  Accuracy &
  \begin{tabular}[c]{@{}c@{}}IoU \\ Non-slums\end{tabular} &
  \begin{tabular}[c]{@{}c@{}}IoU \\ Slums\end{tabular} &
  mIoU \\
  \hline
3106200  & Right        & 0.89     & 0.89          & 0.1       & 0.49 \\
3106200  & Left         & 0.96     & 0.96          & 0.04      & 0.5  \\
5300108  & Right        & 0.99     & 0.99          & 0.0       & 0.49 \\
5300108  & Left         & 0.98     & 0.98          & 0.02      & 0.5  \\
5103403  & Right        & 0.7      & 0.7           & 0.05      & 0.37 \\
5103403  & Left         & 0.72     & 0.71          & 0.06      & 0.39 \\
3550308  & Right        & 0.96     & 0.96          & 0.08      & 0.52 \\
3550308  & Left         & 0.9      & 0.9           & 0.12      & 0.51 \\
\hline
\caption{Results from convolutional neural networks. Models are trained with half of the imagery and tested on the other half. This process is repeated for each half.}
\label{tab:cnn_halves}
\end{longtable}

\subsection{Visualisations}
\label{appendix-vis}

For each location, we present the RGB (red, green, and blue) bands of the original imagery, ground truth, and predictions. We used the following Greek letters as references:

I: Visualisation of the RGB (red, green and blue) bands of the original imagery (outlier pixels - 2\% percentile are clamped and transformed).\par
II: Ground truth/Reference Map.\par
III: Multispectral data classification with random sampling.\par
IV: Multispectral data classification. Models are trained with half of the imagery and tested on the other half. This process is repeated for each half.\par
V: Convolutional Neural Networks. Models are trained with half of the imagery and tested on the other half. This process is repeated for each half.\par

\subsubsection{Capitals - 4 Locations}
\label{vis-capitals}

\begin{figure}[h]\centering\includegraphics[width=1\linewidth]{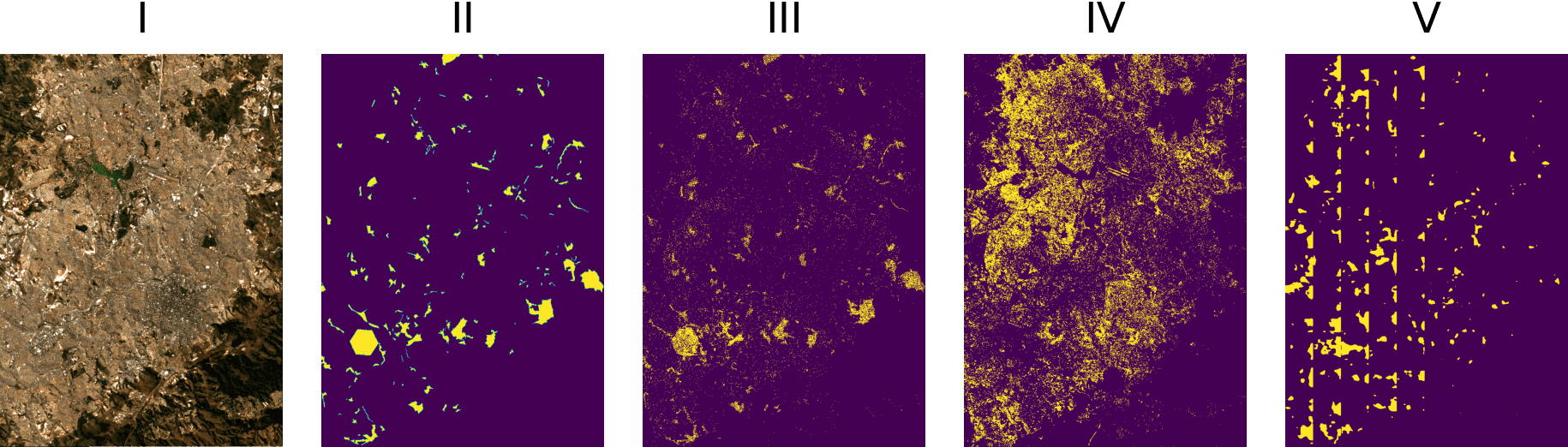}\caption{Results for Belo Horizonte, MG (3106200)}\end{figure}

\begin{figure}[h]\centering\includegraphics[width=1\linewidth]{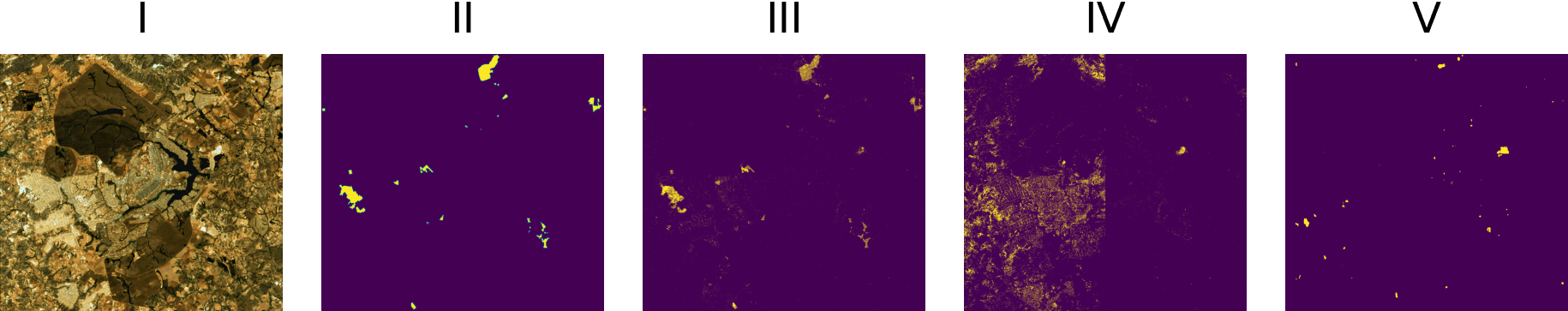}\caption{Results for Brasília, DF (5300108)}\end{figure}

\begin{figure}[h]\centering\includegraphics[width=1\linewidth]{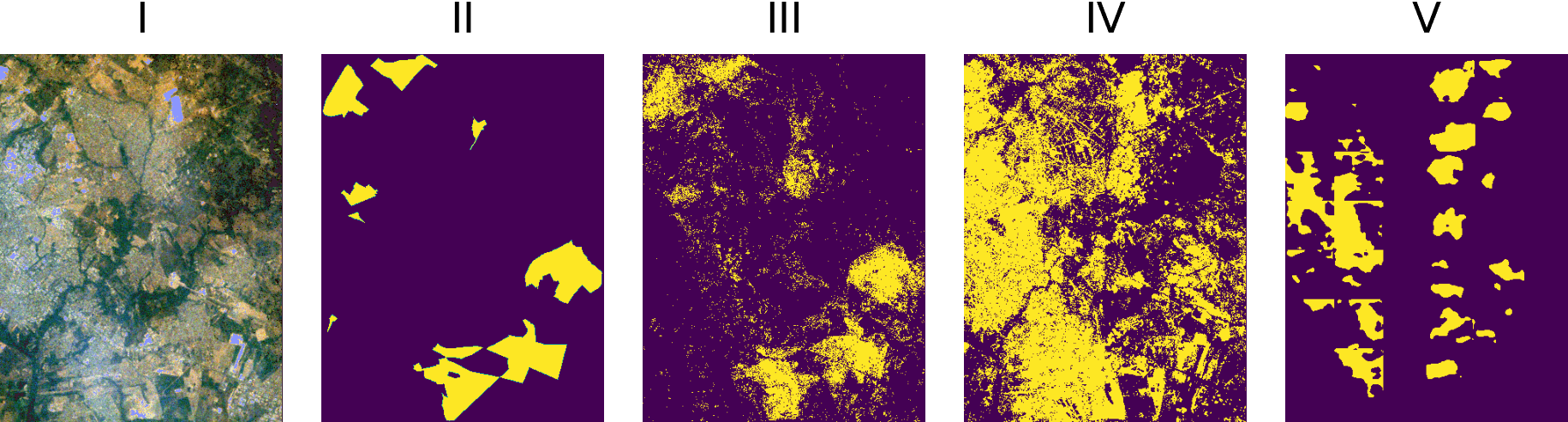}\caption{Results for Cuiabá, MT (5103403)}\end{figure}

\begin{figure}[h]\centering\includegraphics[width=1\linewidth]{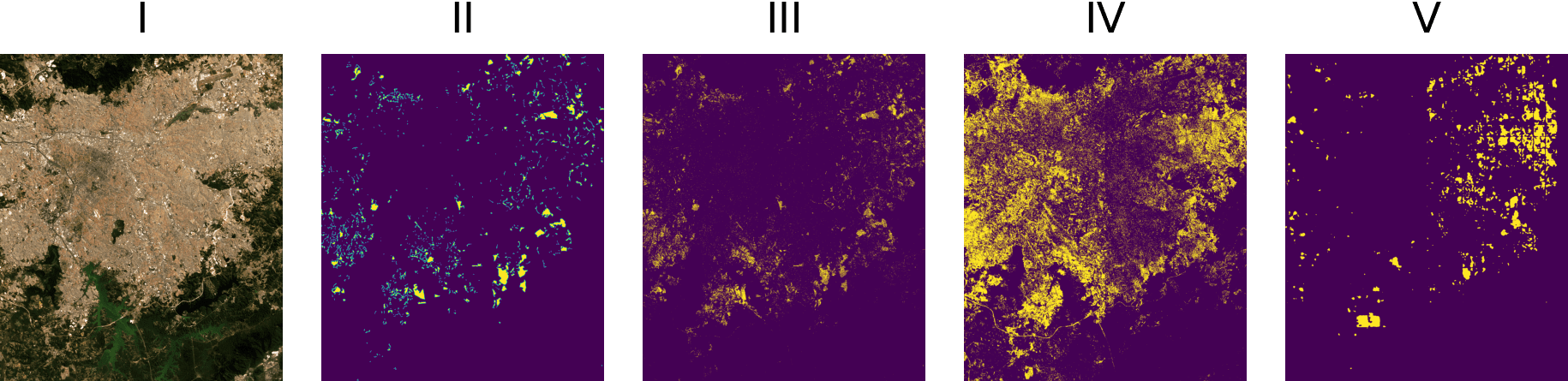}\caption{Results for São Paulo, SP (3550308)}\end{figure}

\clearpage

\subsubsection{28 locations}
\label{vis-28-locations}

\begin{figure}[h]\centering\includegraphics[width=1\linewidth]{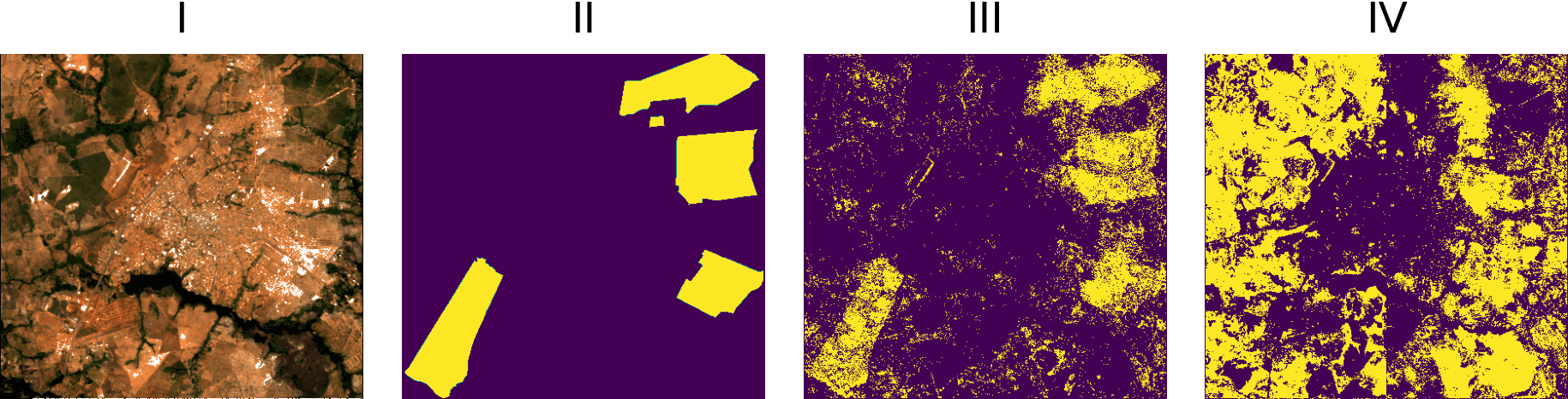}\caption{Results for Araguaína, TO (1702109)}\end{figure}

\begin{figure}[h]\centering\includegraphics[width=1\linewidth]{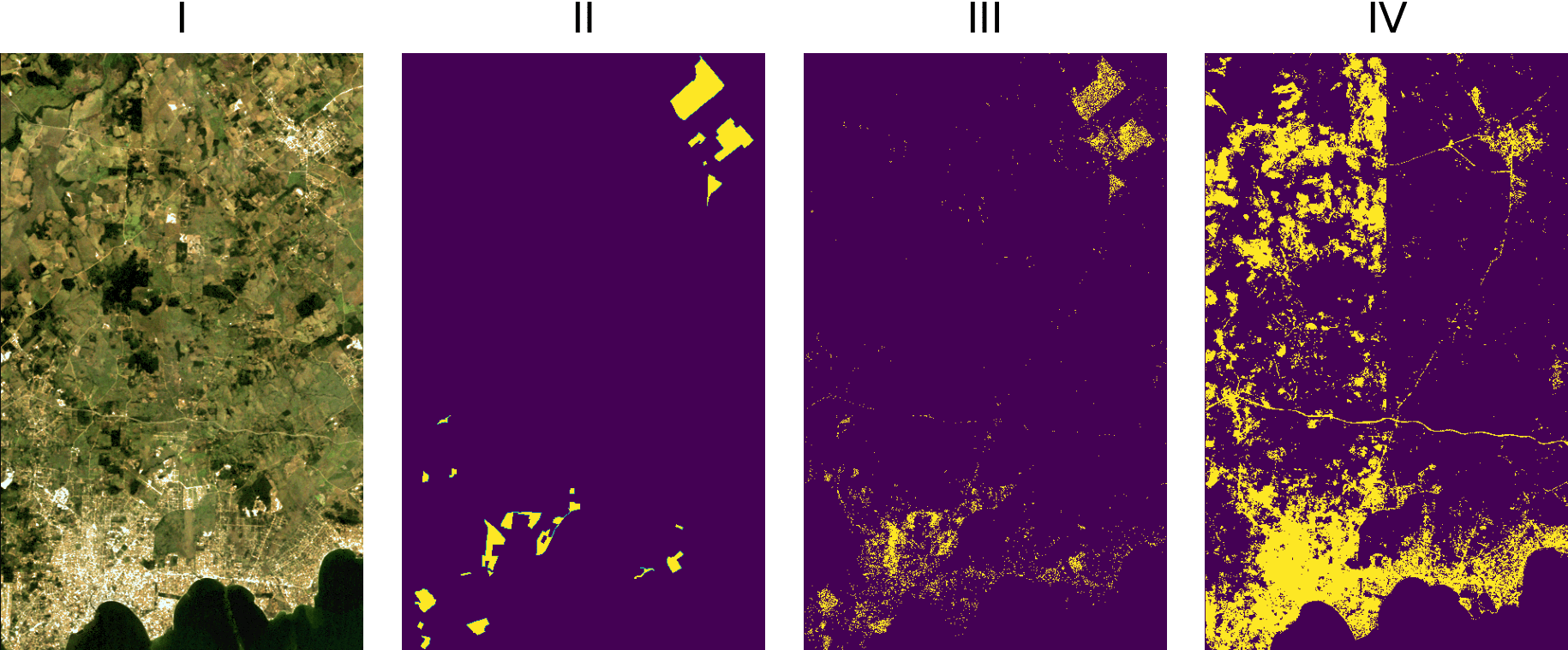}\caption{Results for Araruama, RJ (3300209)}\end{figure}

\begin{figure}[h]\centering\includegraphics[width=1\linewidth]{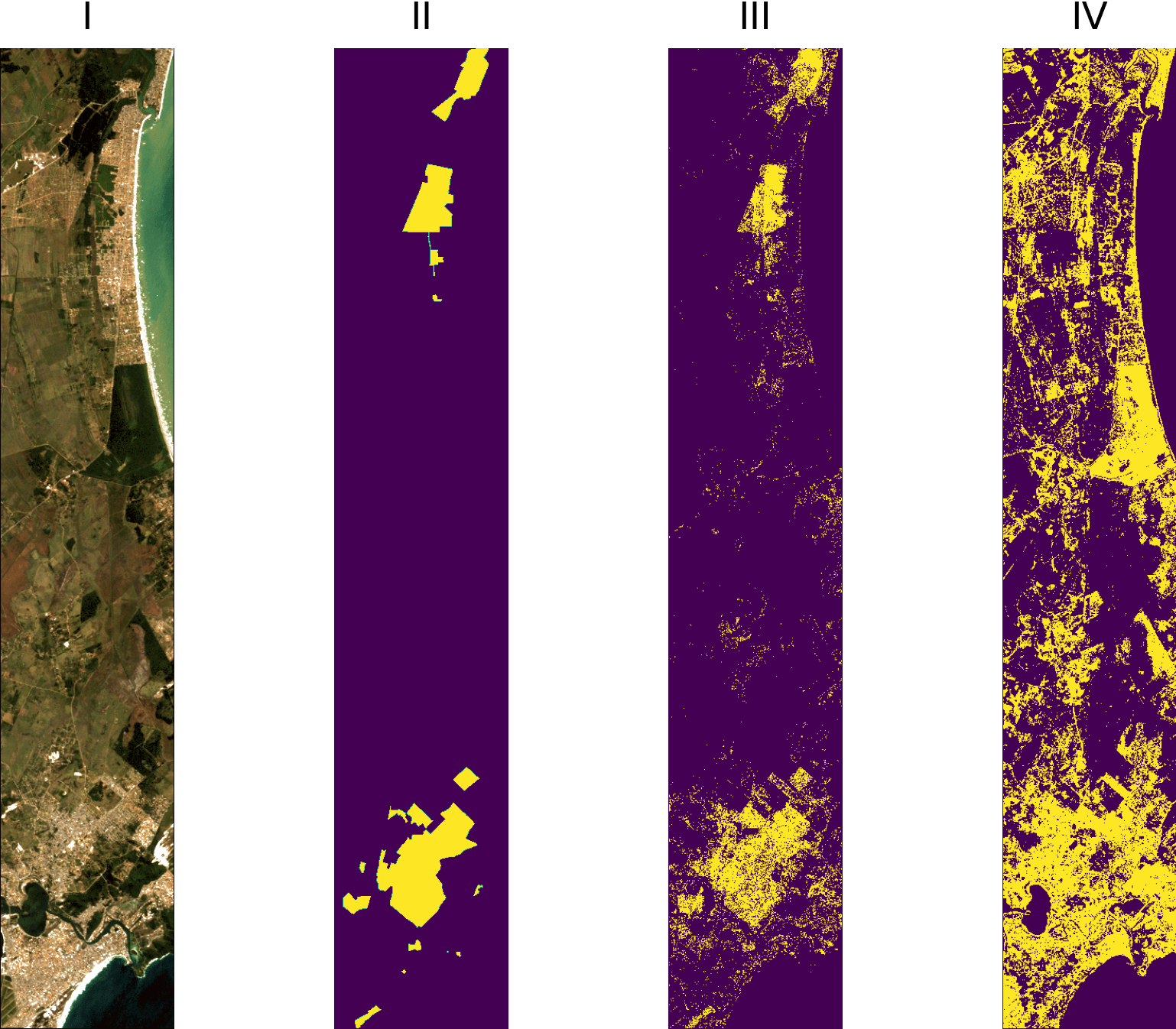}\caption{Results for Cabo Frio, RJ (3300704)}\end{figure}

\begin{figure}[h]\centering\includegraphics[width=1\linewidth]{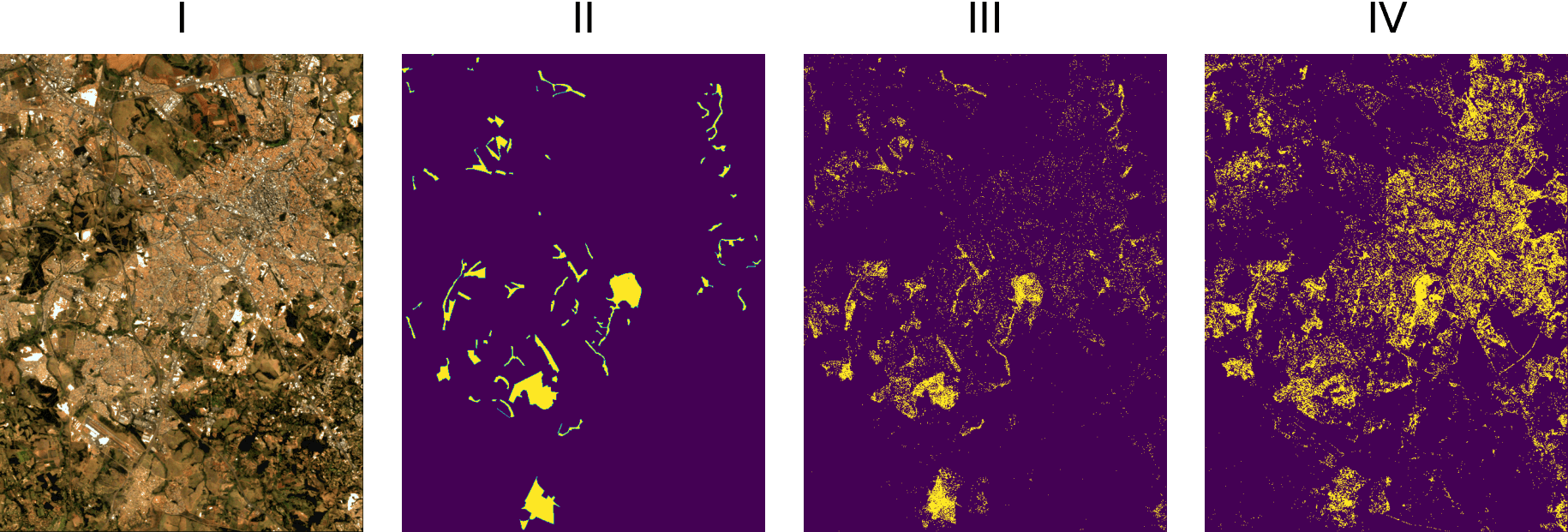}\caption{Results for Campinas, SP (3509502)}\end{figure}

\begin{figure}\centering\includegraphics[width=1\linewidth]{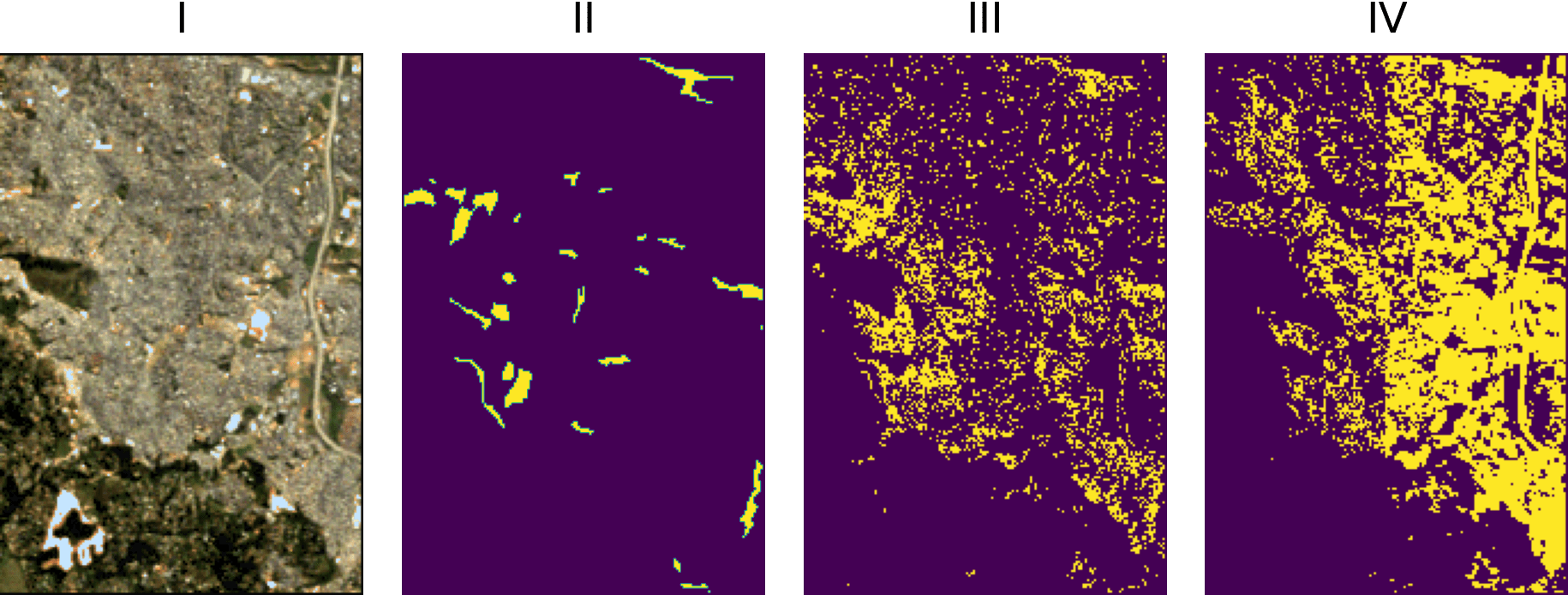}\caption{Results for Carapicuíba, SP (3510609)}\end{figure}

\begin{figure}\centering\includegraphics[width=1\linewidth]{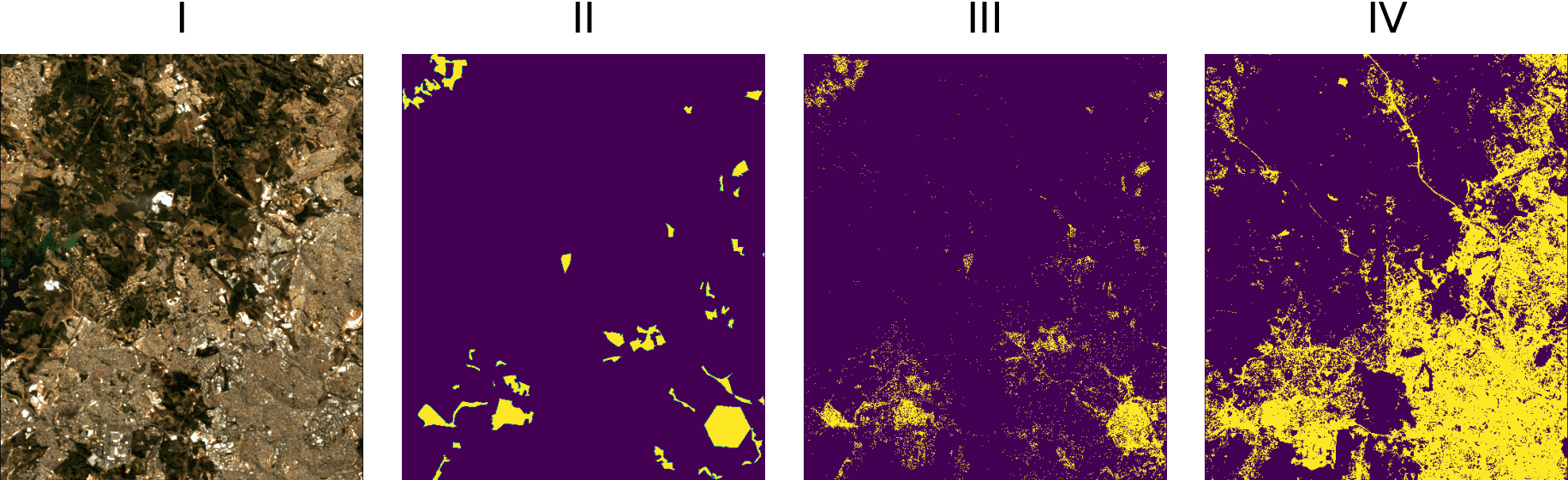}\caption{Results for Contagem, MG (3118601)}\end{figure}

\begin{figure}\centering\includegraphics[width=1\linewidth]{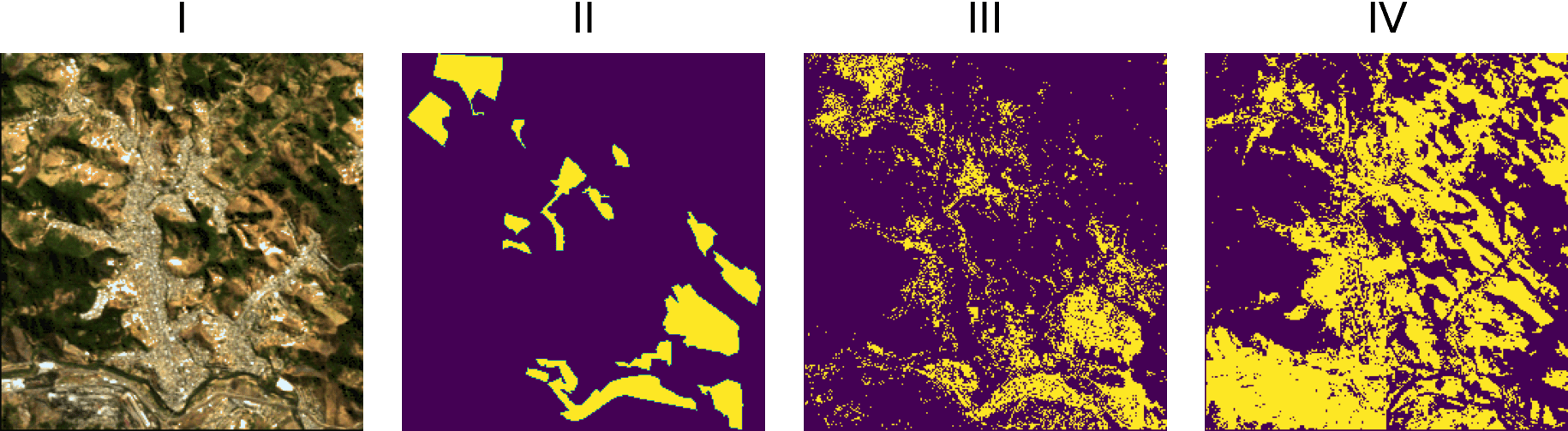}\caption{Results for Coronel Fabriciano, MG (3119401)}\end{figure}

\begin{figure}\centering\includegraphics[width=1\linewidth]{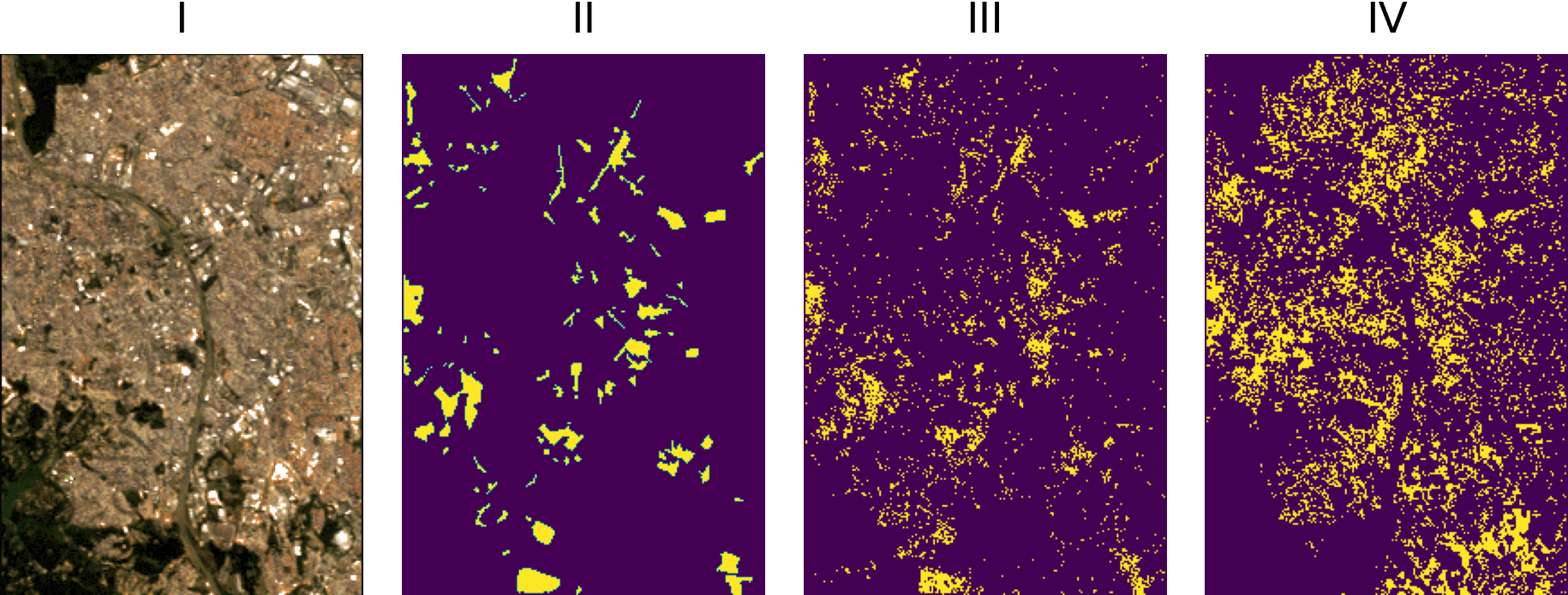}\caption{Results for Diadema, SP (3513801)}\end{figure}

\begin{figure}\centering\includegraphics[width=1\linewidth]{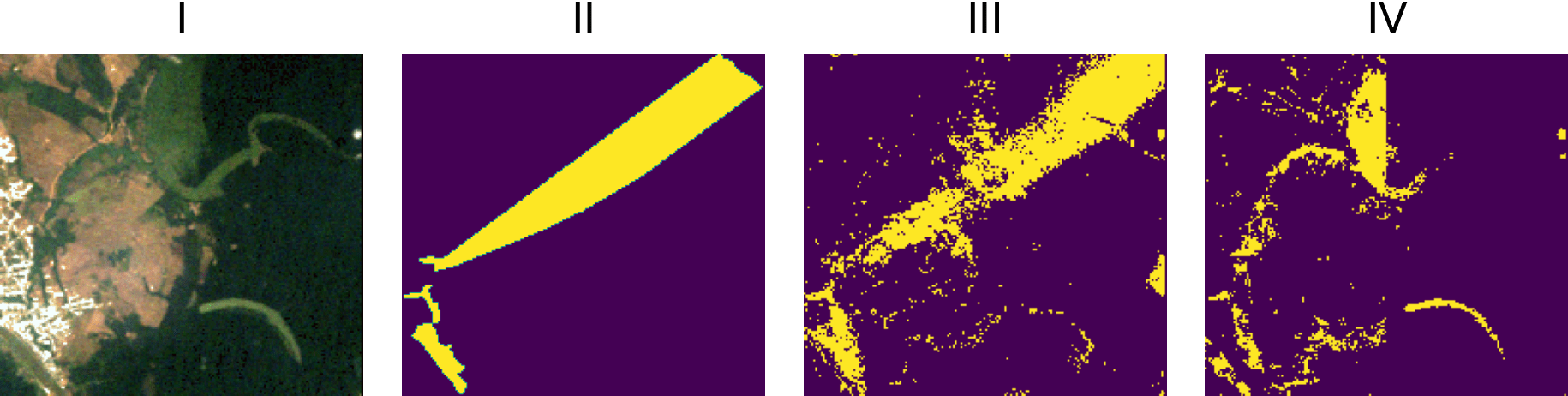}\caption{Results for Eirunepé, AM (1301407)}\end{figure}

\begin{figure}\centering\includegraphics[width=1\linewidth]{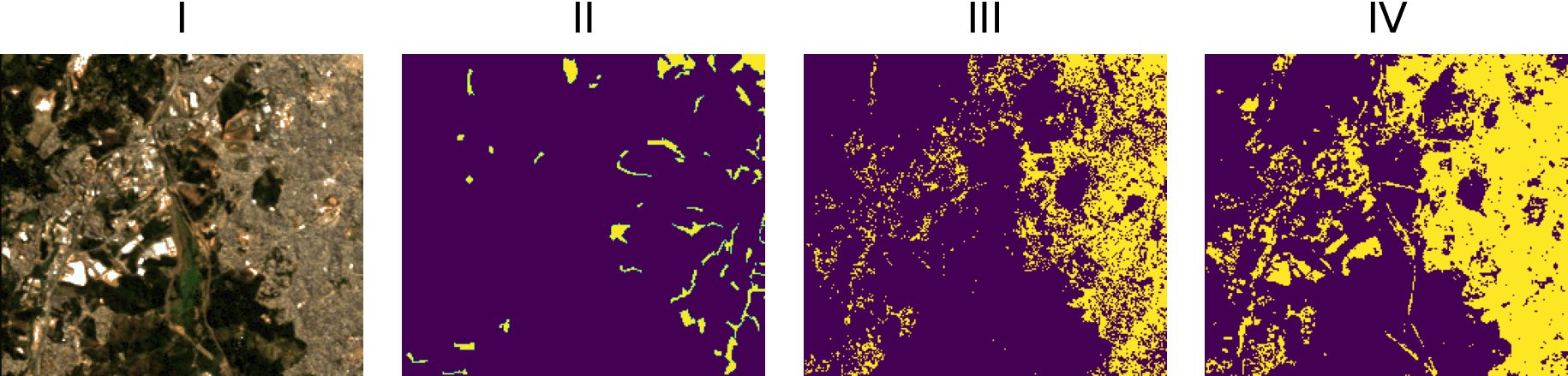}\caption{Results for Embu, SP (3515004)}\end{figure}

\begin{figure}\centering\includegraphics[width=1\linewidth]{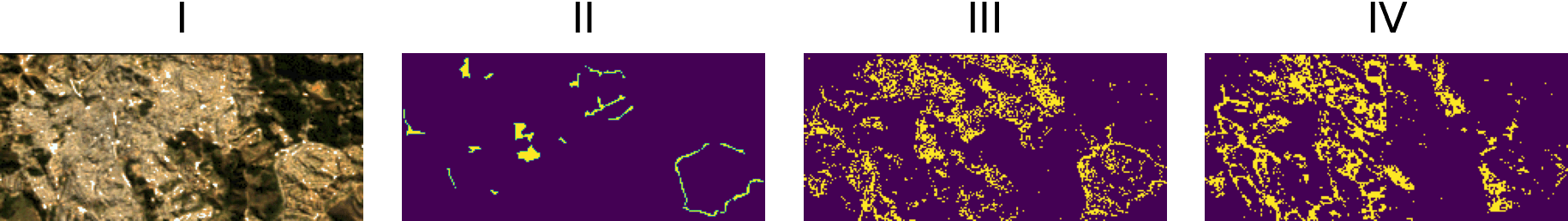}\caption{Results for Francisco Morato, SP (3516309)}\end{figure}

\begin{figure}\centering\includegraphics[width=1\linewidth]{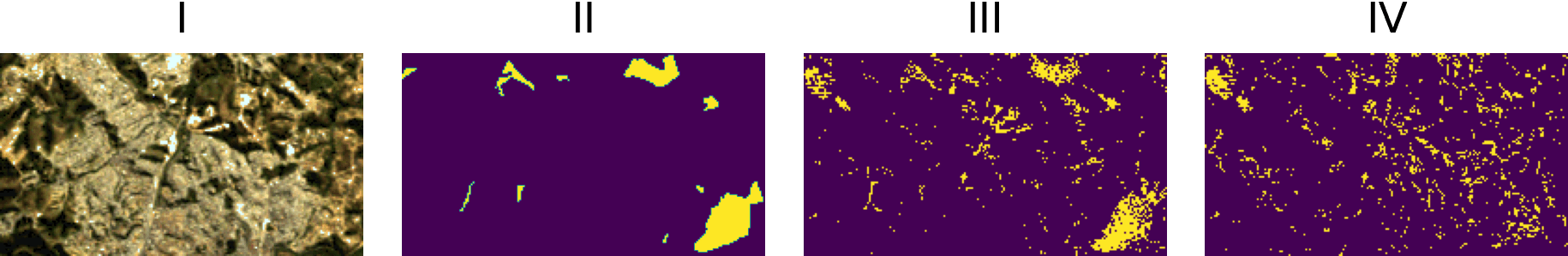}\caption{Results for Franco Da Rocha, SP (3516408)}\end{figure}

\begin{figure}\centering\includegraphics[width=1\linewidth]{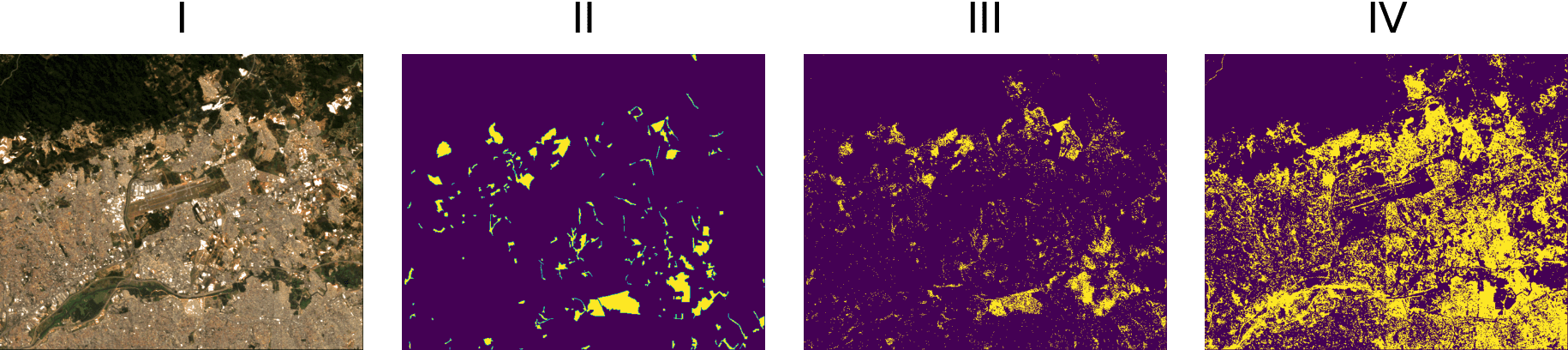}\caption{Results for Guarulhos, SP (3518800)}\end{figure}

\begin{figure}\centering\includegraphics[width=1\linewidth]{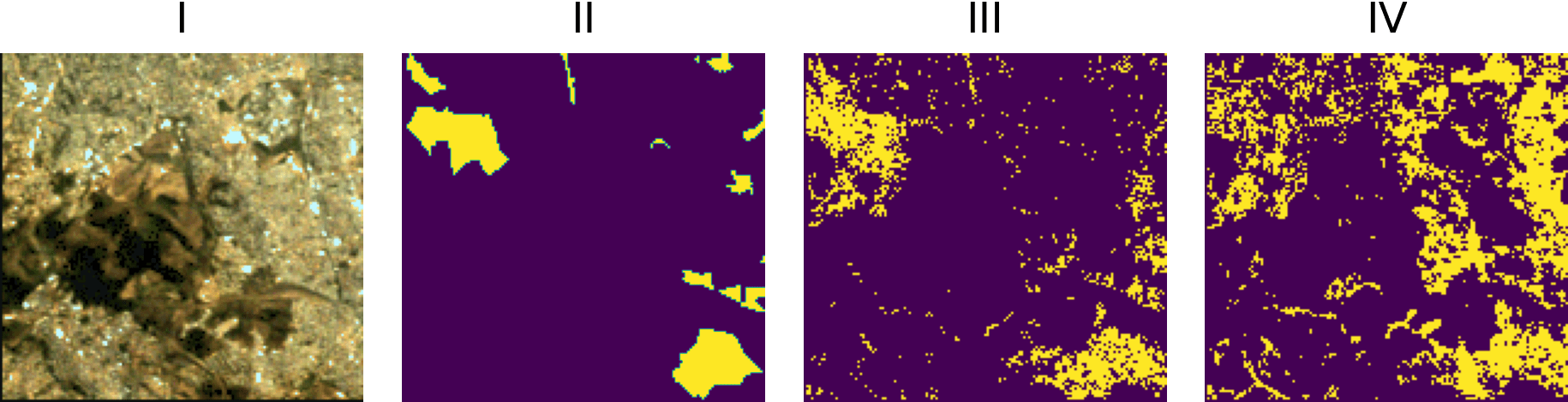}\caption{Results for Ibirité, MG (3129806)}\end{figure}

\begin{figure}\centering\includegraphics[width=1\linewidth]{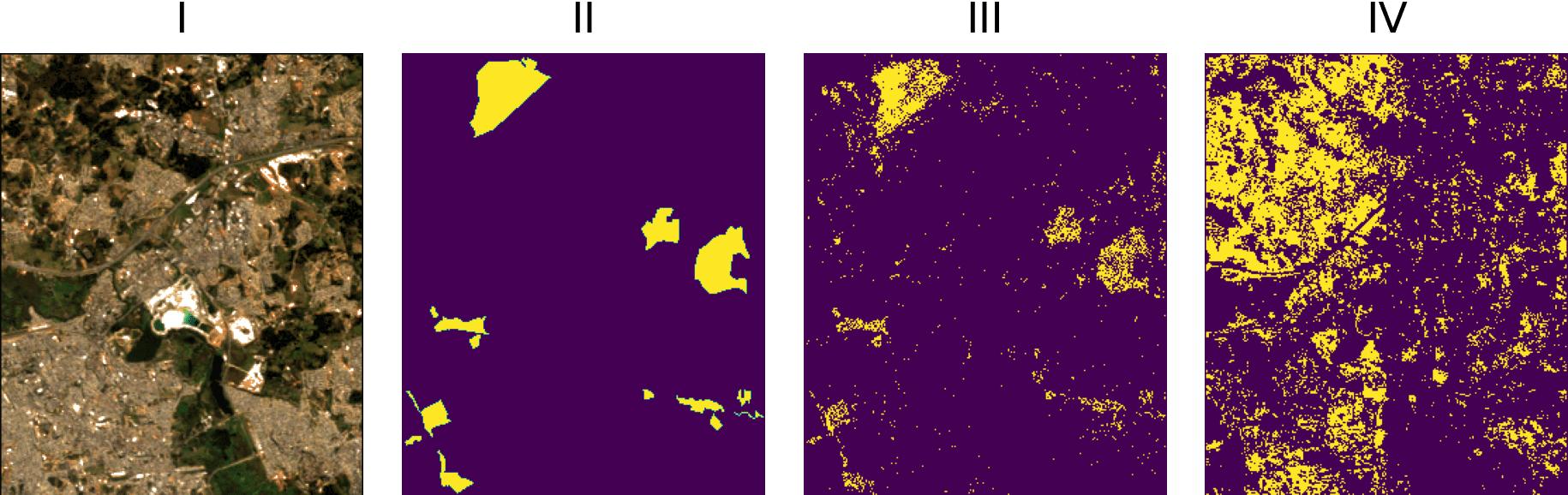}\caption{Results for Itaquaquecetuba, SP (3523107)}\end{figure}

\begin{figure}\centering\includegraphics[width=1\linewidth]{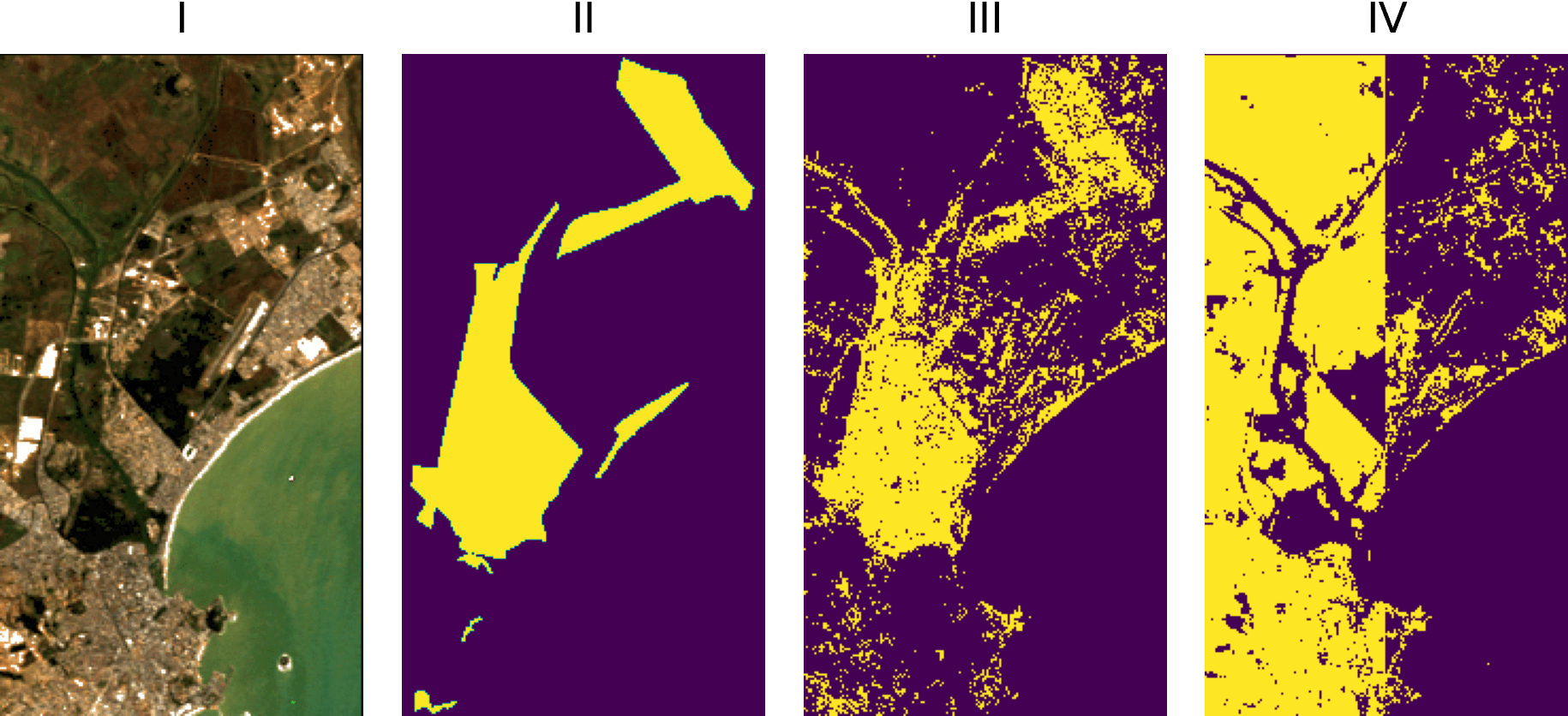}\caption{Results for Macaé, RJ (3302403)}\end{figure}

\begin{figure}\centering\includegraphics[width=1\linewidth]{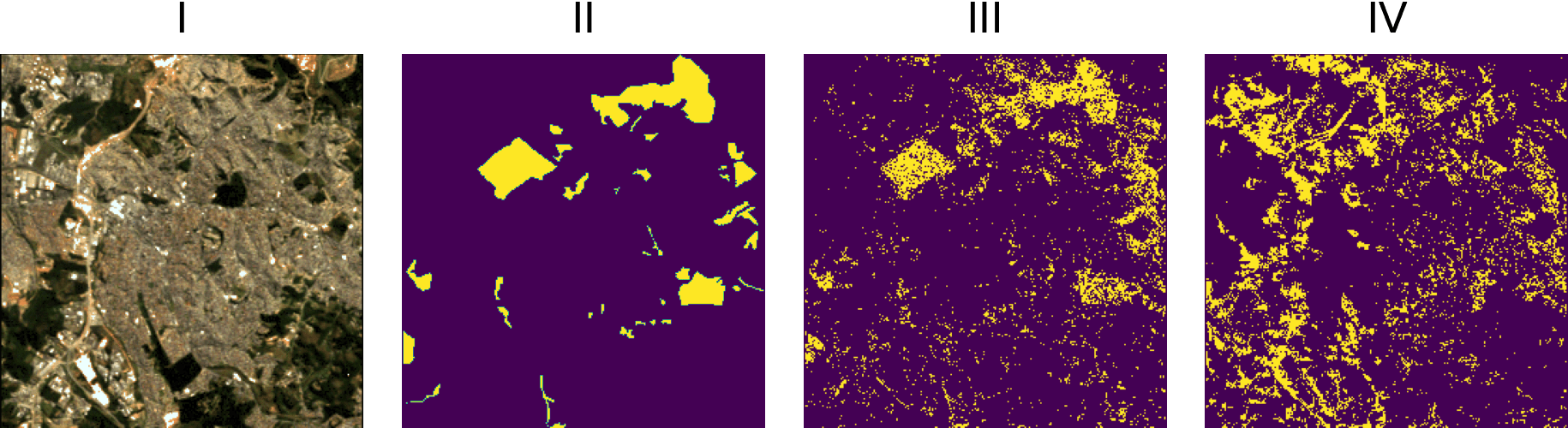}\caption{Results for Mauá, SP (3529401)}\end{figure}

\begin{figure}\centering\includegraphics[width=1\linewidth]{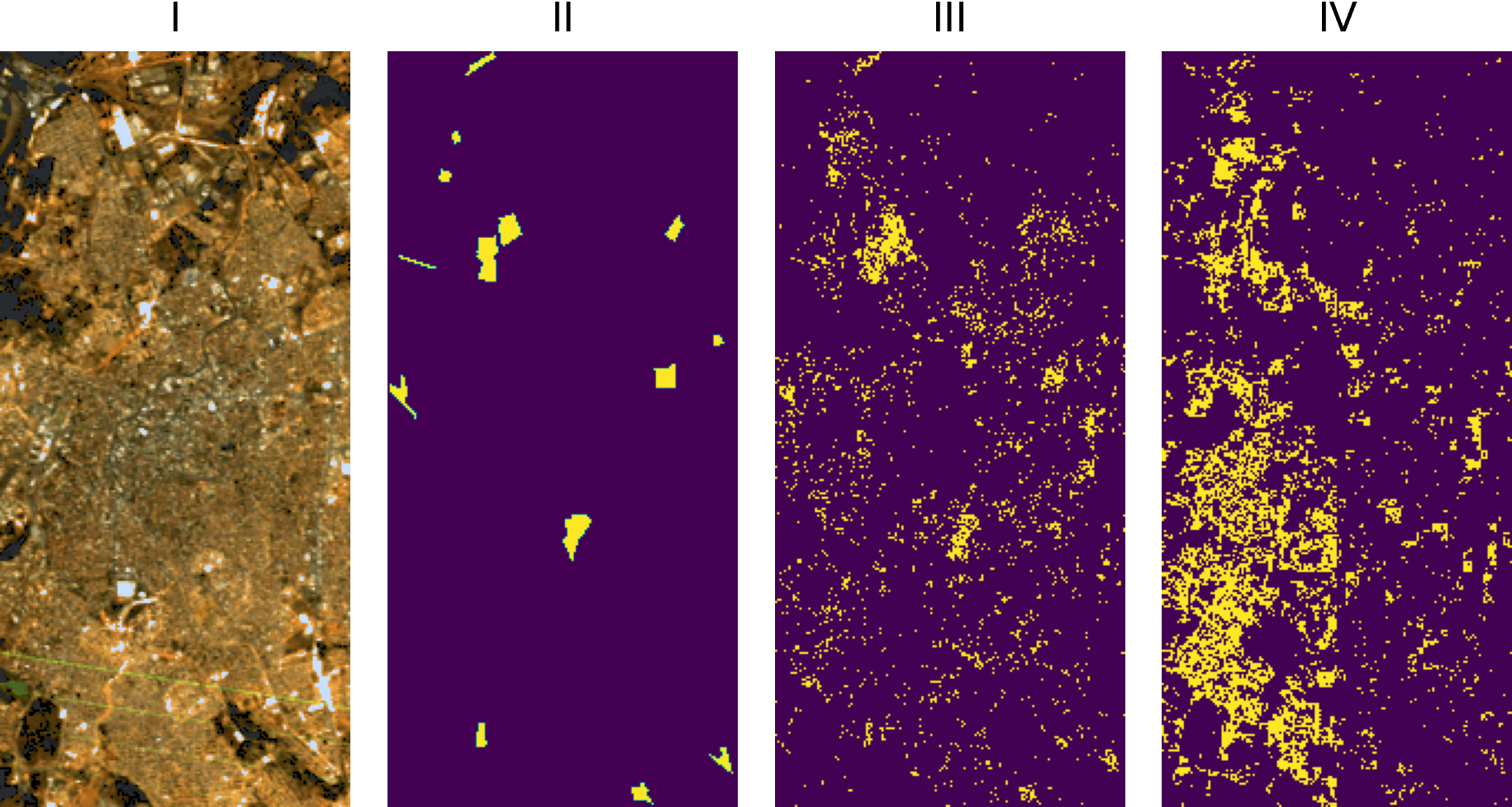}\caption{Results for Montes Claros, MG (3143302)}\end{figure}

\begin{figure}\centering\includegraphics[width=1\linewidth]{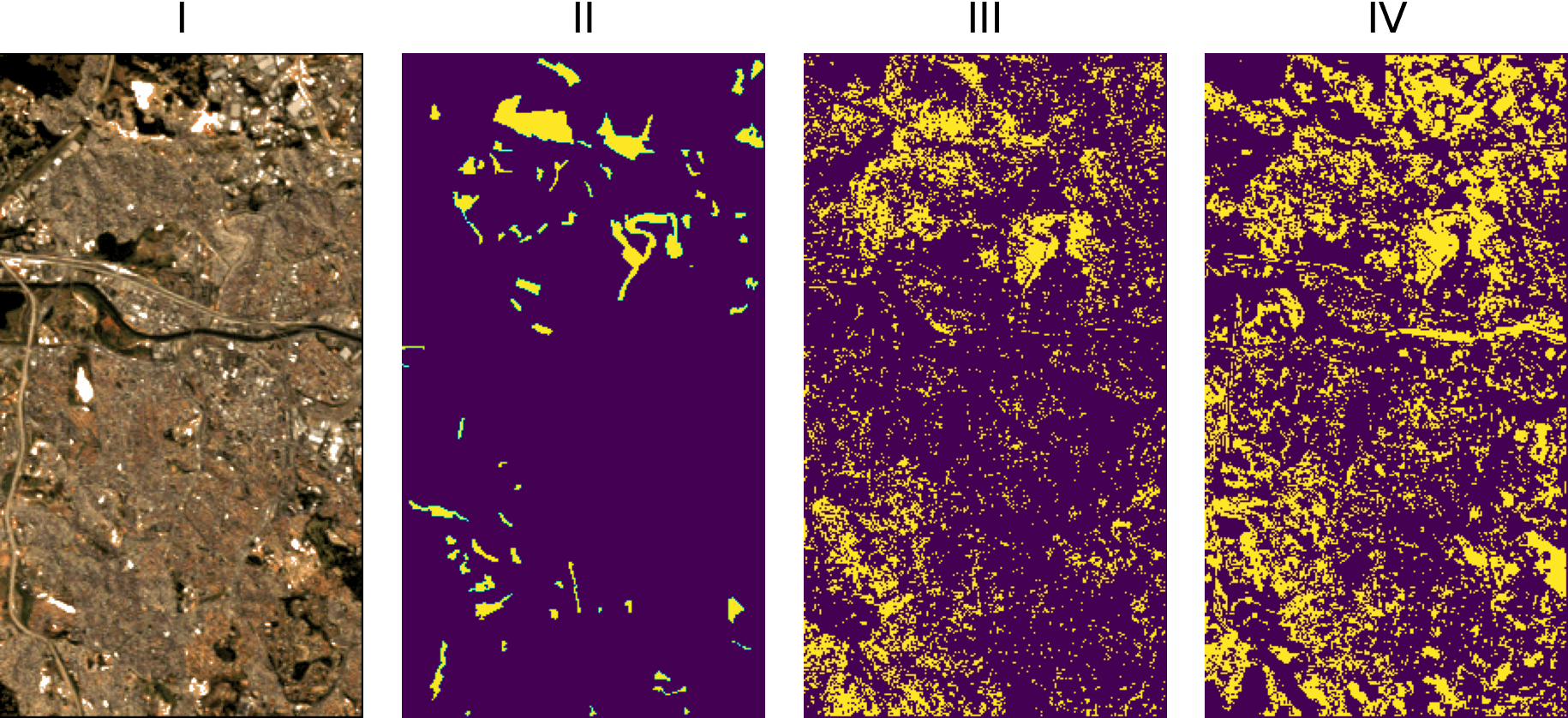}\caption{Results for Osasco, SP (3534401)}\end{figure}

\begin{figure}\centering\includegraphics[width=1\linewidth]{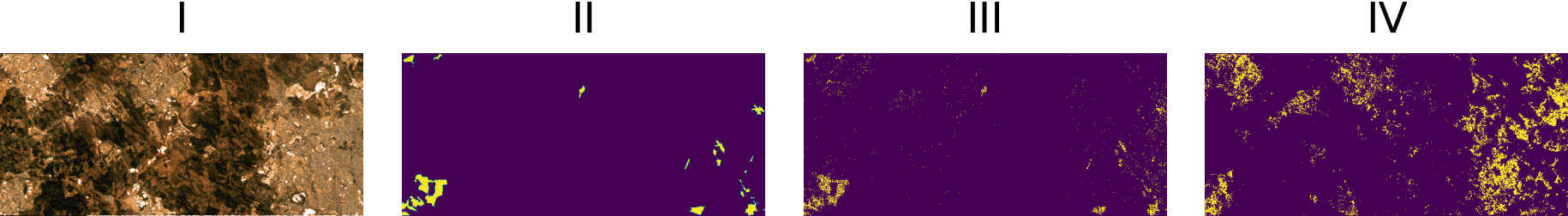}\caption{Results for Ribeirão Das Neves, MG (3154606)}\end{figure}

\begin{figure}\centering\includegraphics[width=1\linewidth]{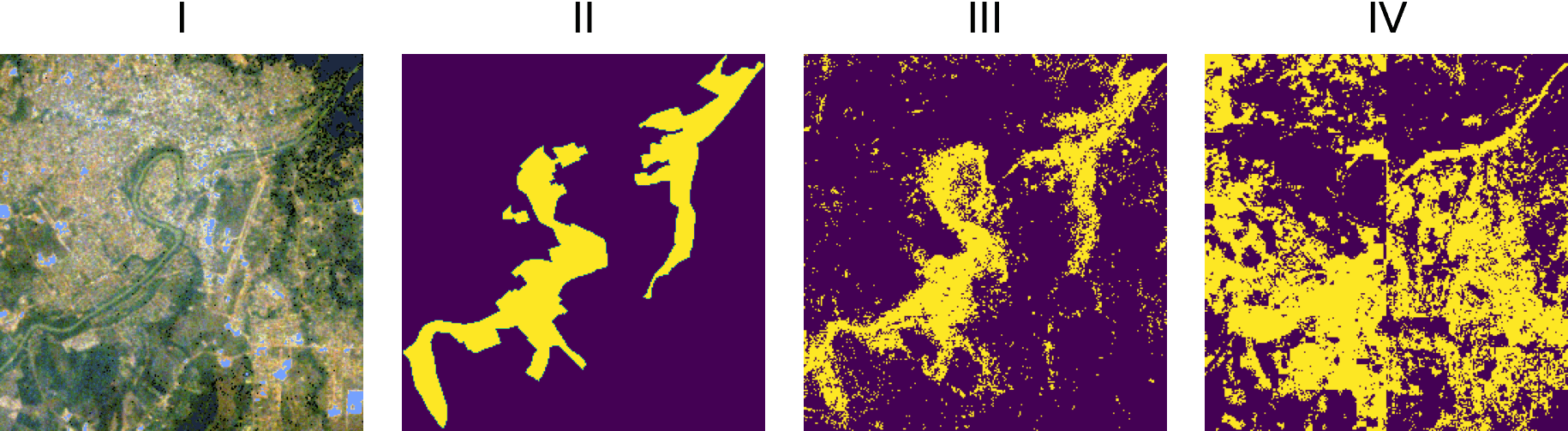}\caption{Results for Rio Branco, AC (1200401)}\end{figure}

\begin{figure}\centering\includegraphics[width=1\linewidth]{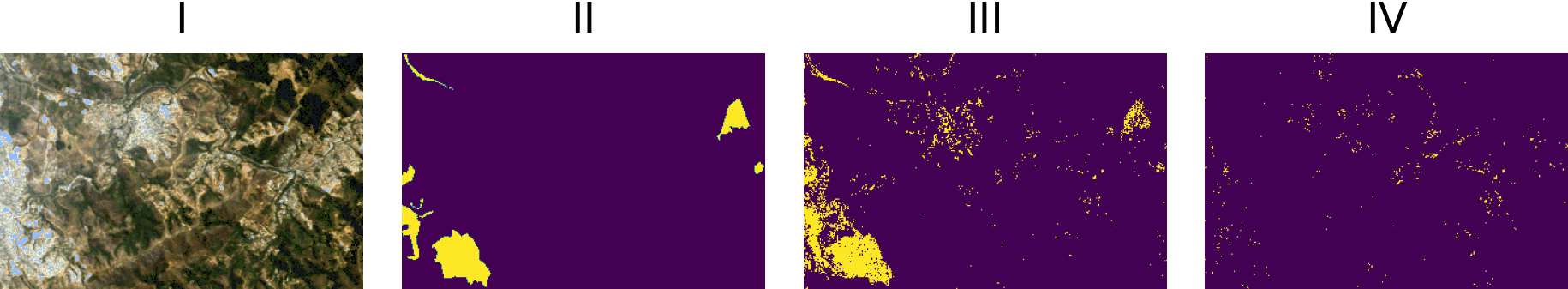}\caption{Results for Sabará, MG (3156700)}\end{figure}

\begin{figure}\centering\includegraphics[width=1\linewidth]{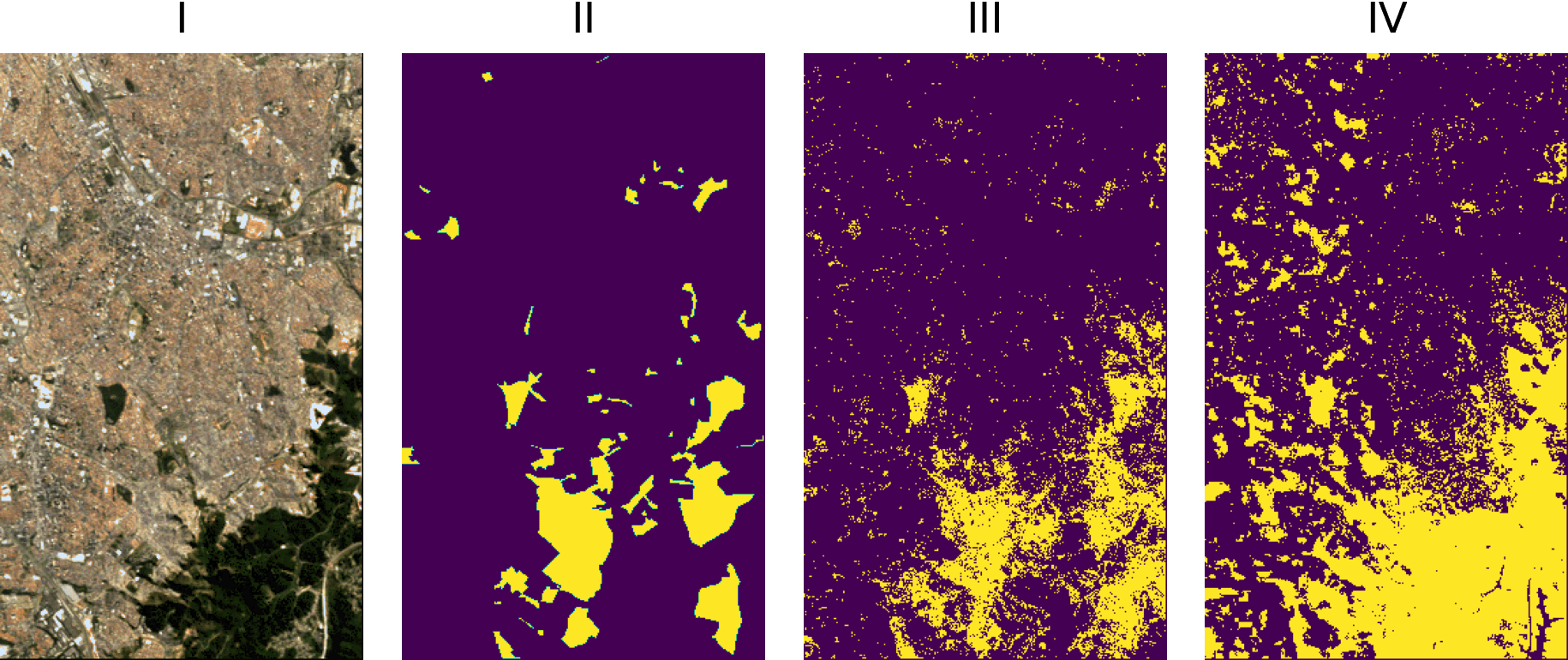}\caption{Results for Santo André, SP (3547809)}\end{figure}

\begin{figure}\centering\includegraphics[width=1\linewidth]{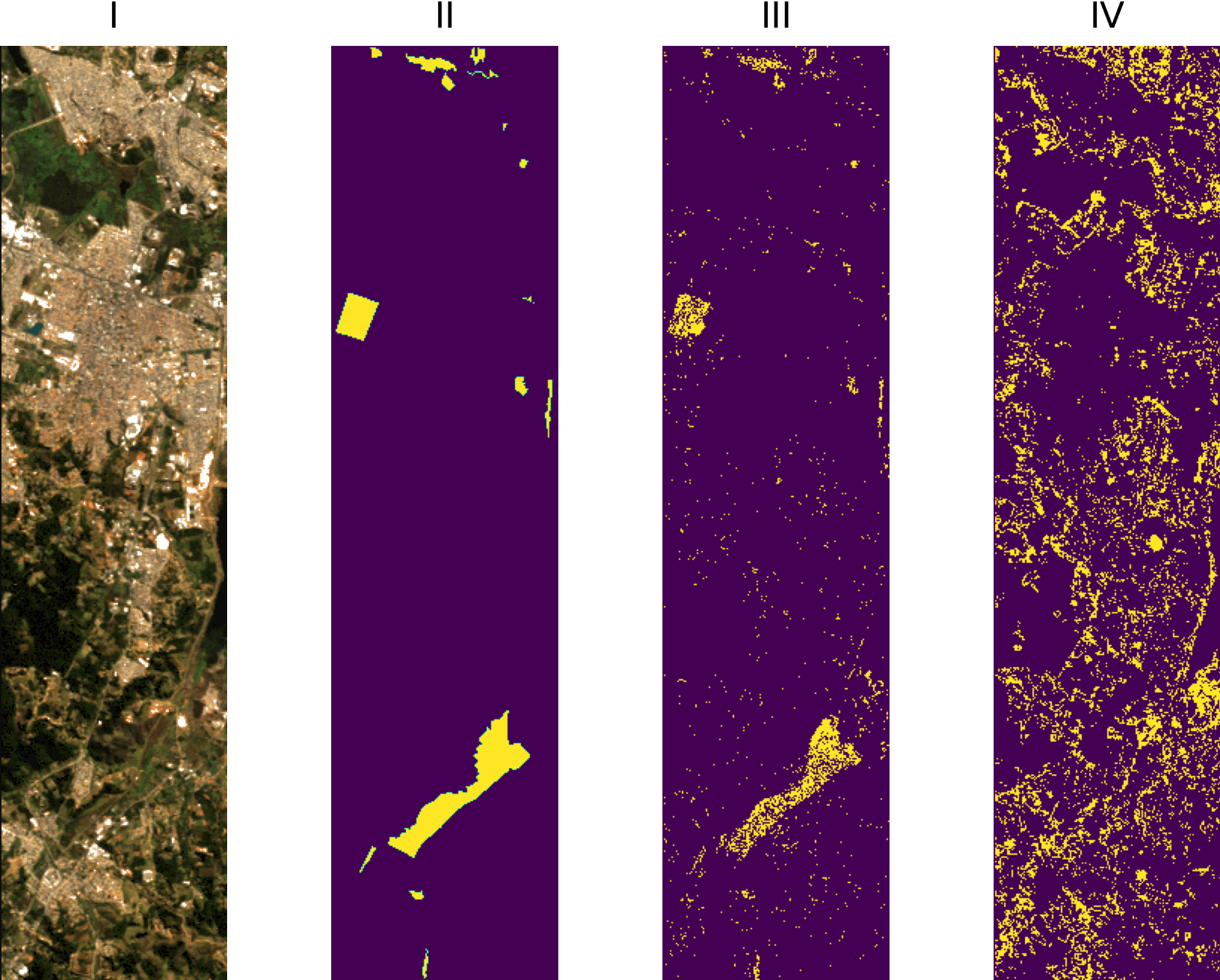}\caption{Results for Suzano, SP (3552502)}\end{figure}

\begin{figure}\centering\includegraphics[width=1\linewidth]{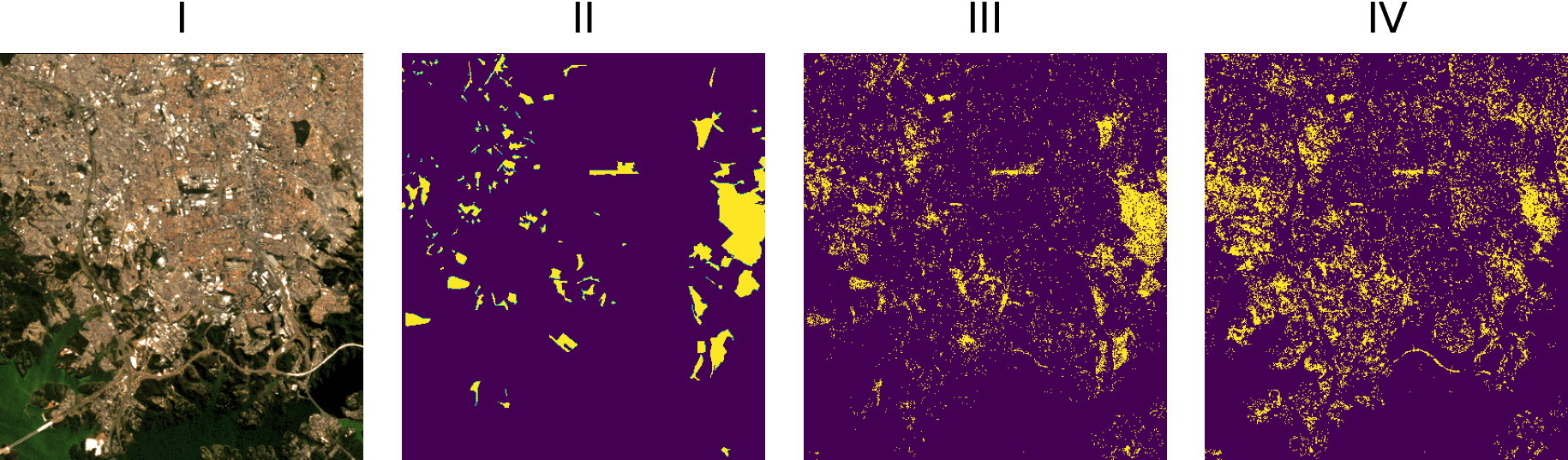}\caption{Results for São Bernardo Do Campo, SP (3548708)}\end{figure}

\begin{figure}\centering\includegraphics[width=1\linewidth]{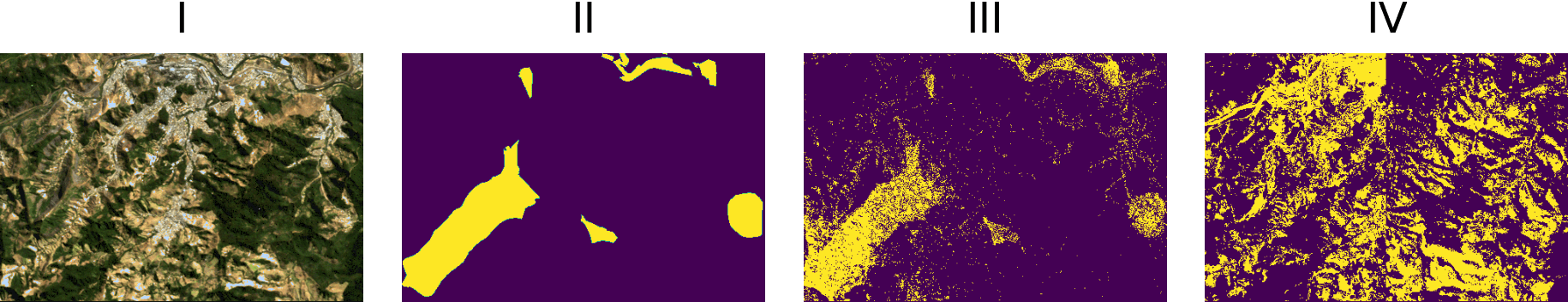}\caption{Results for Timóteo, MG (3168705)}\end{figure}

\begin{figure}\centering\includegraphics[width=1\linewidth]{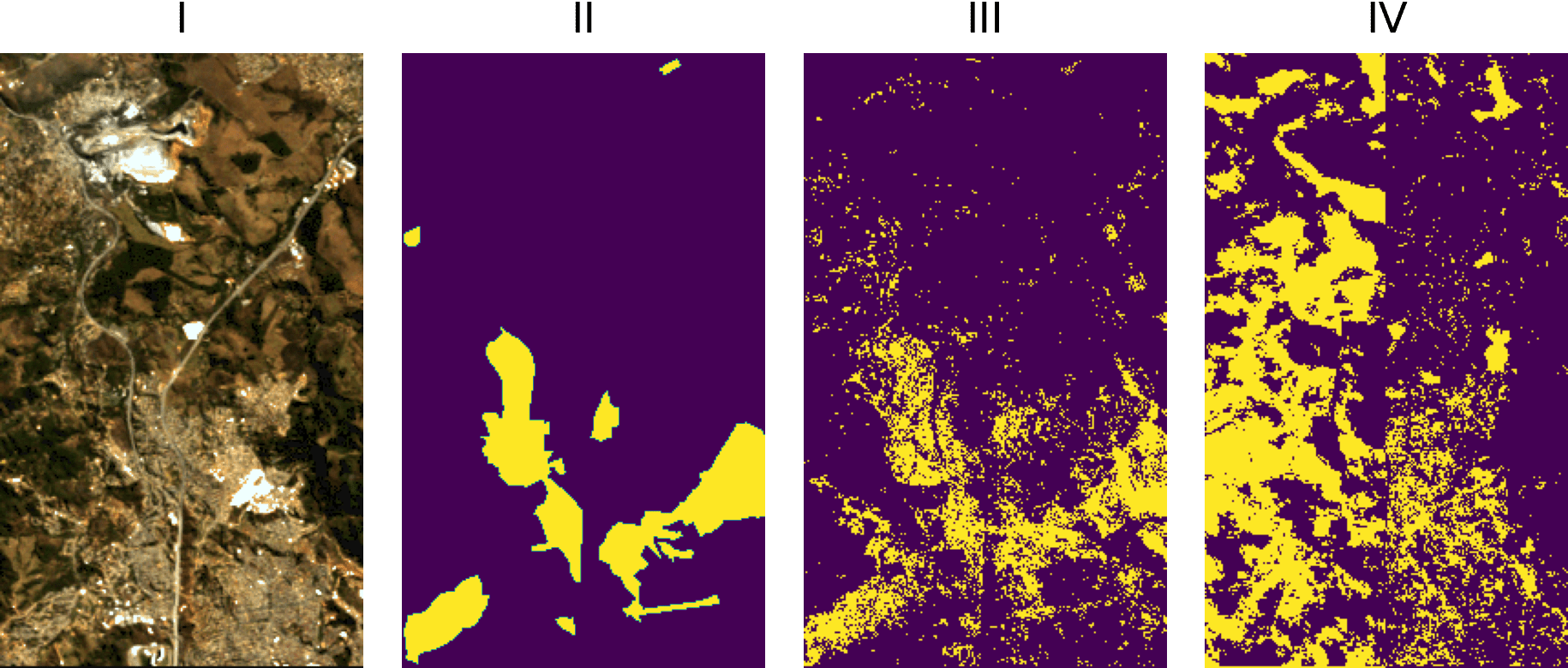}\caption{Results for Vespasiano, MG (3171204)}\end{figure}

\begin{figure}\centering\includegraphics[width=1\linewidth]{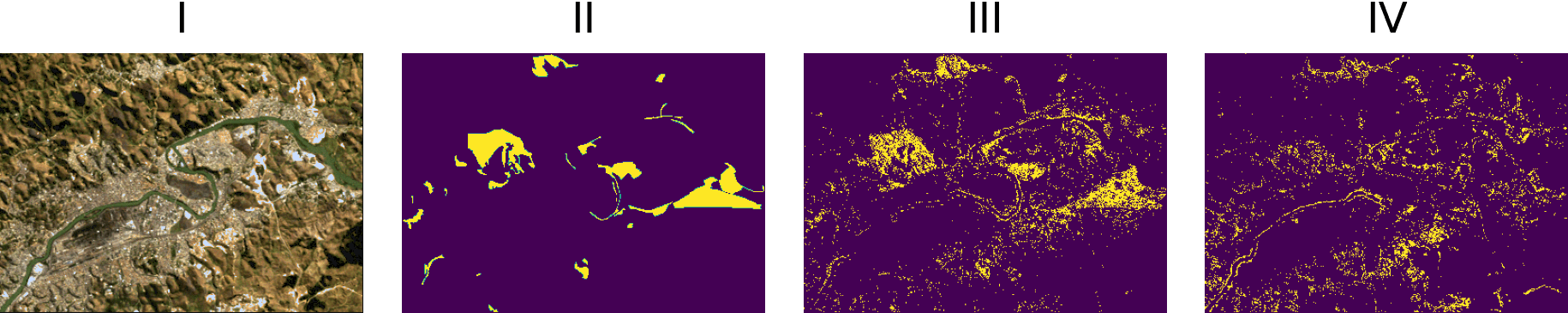}\caption{Results for Volta Redonda, RJ (3306305)}\end{figure}

\clearpage
\newpage

\subsubsection{84 locations}
\label{vis-84-locations}

\begin{figure}[h]\centering\includegraphics[width=1\linewidth]{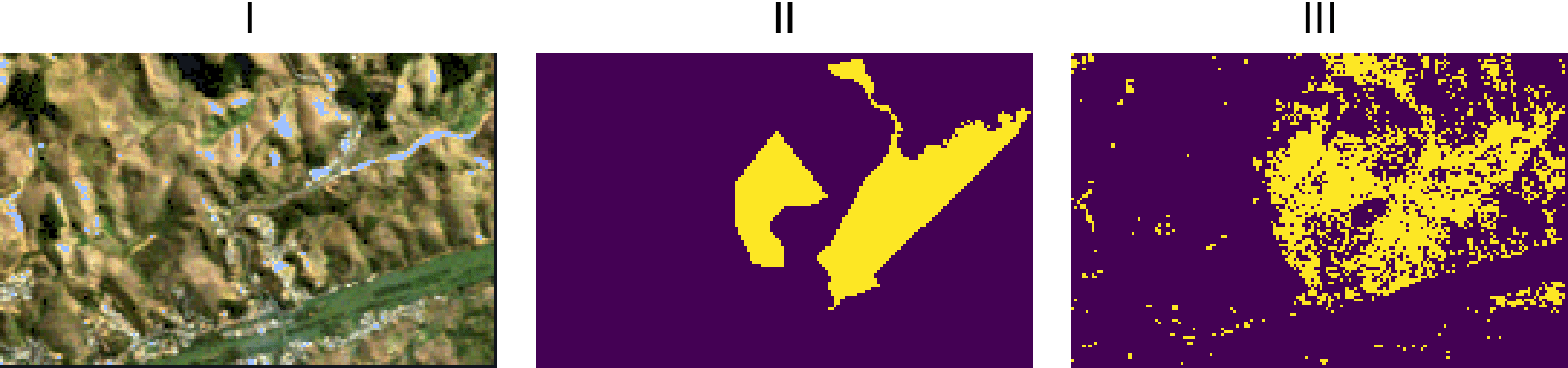}\caption{Results for Além Paraíba, MG (3101508)}\end{figure}

\begin{figure}[h]\centering\includegraphics[width=1\linewidth]{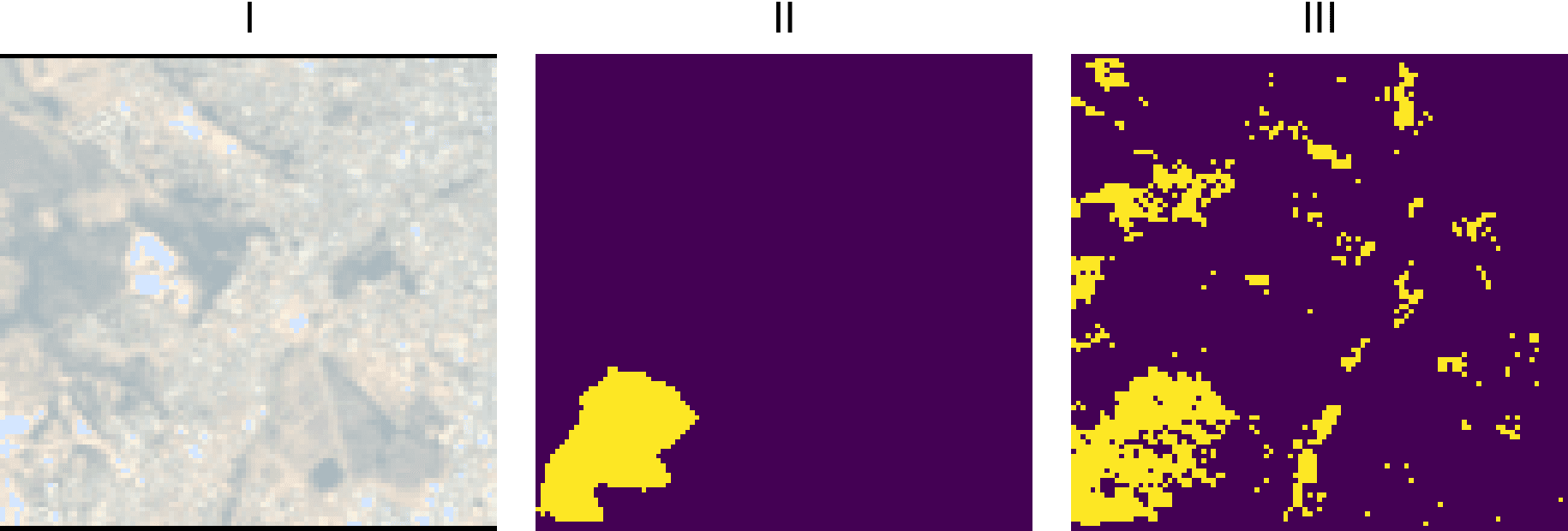}\caption{Results for Anápolis, GO (5201108)}
\label{fig_appendix_5201108}
\end{figure}

\begin{figure}[h]\centering\includegraphics[width=1\linewidth]{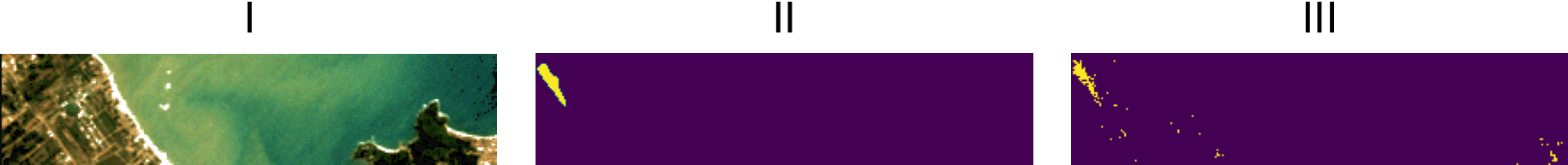}\caption{Results for Armação Dos Búzios, RJ (3300233)}\end{figure}

\begin{figure}[h]\centering\includegraphics[width=1\linewidth]{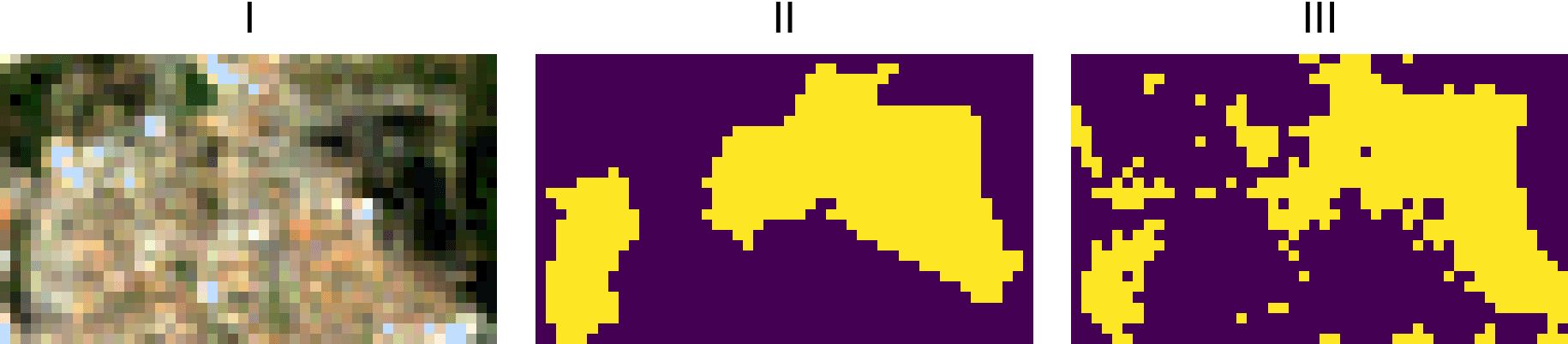}\caption{Results for Arraial Do Cabo, RJ (3300258)}
\label{fig_appendix_3300258}
\end{figure}

\begin{figure}\centering\includegraphics[width=1\linewidth]{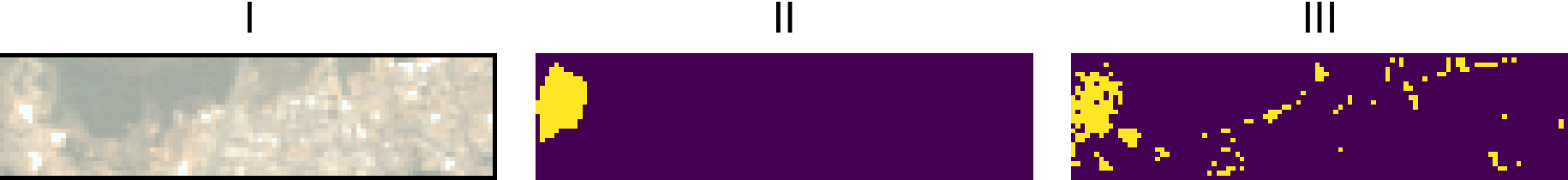}\caption{Results for Atibaia, SP (3504107)}\end{figure}

\begin{figure}[htbp]\centering\includegraphics[width=1\linewidth]{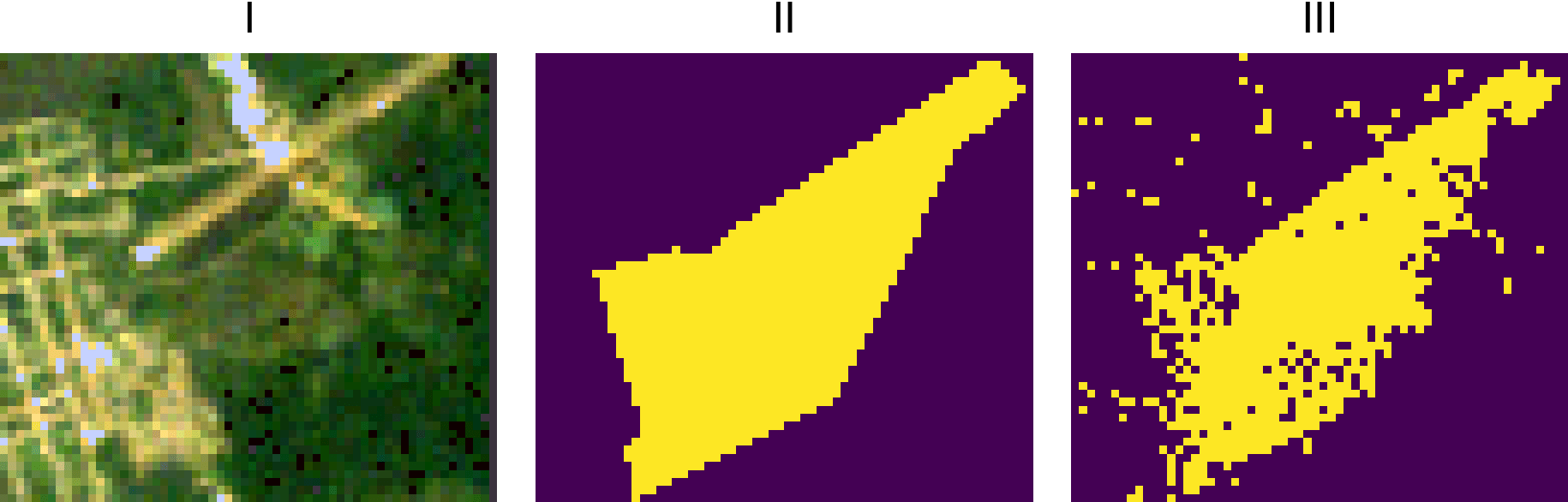}\caption{Results for Barreirinha, AM (1300508)}
\label{fig_appendix_1300508}
\end{figure}

\begin{figure}[htbp]\centering\includegraphics[width=1\linewidth]{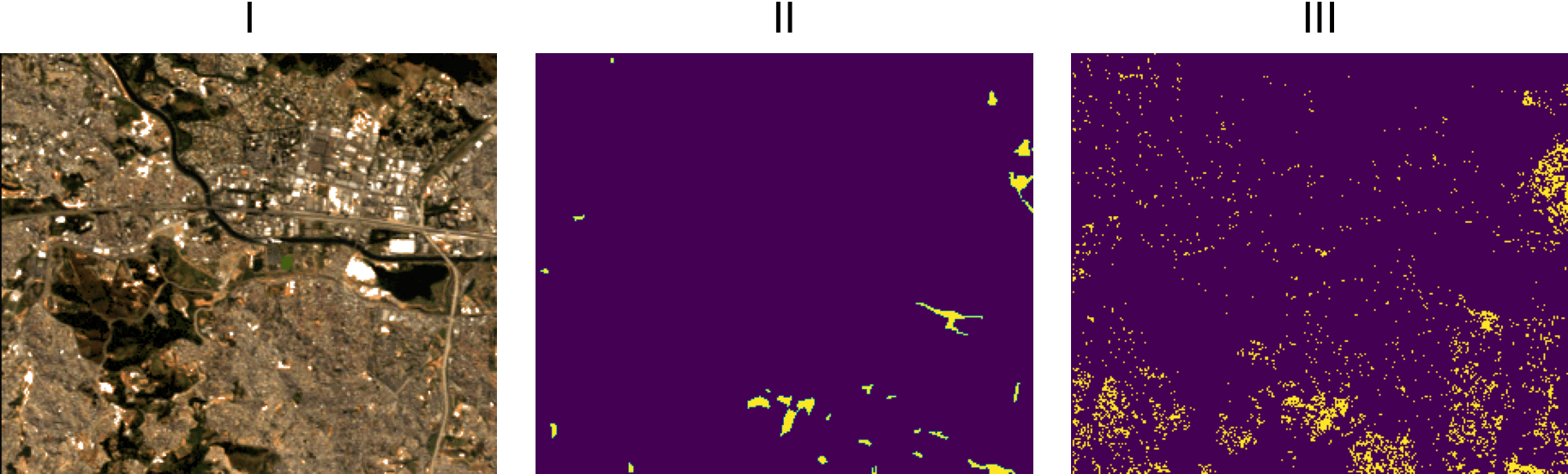}\caption{Results for Barueri, SP (3505708)}\end{figure}

\begin{figure}[htbp]\centering\includegraphics[width=1\linewidth]{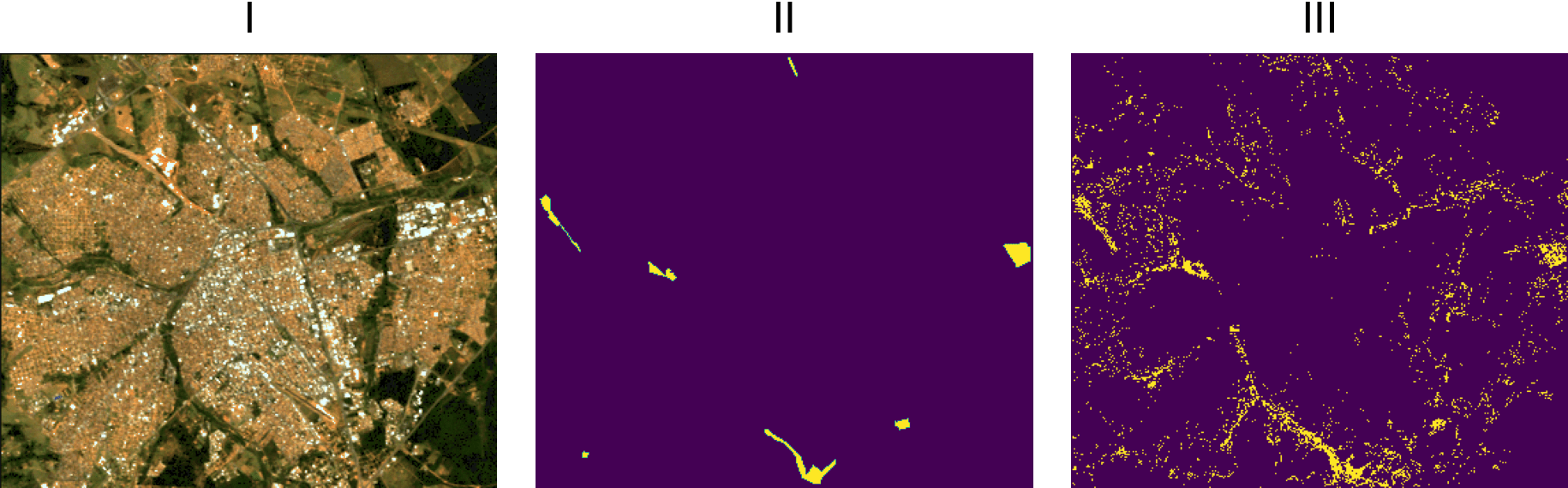}\caption{Results for Bauru, SP (3506003)}\end{figure}

\begin{figure}\centering\includegraphics[width=1\linewidth]{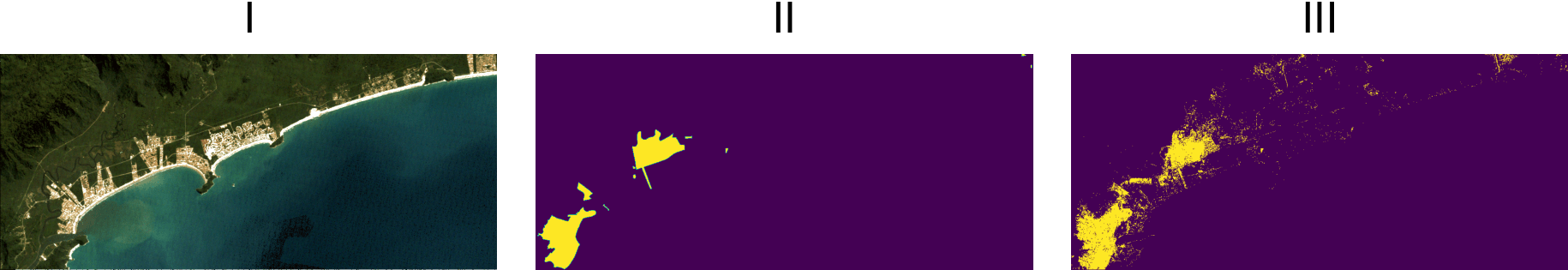}\caption{Results for Bertioga, SP (3506359)}\end{figure}

\begin{figure}\centering\includegraphics[width=1\linewidth]{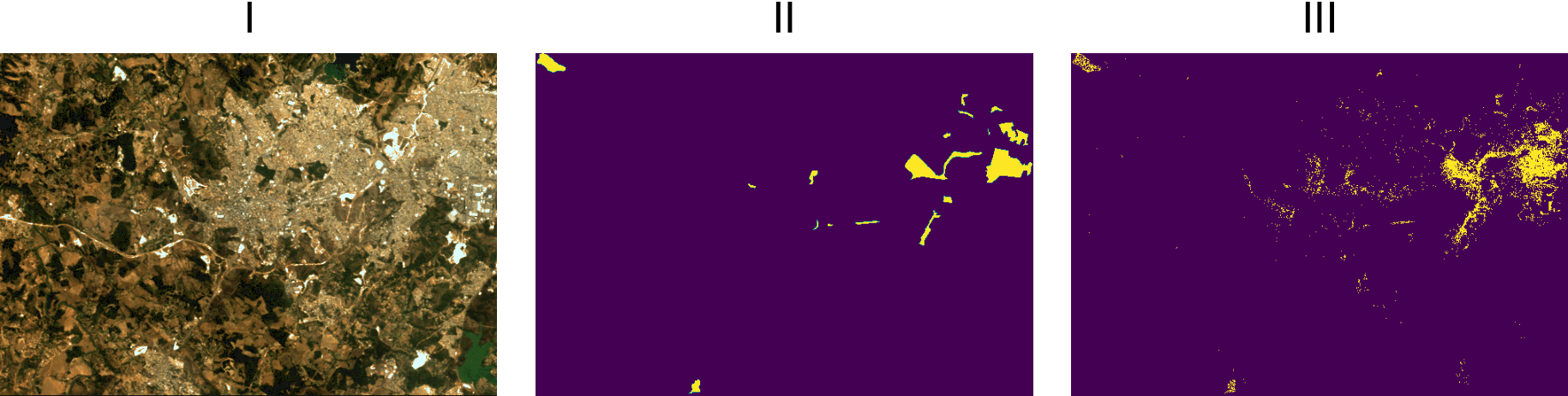}\caption{Results for Betim, MG (3106705)}\end{figure}

\begin{figure}\centering\includegraphics[width=1\linewidth]{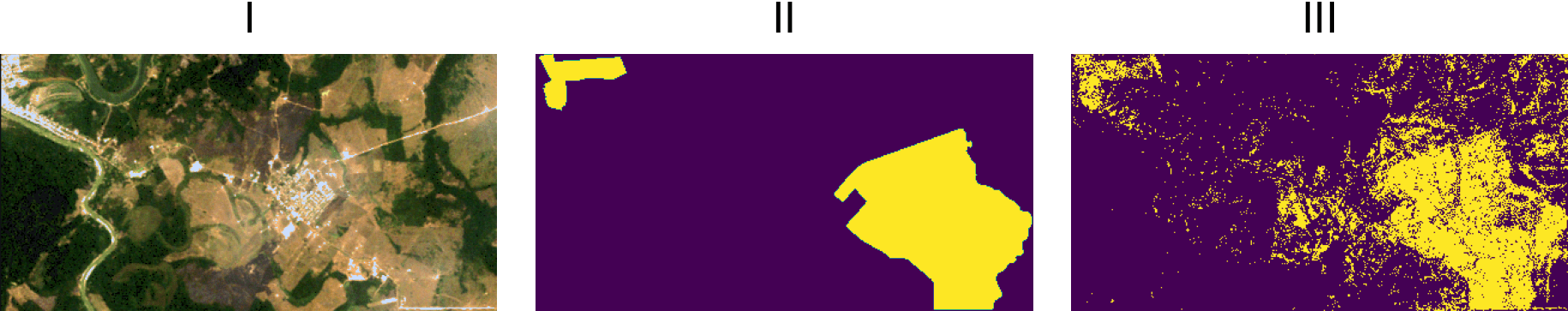}\caption{Results for Boca Do Acre, AM (1300706)}\end{figure}

\begin{figure}\centering\includegraphics[width=1\linewidth]{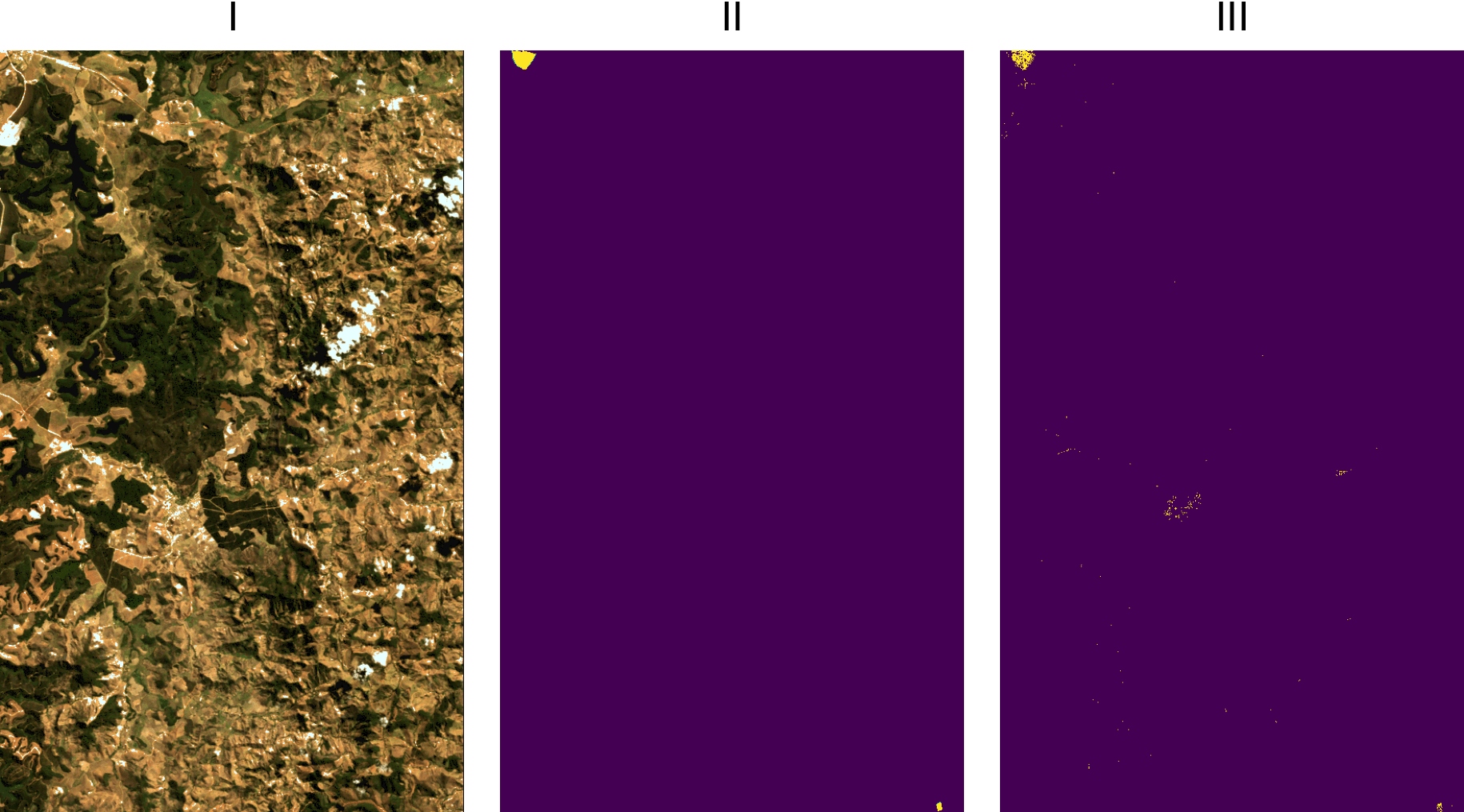}\caption{Results for Bom Jesus Do Galho, MG (3107802)}\end{figure}

\begin{figure}\centering\includegraphics[width=1\linewidth]{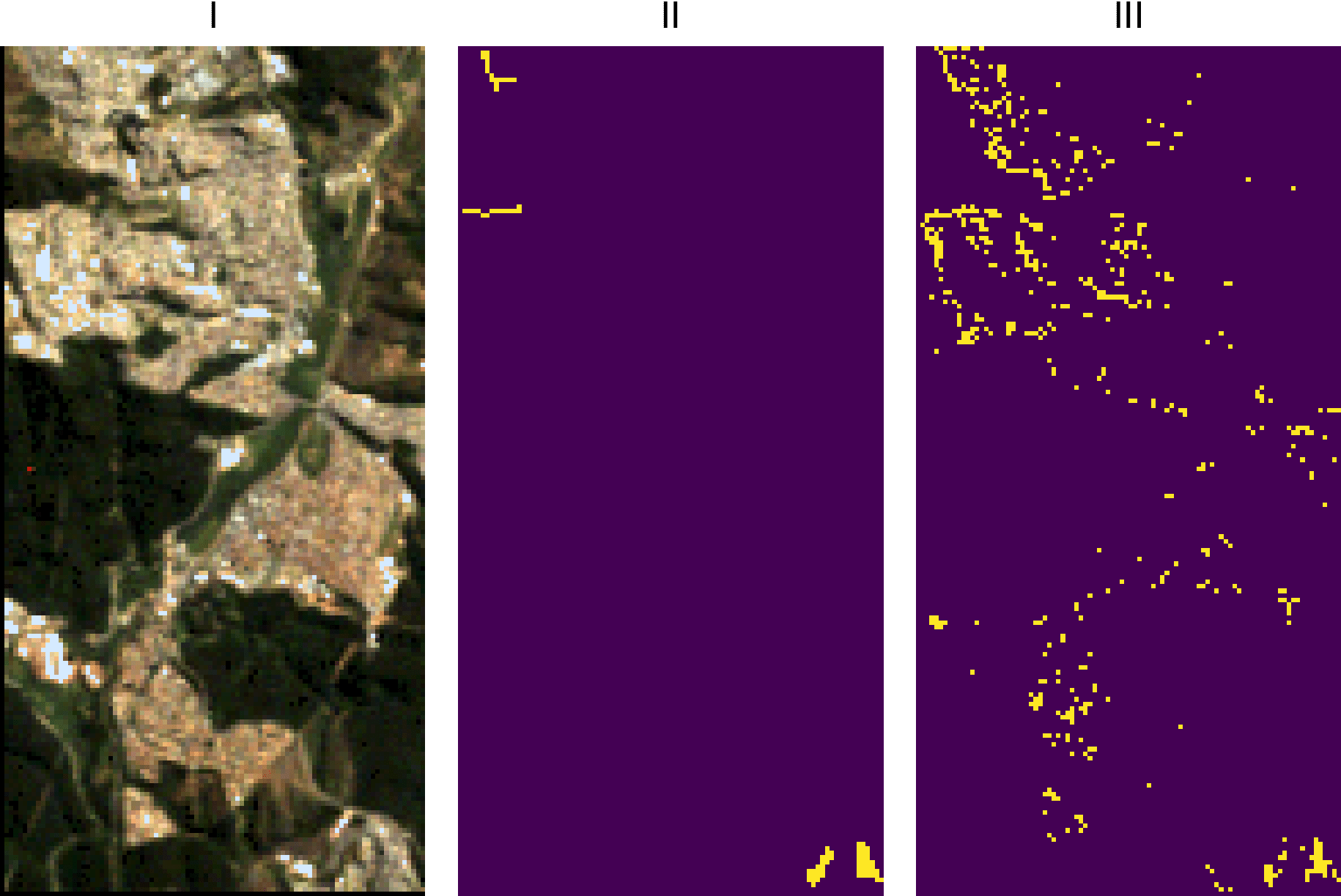}\caption{Results for Caieiras, SP (3509007)}\end{figure}

\begin{figure}\centering\includegraphics[width=1\linewidth]{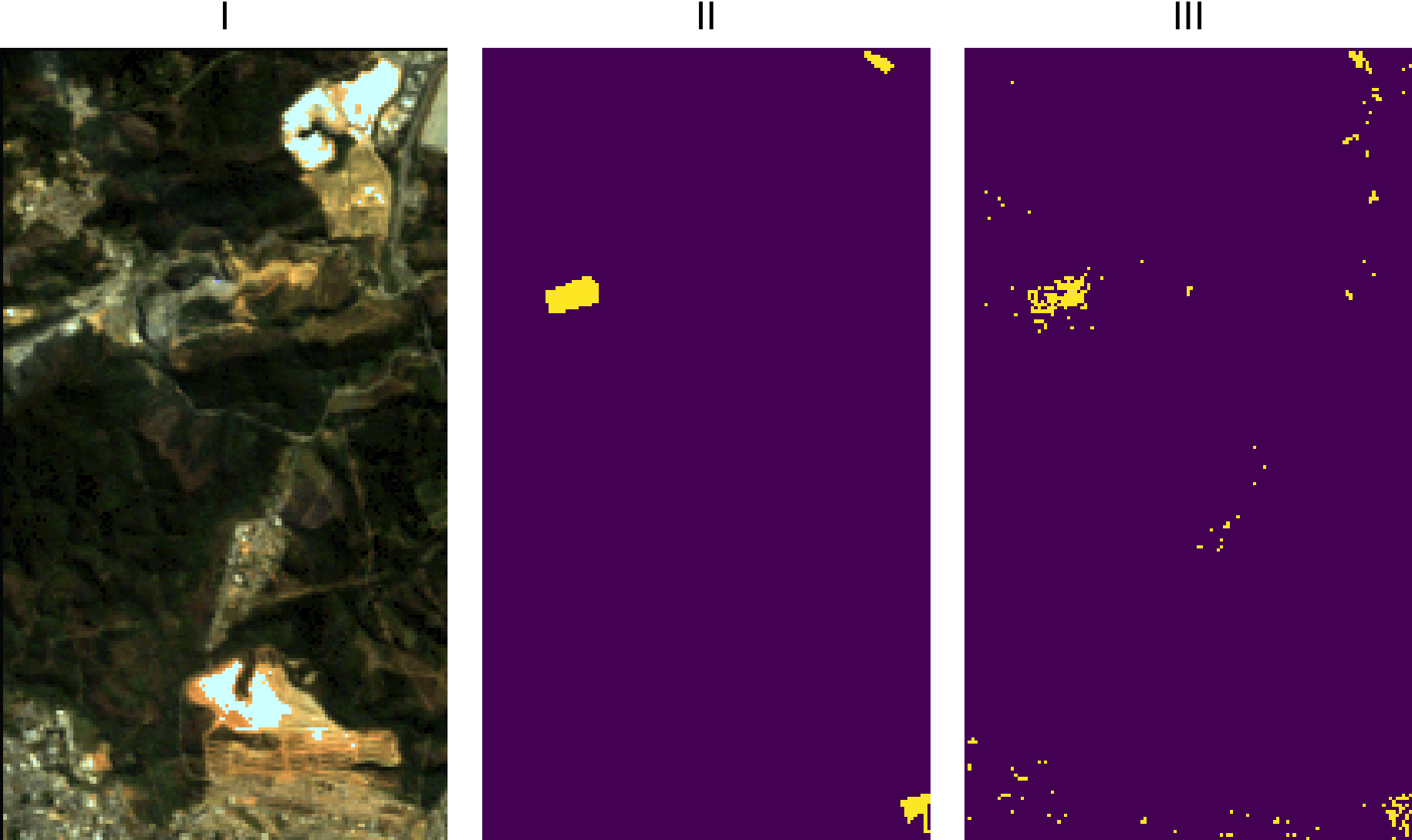}\caption{Results for Cajamar, SP (3509205)}\end{figure}

\begin{figure}\centering\includegraphics[width=1\linewidth]{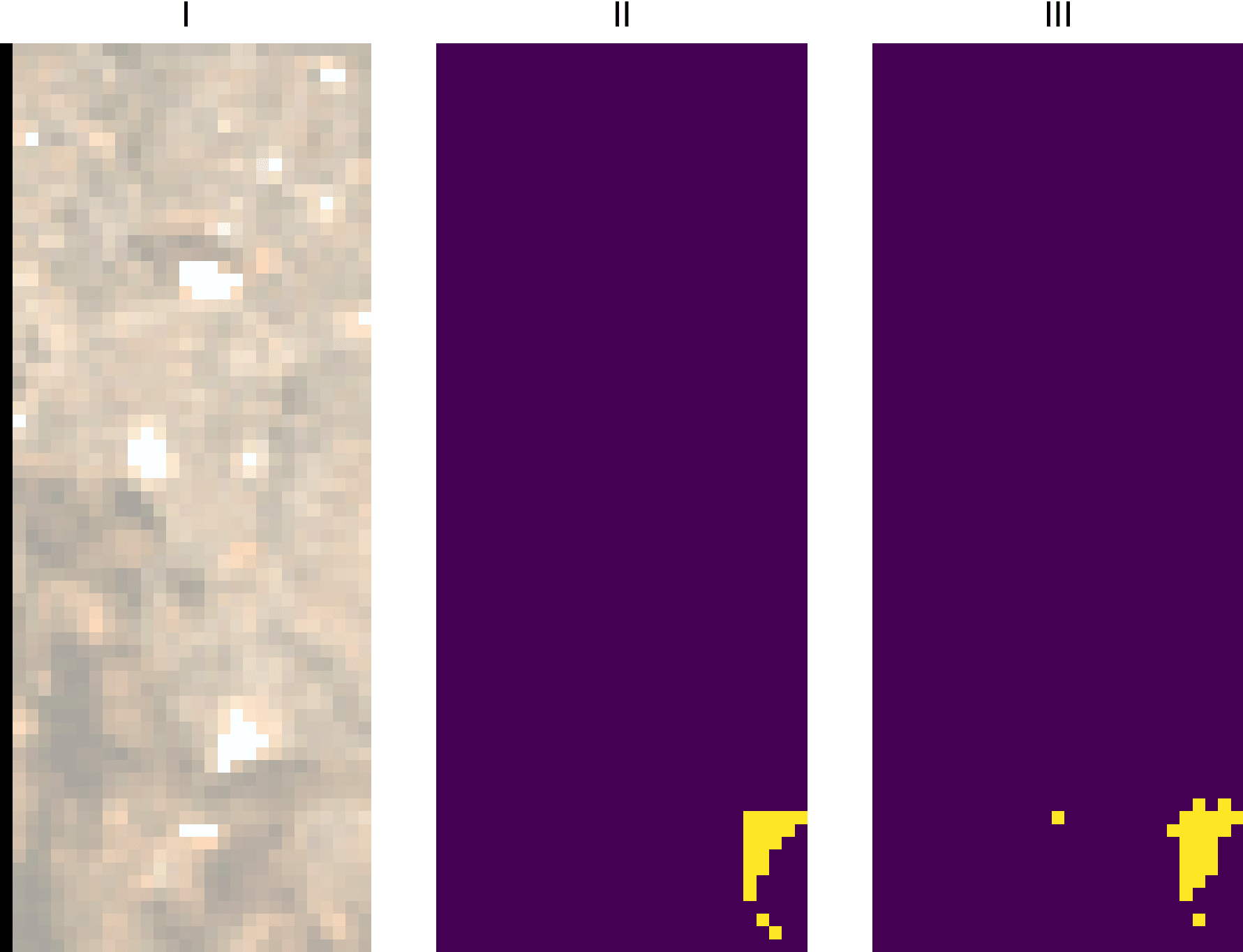}\caption{Results for Campo Belo, MG (3111200)}
\label{fig_appendix_3111200}
\end{figure}

\begin{figure}\centering\includegraphics[width=1\linewidth]{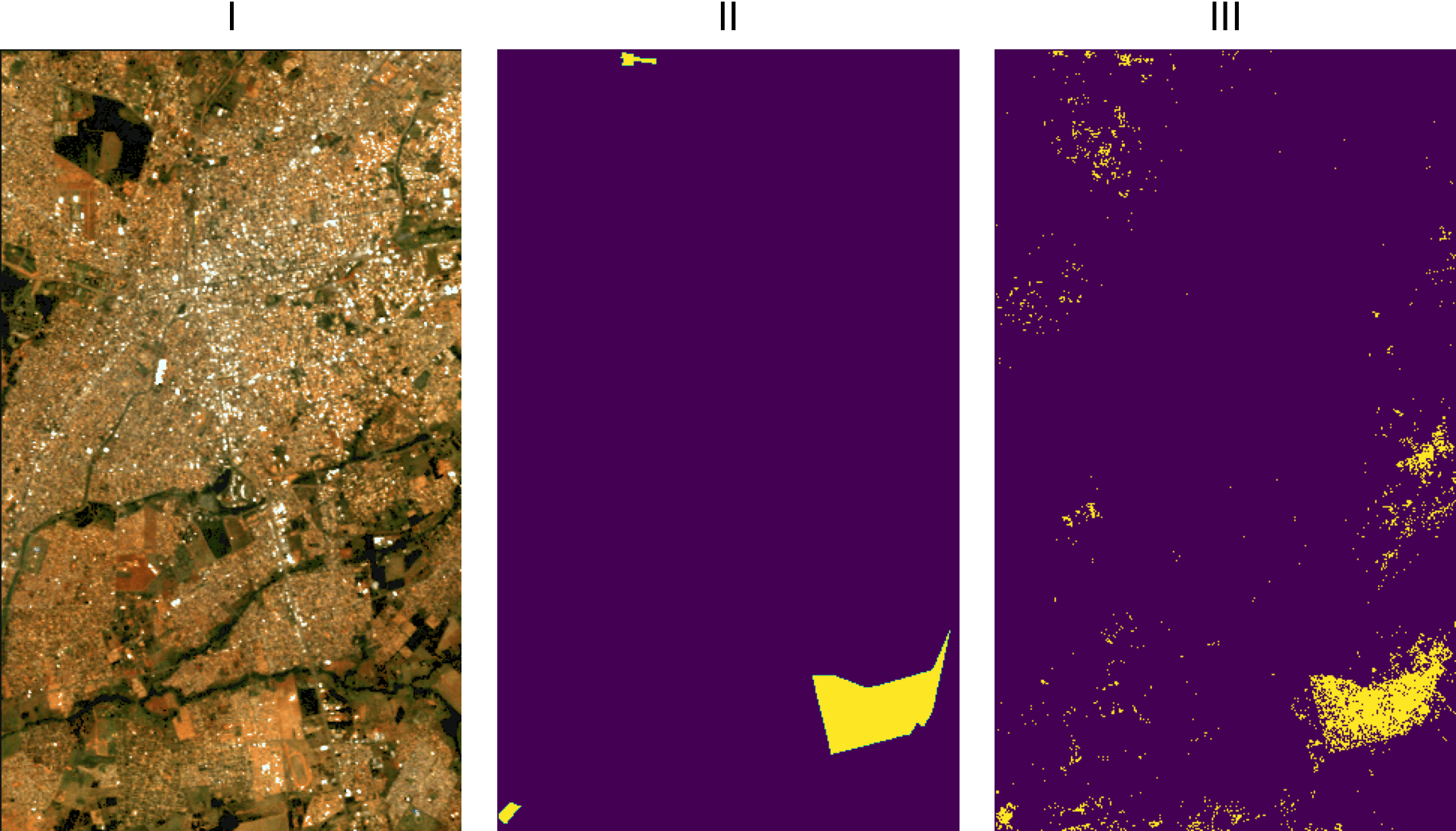}\caption{Results for Campo Grande, MS (5002704)}\end{figure}

\begin{figure}\centering\includegraphics[width=1\linewidth]{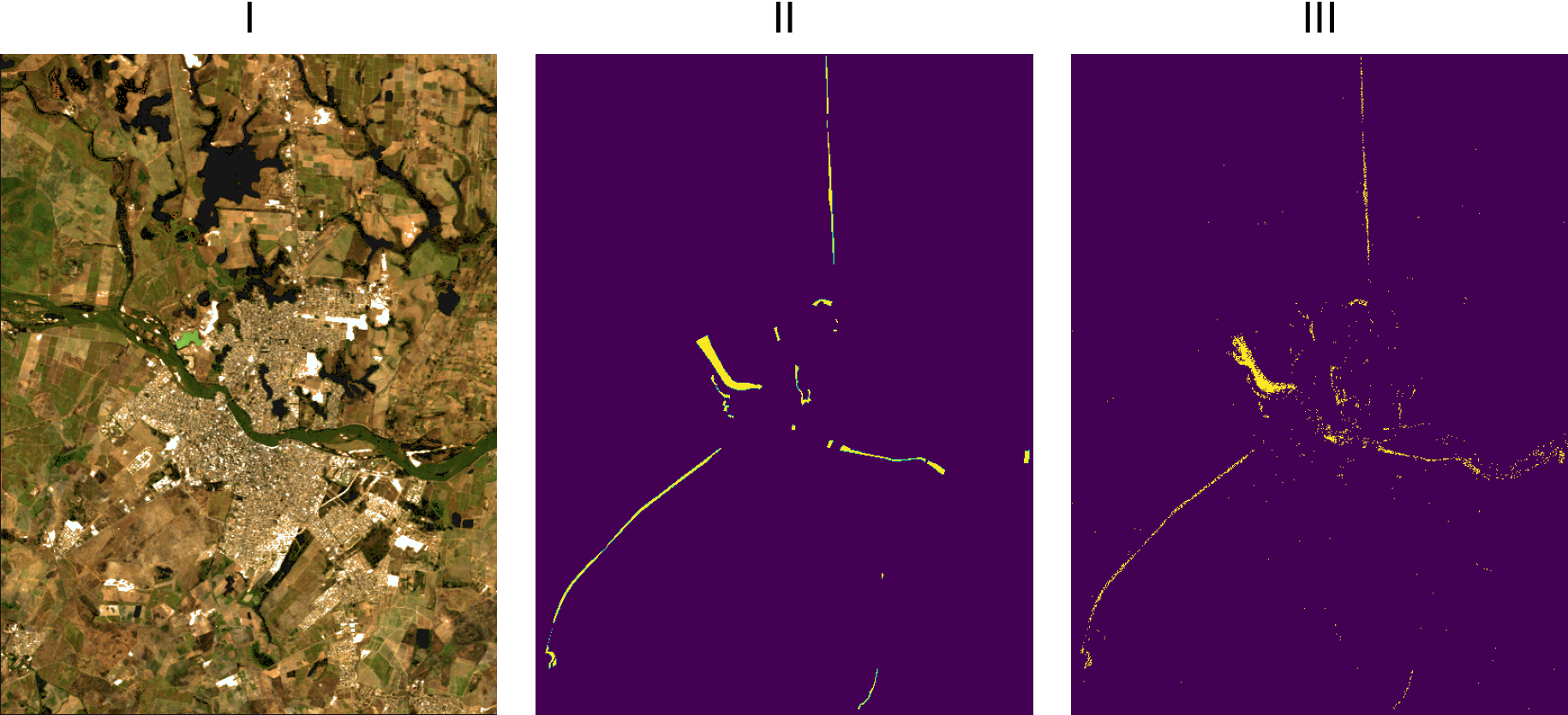}\caption{Results for Campos Dos Goytacazes, RJ (3301009)}\end{figure}

\begin{figure}\centering\includegraphics[width=1\linewidth]{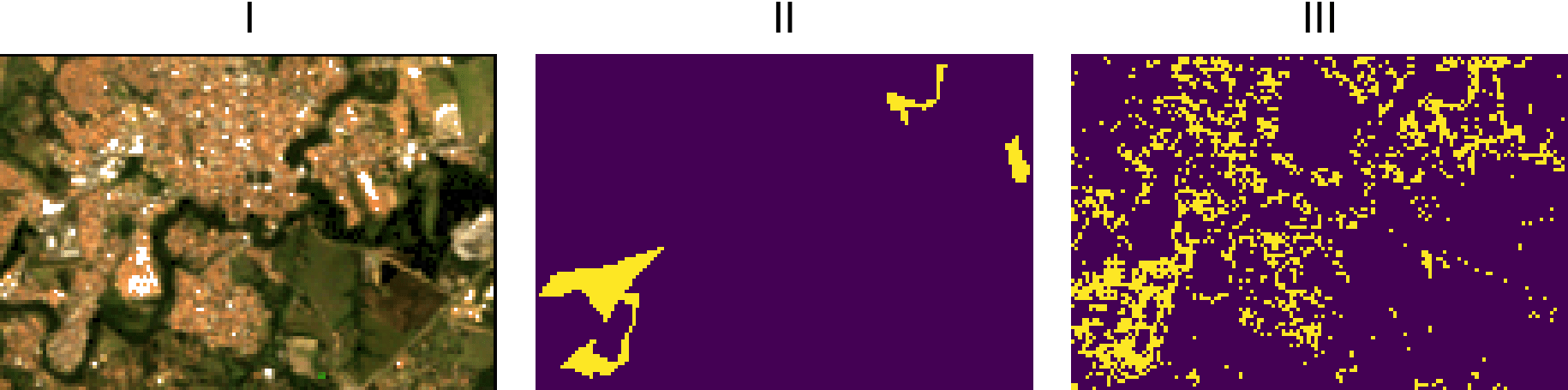}\caption{Results for Capivari, SP (3510401)}\end{figure}

\begin{figure}\centering\includegraphics[width=1\linewidth]{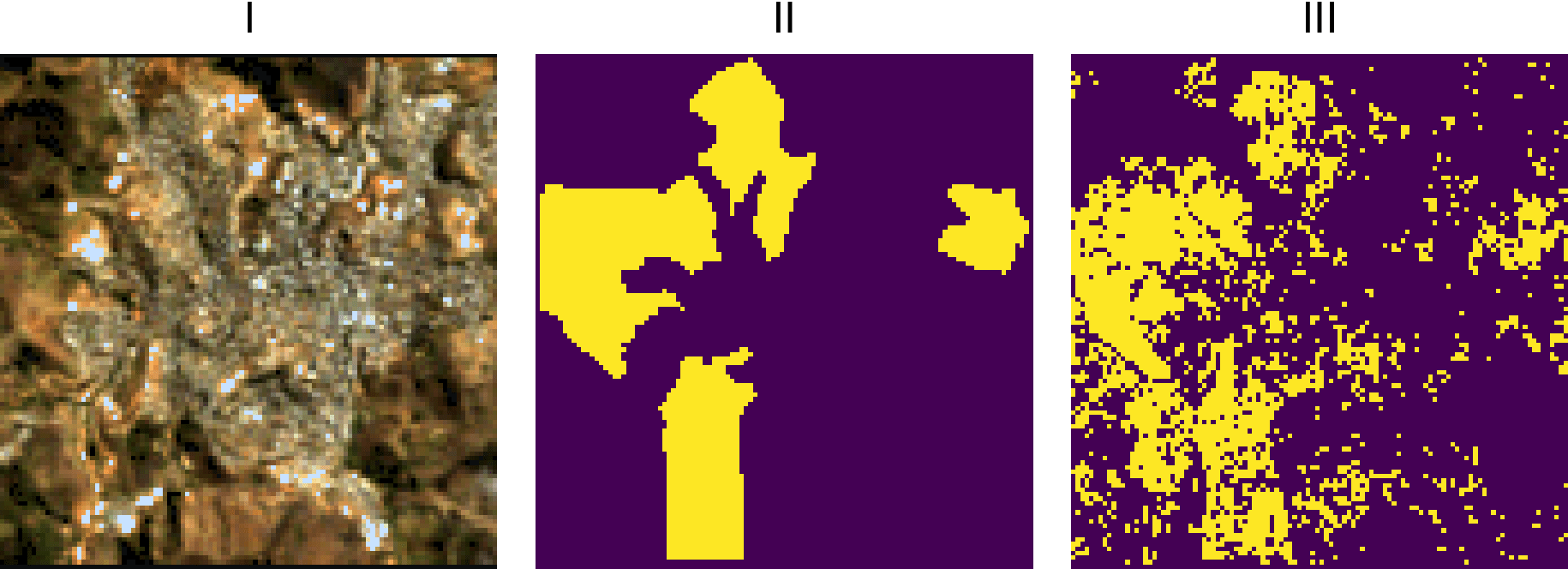}\caption{Results for Caratinga, MG (3113404)}\end{figure}

\begin{figure}\centering\includegraphics[width=1\linewidth]{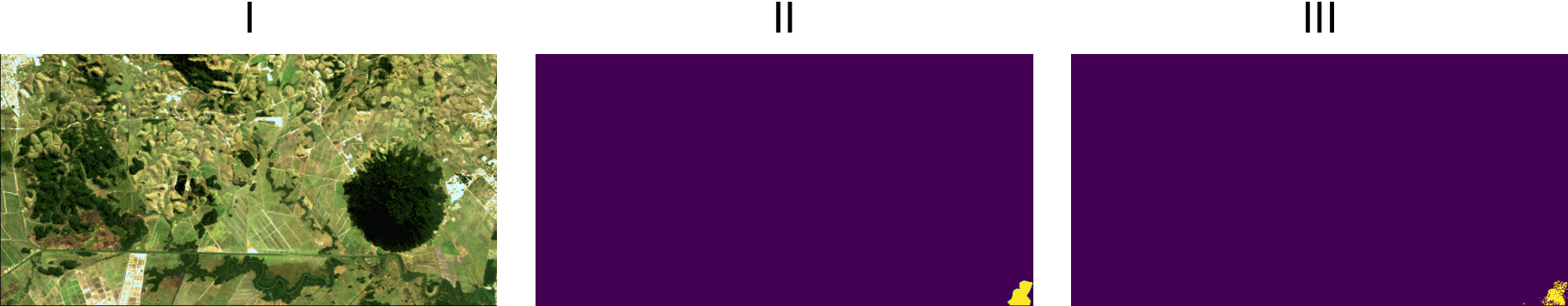}\caption{Results for Casimiro De Abreu, RJ (3301306)}\end{figure}

\begin{figure}\centering\includegraphics[width=1\linewidth]{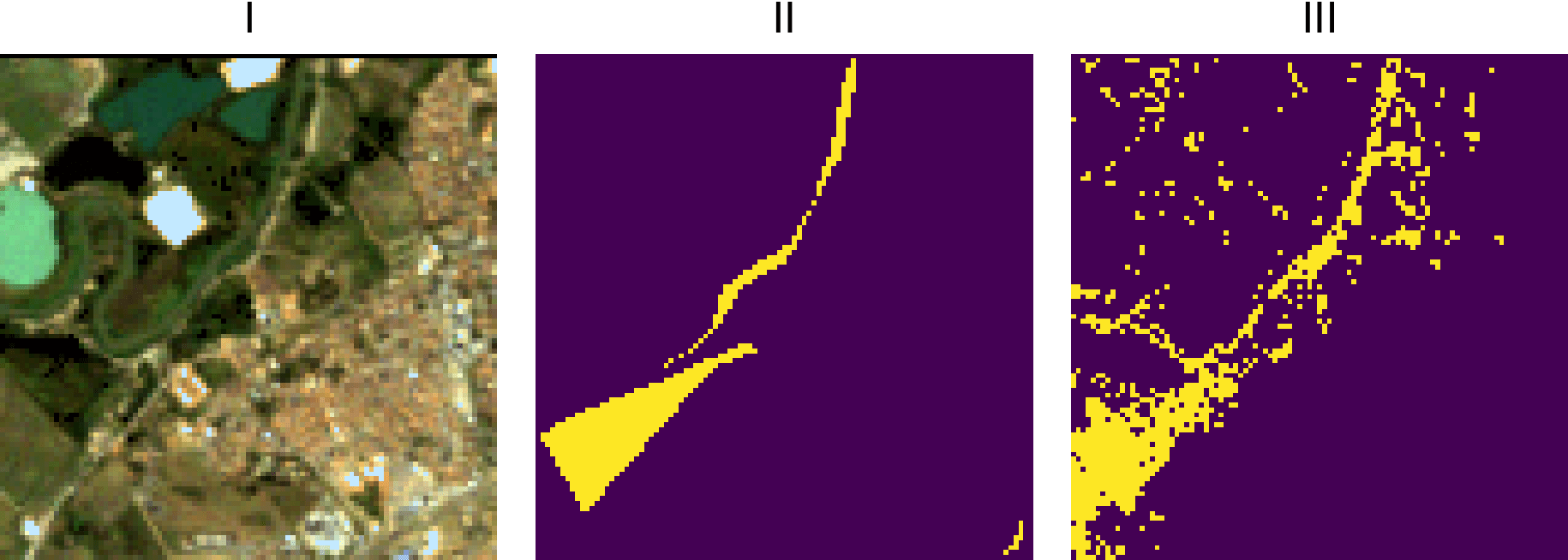}\caption{Results for Caçapava, SP (3508504)}\end{figure}

\begin{figure}\centering\includegraphics[width=1\linewidth]{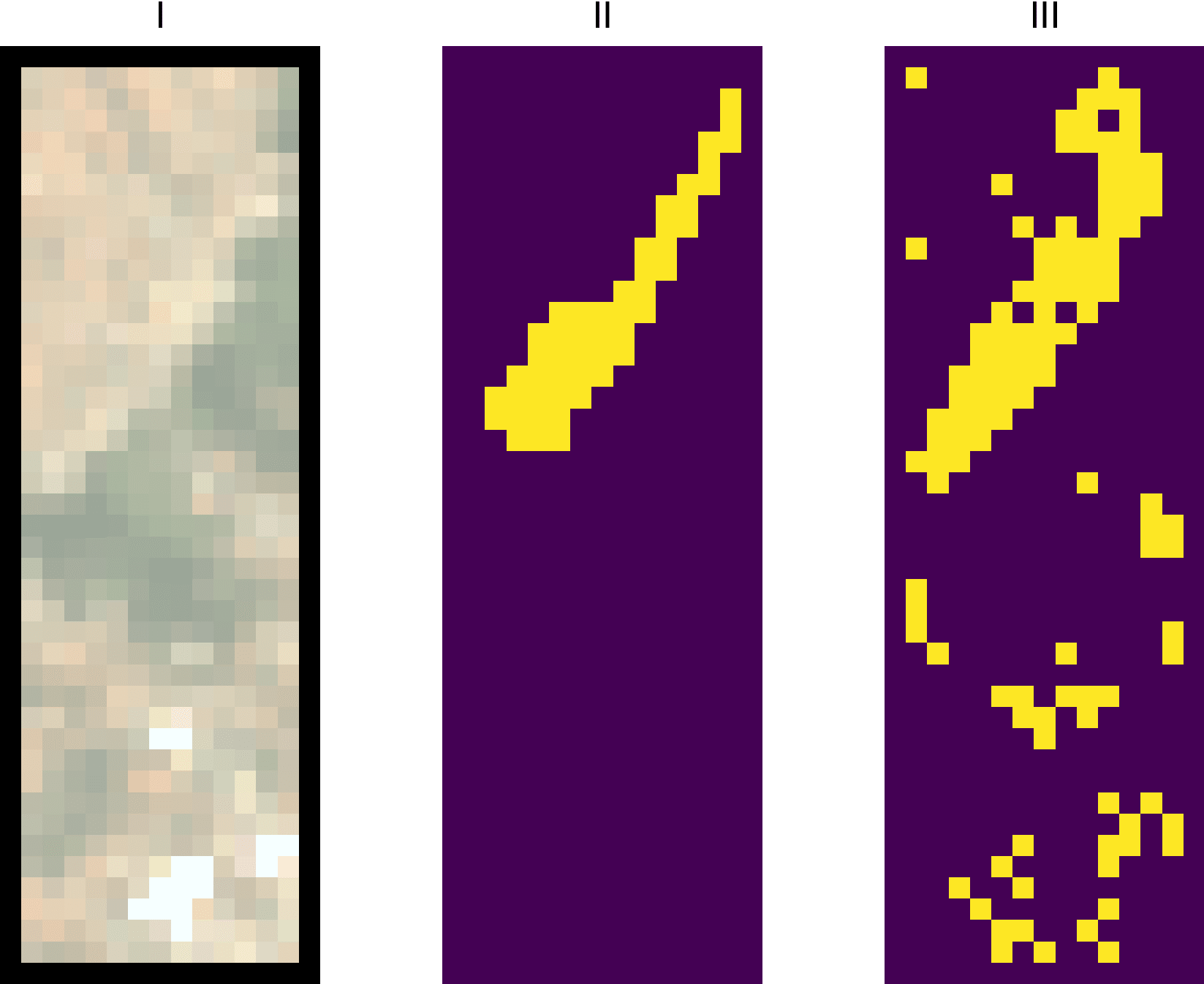}\caption{Results for Cosmópolis, SP (3512803)}\end{figure}

\begin{figure}\centering\includegraphics[width=1\linewidth]{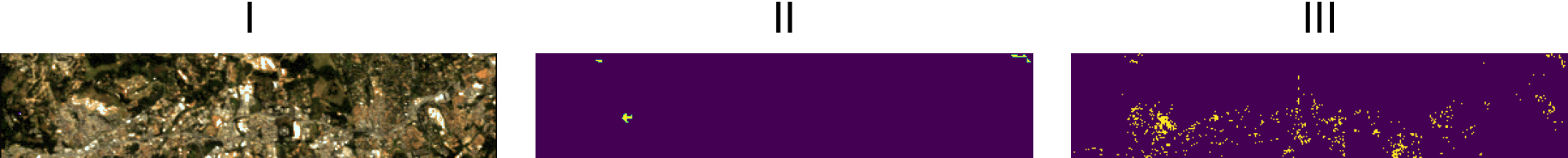}\caption{Results for Cotia, SP (3513009)}\end{figure}

\begin{figure}\centering\includegraphics[width=1\linewidth]{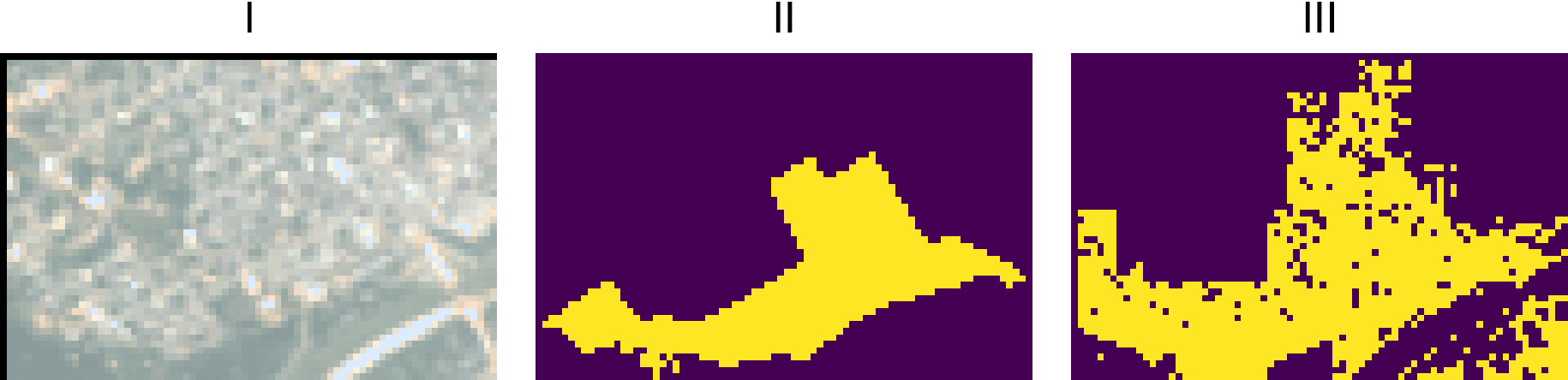}\caption{Results for Cruzeiro Do Sul, AC (1200203)}\end{figure}

\begin{figure}\centering\includegraphics[width=1\linewidth]{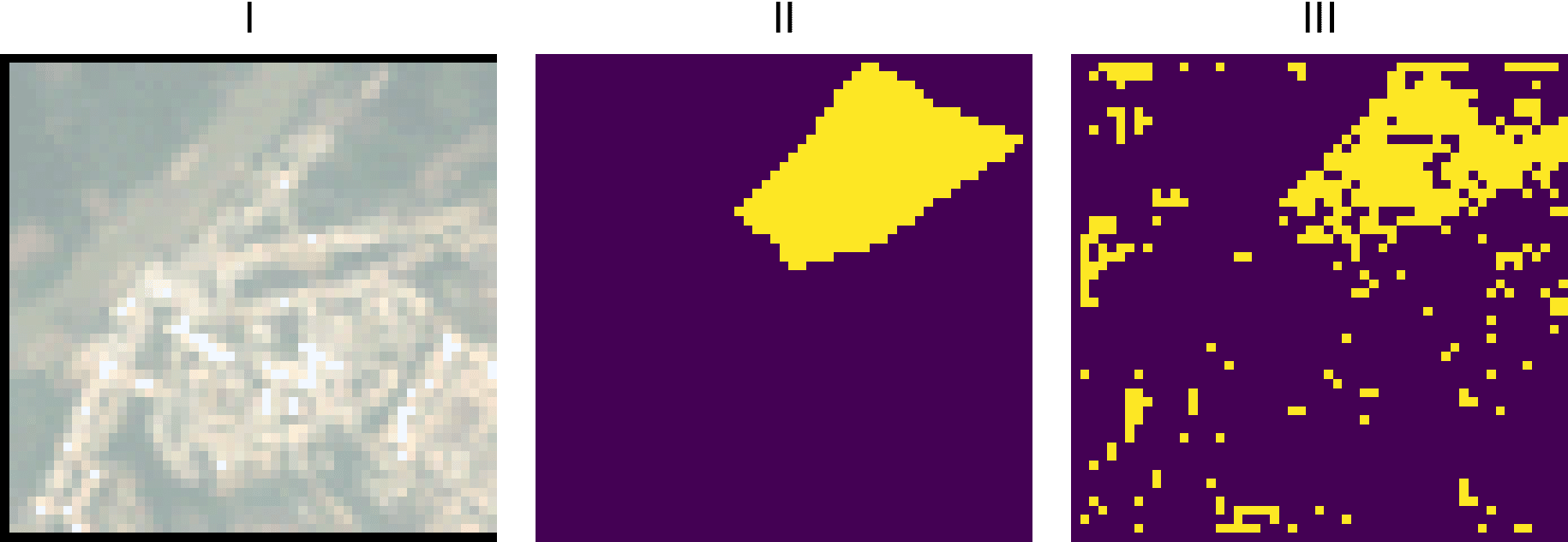}\caption{Results for Envira, AM (1301506)}\end{figure}

\begin{figure}\centering\includegraphics[width=1\linewidth]{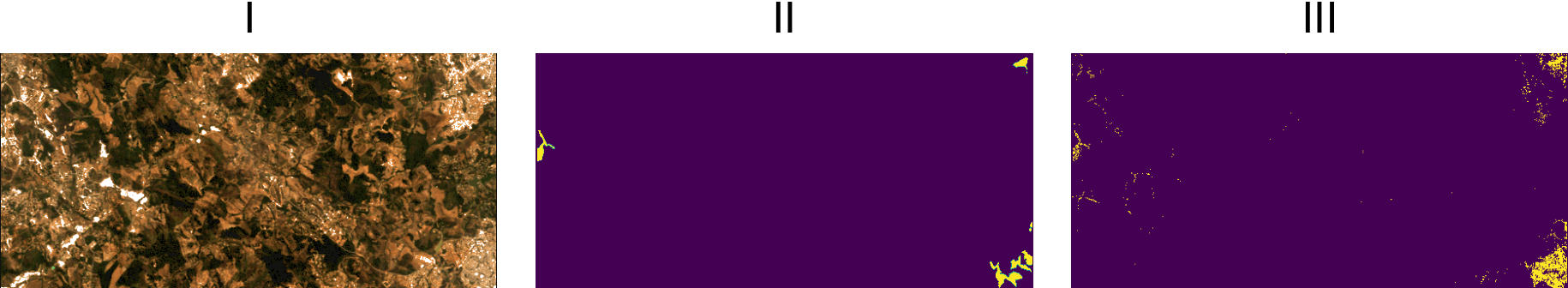}\caption{Results for Esmeraldas, MG (3124104)}\end{figure}

\begin{figure}\centering\includegraphics[width=1\linewidth]{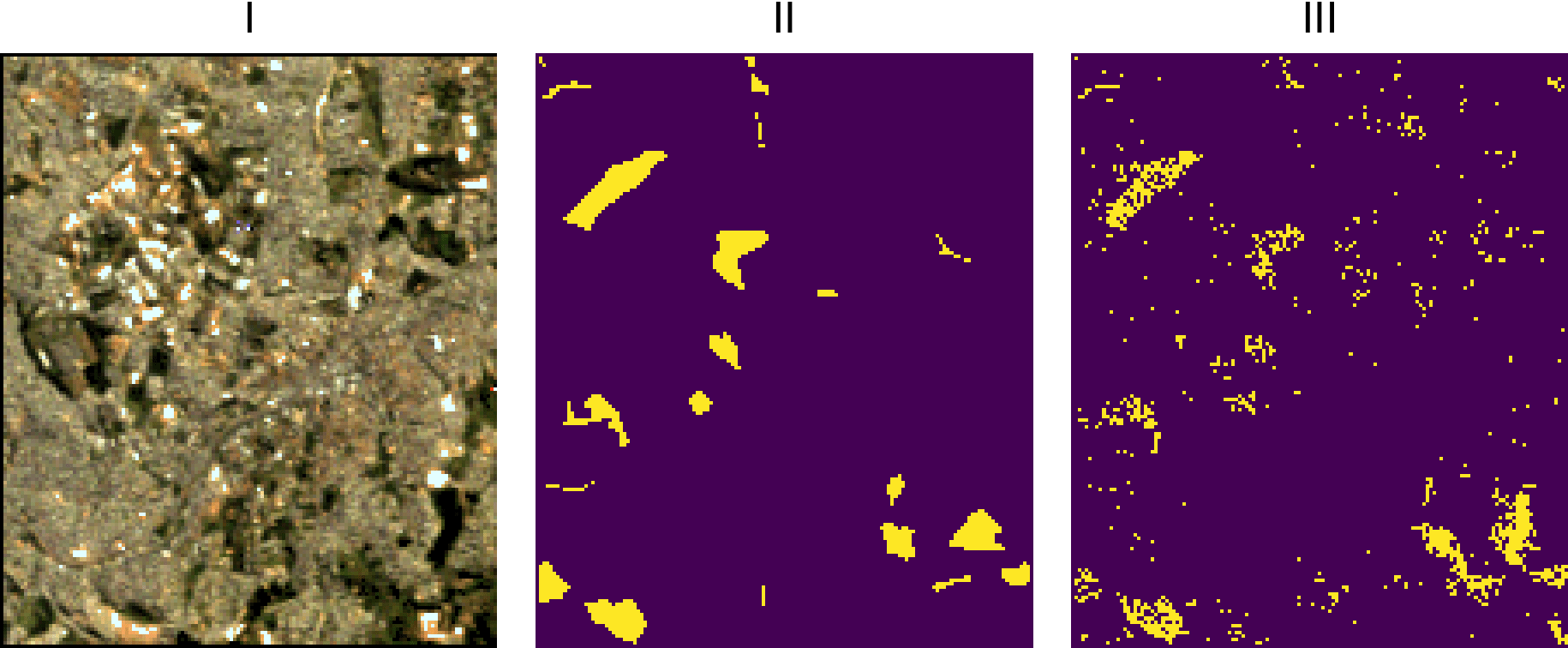}\caption{Results for Ferraz De Vasconcelos, SP (3515707)}\end{figure}

\begin{figure}\centering\includegraphics[width=1\linewidth]{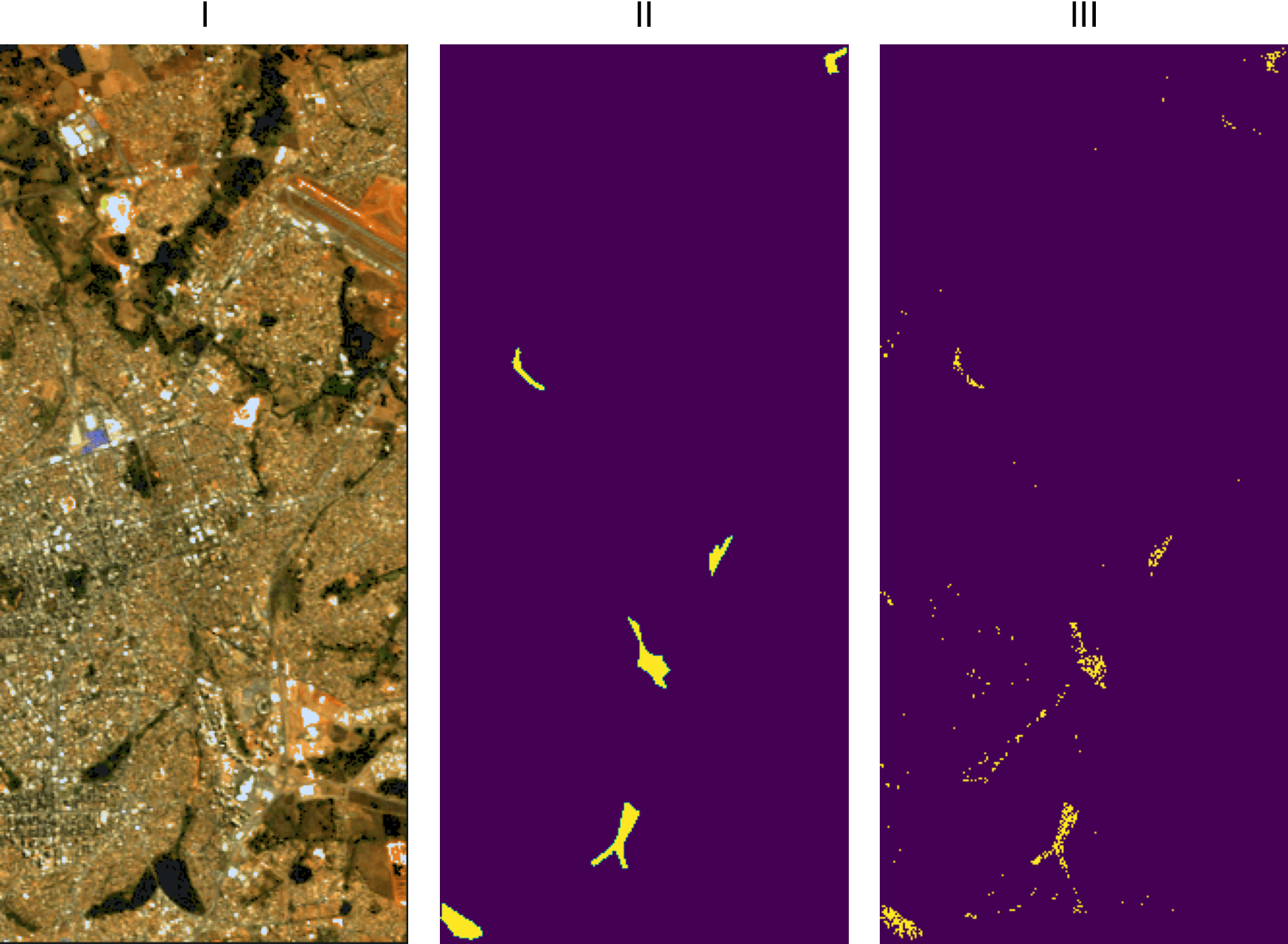}\caption{Results for Goiânia, GO (5208707)}\end{figure}

\begin{figure}\centering\includegraphics[width=1\linewidth]{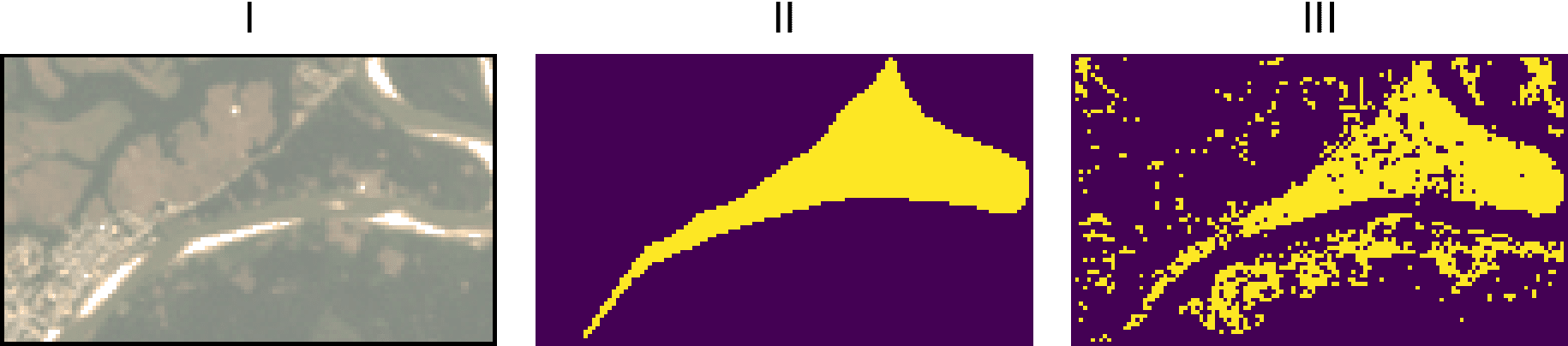}\caption{Results for Guajará, AM (1301654)}\end{figure}

\begin{figure}\centering\includegraphics[width=1\linewidth]{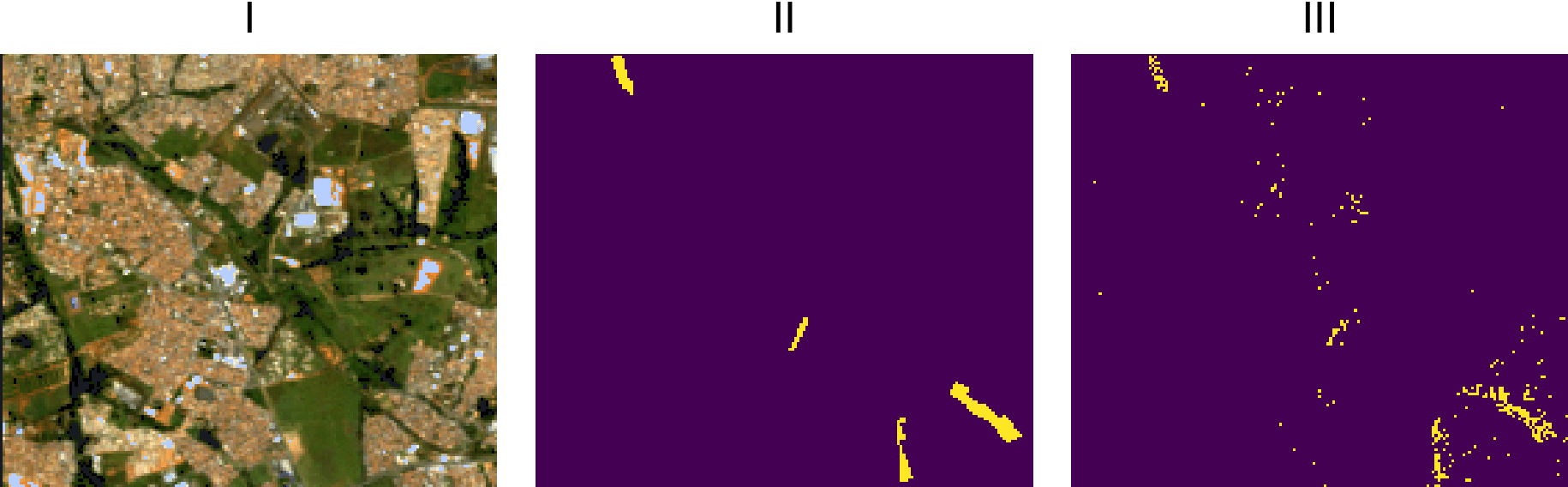}\caption{Results for Hortolândia, SP (3519071)}
\label{fig_appendix_3519071}
\end{figure}

\begin{figure}\centering\includegraphics[width=1\linewidth]{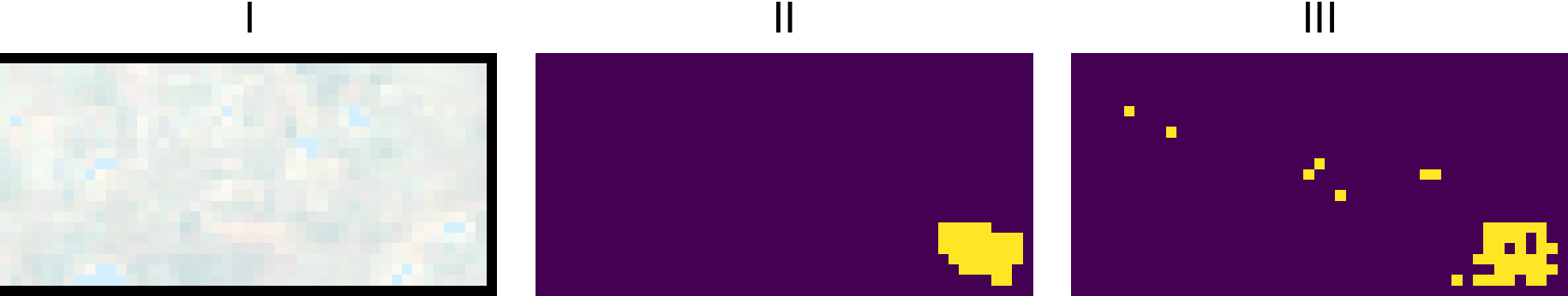}\caption{Results for Ibirarema, SP (3519501)}
\label{fig_appendix_3519501}
\end{figure}

\begin{figure}\centering\includegraphics[width=1\linewidth]{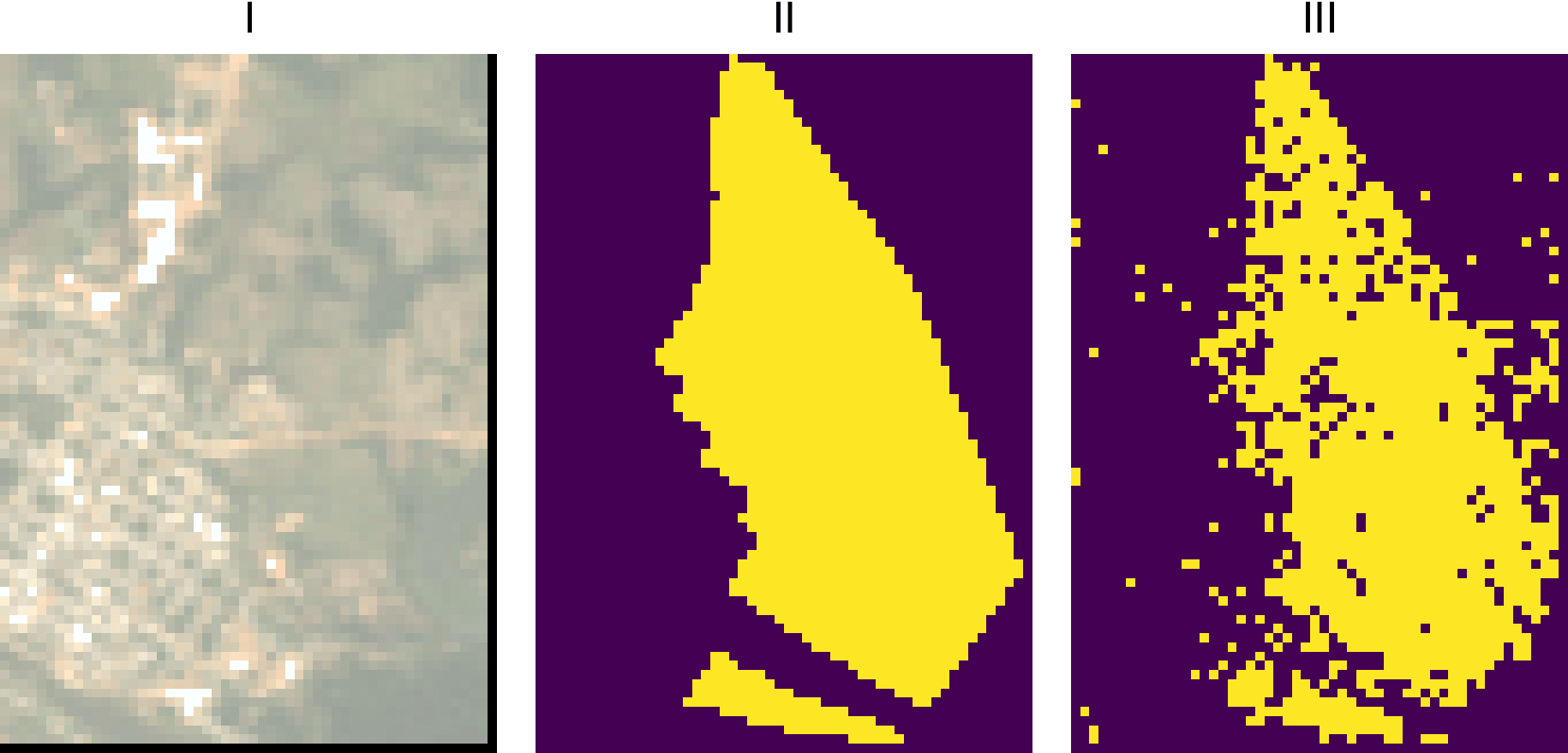}\caption{Results for Ipixuna, AM (1301803)}
\label{fig_appendix_1301803}
\end{figure}

\begin{figure}\centering\includegraphics[width=1\linewidth]{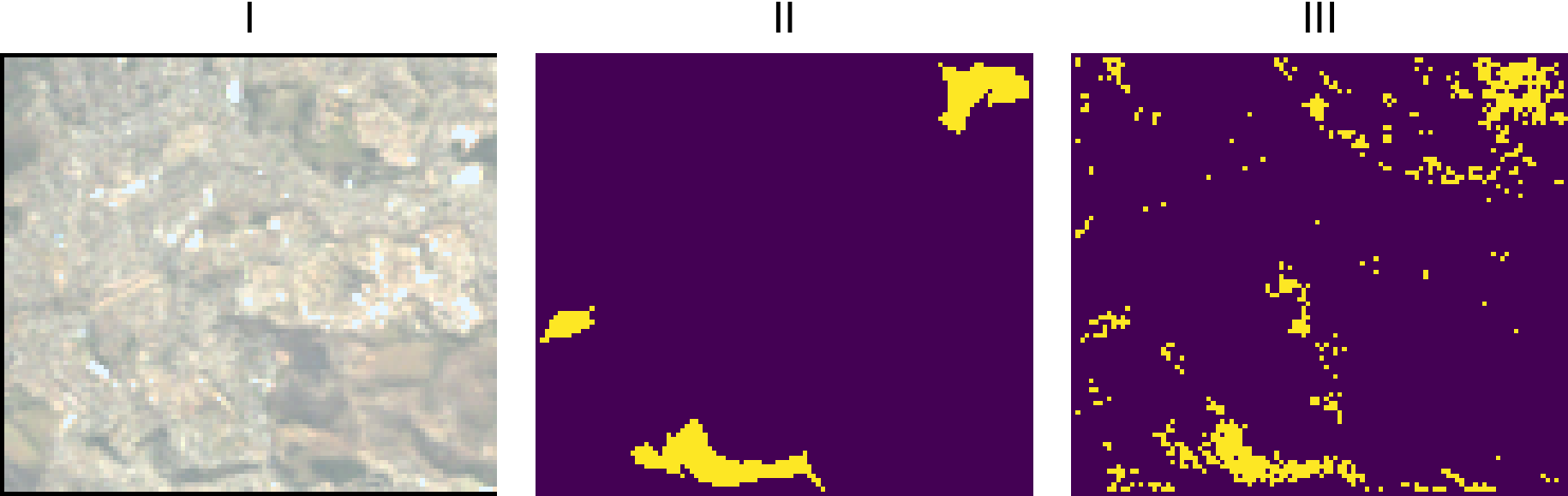}\caption{Results for Itabira, MG (3131703)}\end{figure}

\begin{figure}\centering\includegraphics[width=1\linewidth]{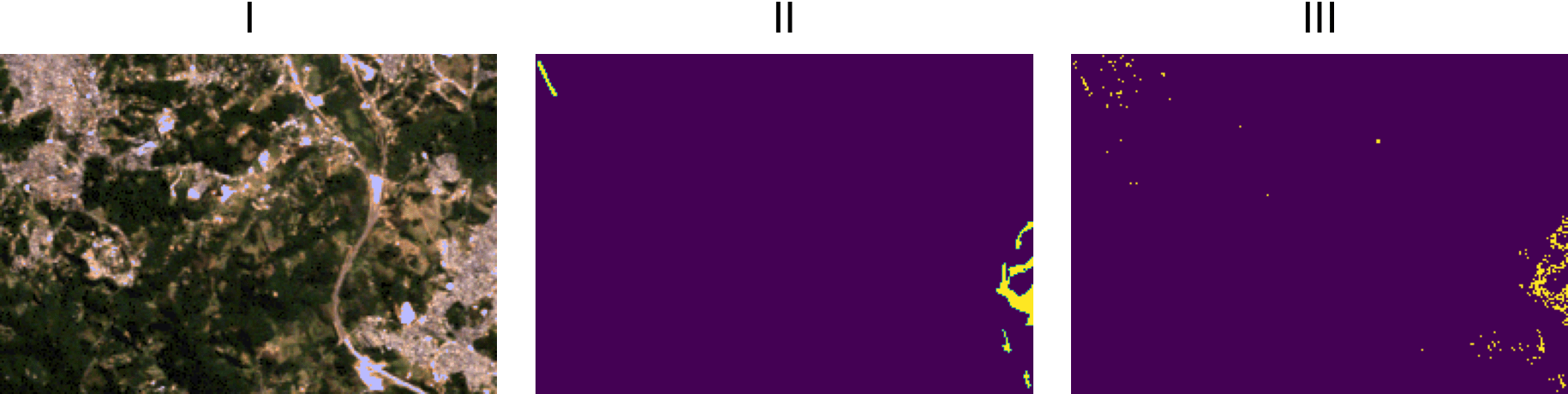}\caption{Results for Itapecerica Da Serra, SP (3522208)}\end{figure}

\begin{figure}\centering\includegraphics[width=1\linewidth]{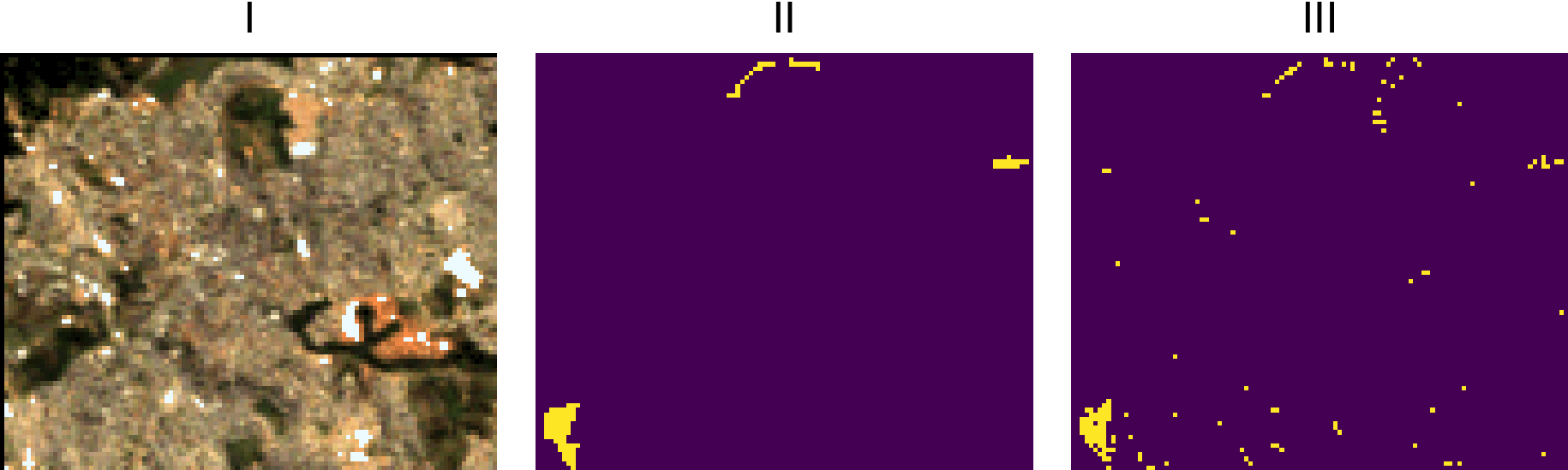}\caption{Results for Itapevi, SP (3522505)}\end{figure}

\begin{figure}\centering\includegraphics[width=1\linewidth]{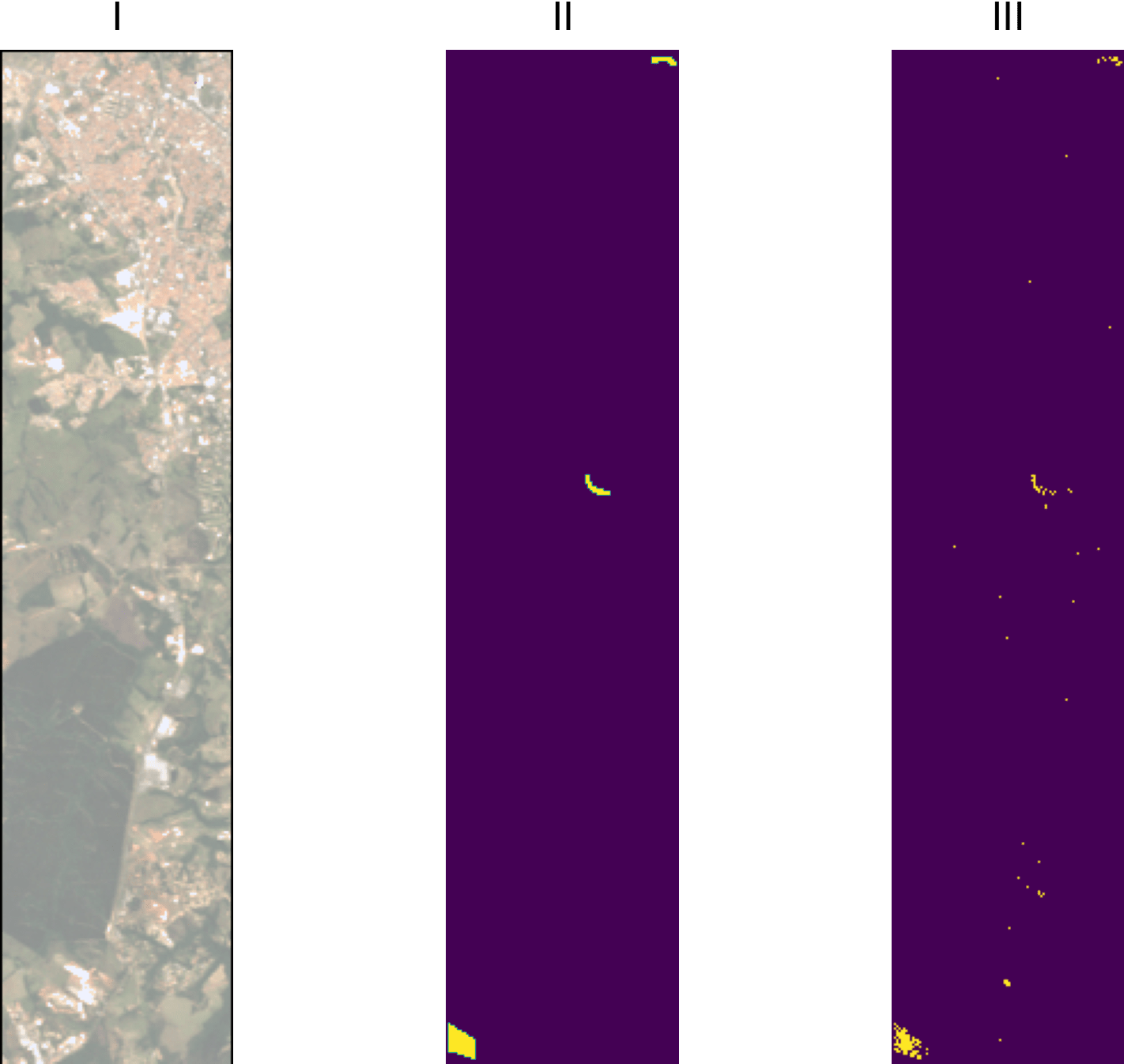}\caption{Results for Itu, SP (3523909)}\end{figure}

\begin{figure}\centering\includegraphics[width=1\linewidth]{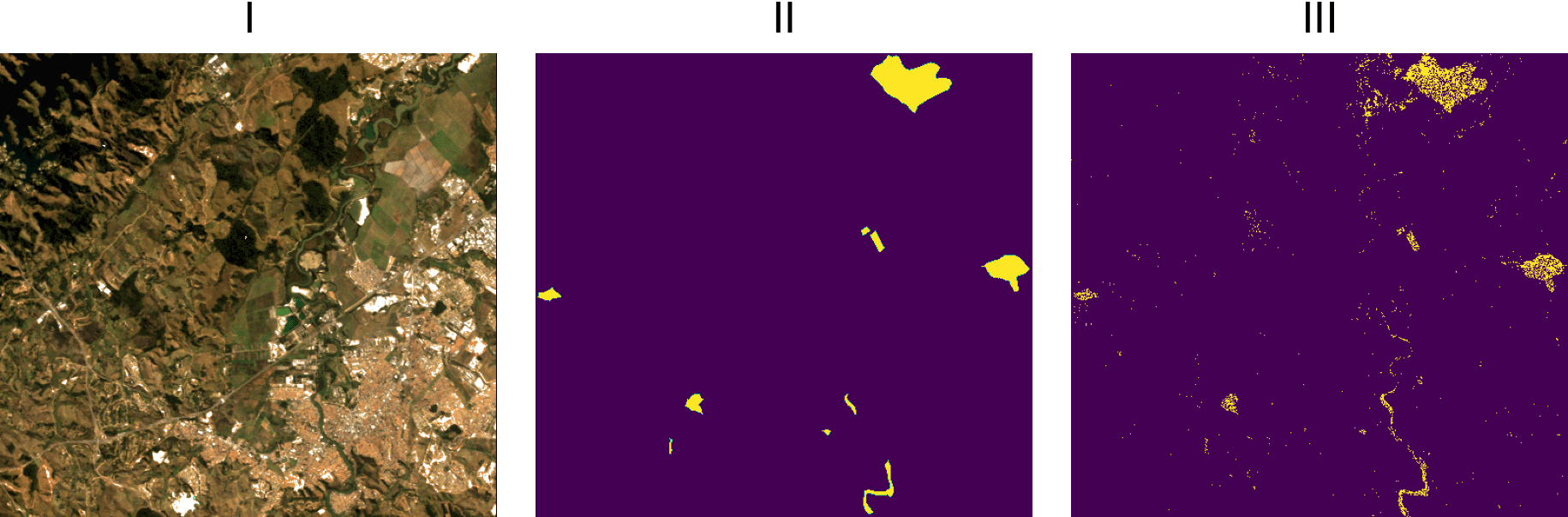}\caption{Results for Jacareí, SP (3524402)}\end{figure}

\begin{figure}\centering\includegraphics[width=1\linewidth]{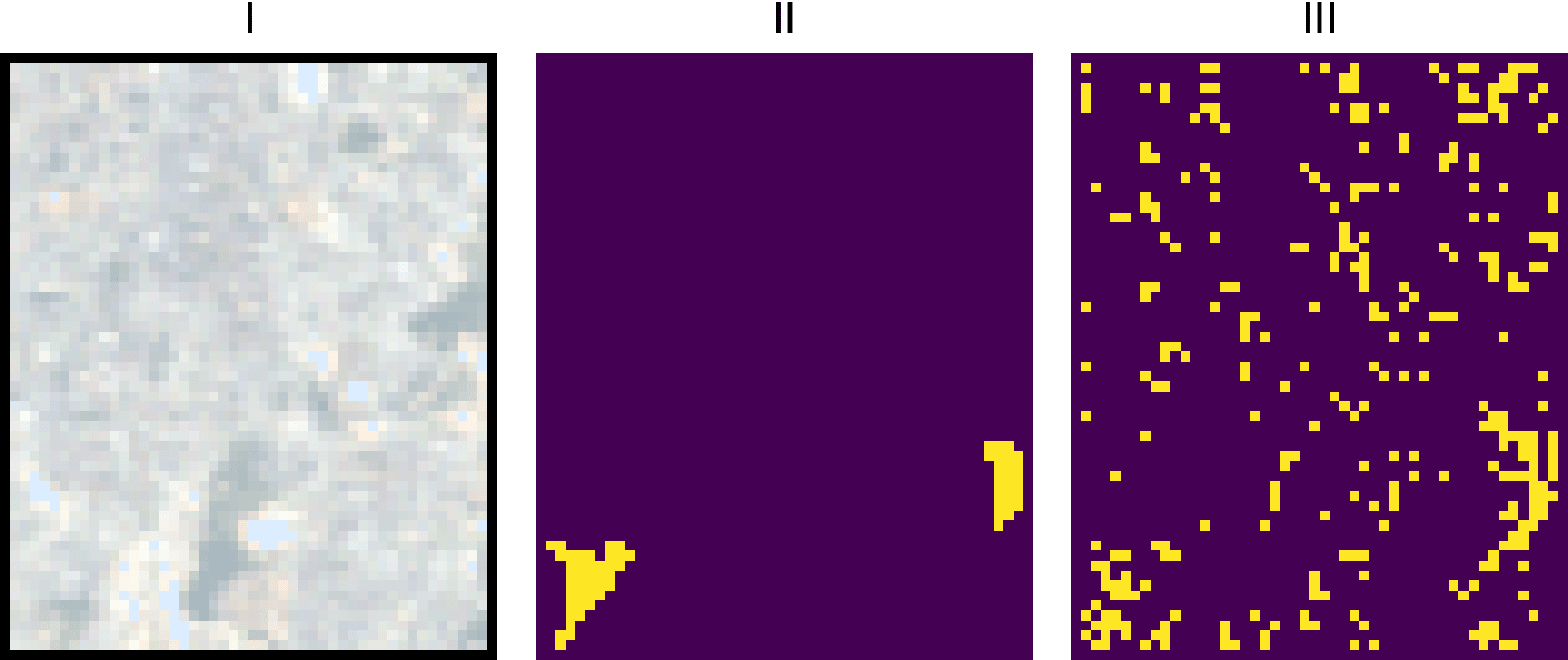}\caption{Results for Jandira, SP (3525003)}\end{figure}

\begin{figure}\centering\includegraphics[width=1\linewidth]{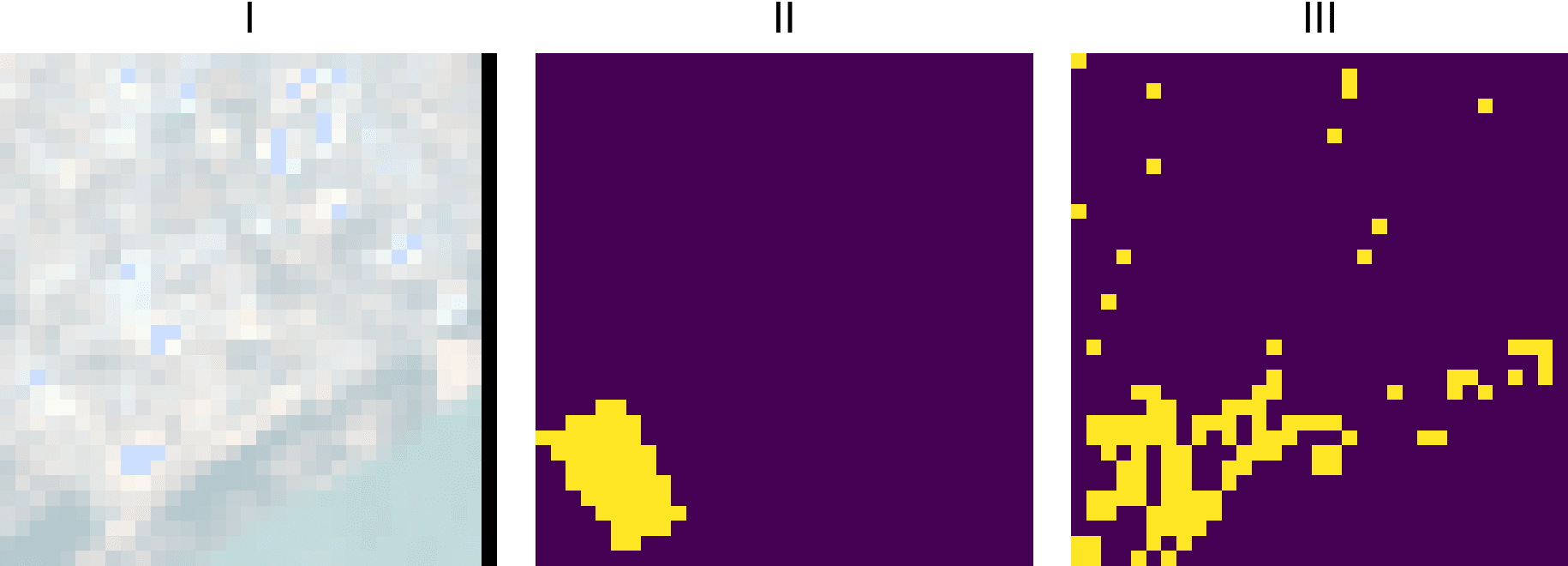}\caption{Results for Januária, MG (3135209)}\end{figure}

\clearpage

\begin{figure}\centering\includegraphics[width=1\linewidth]{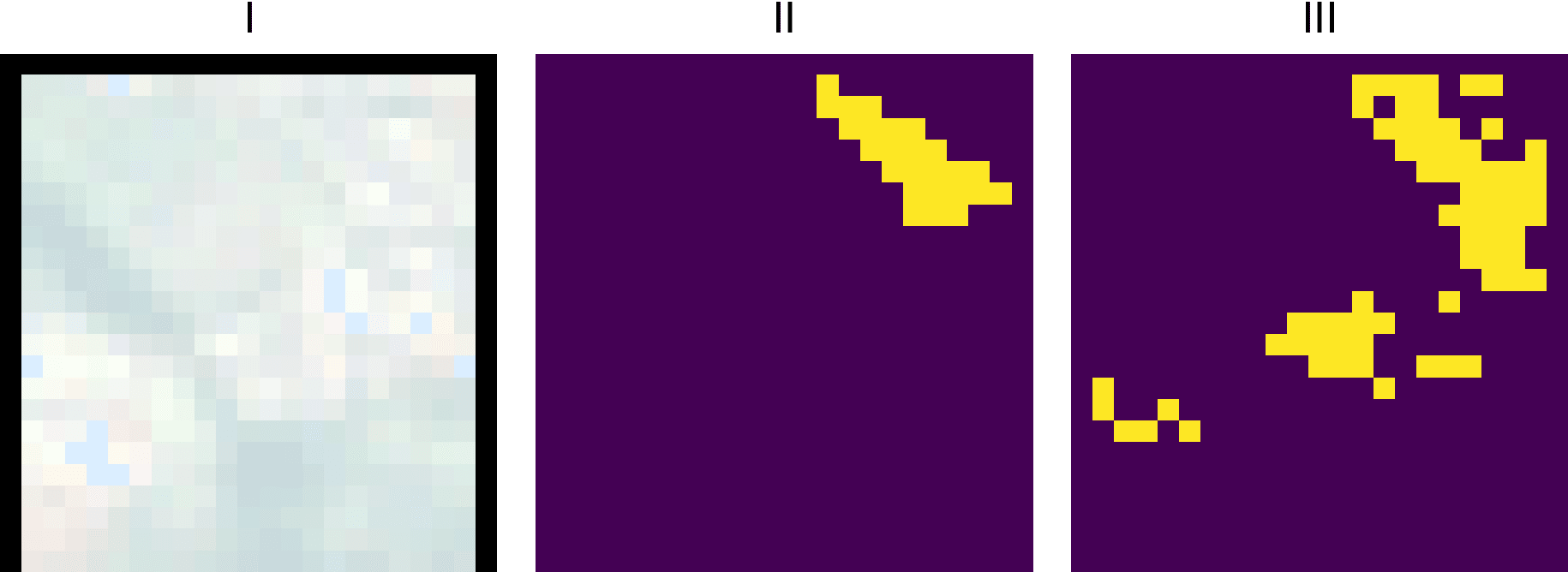}\caption{Results for Jataizinho, PR (4112702)}\end{figure}

\begin{figure}\centering\includegraphics[width=1\linewidth]{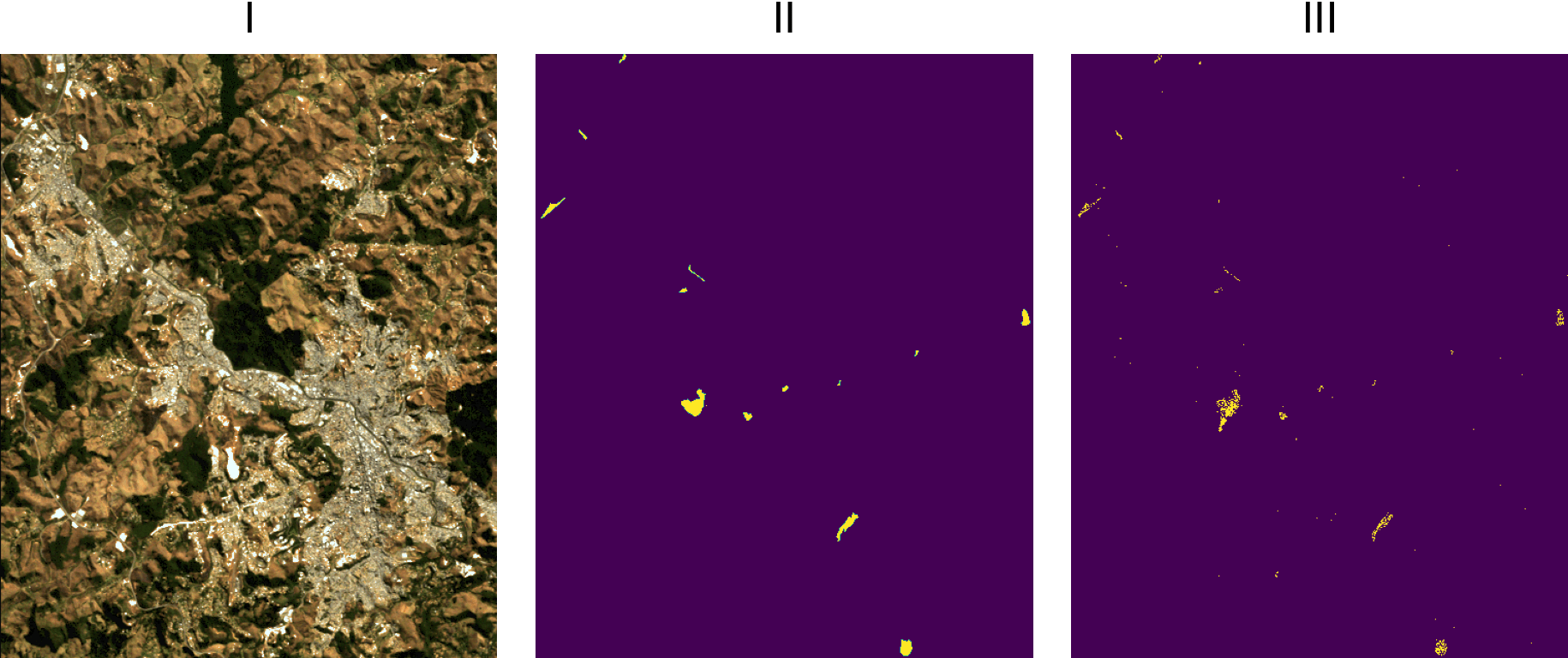}\caption{Results for Juiz De Fora, MG (3136702)}\end{figure}

\begin{figure}\centering\includegraphics[width=1\linewidth]{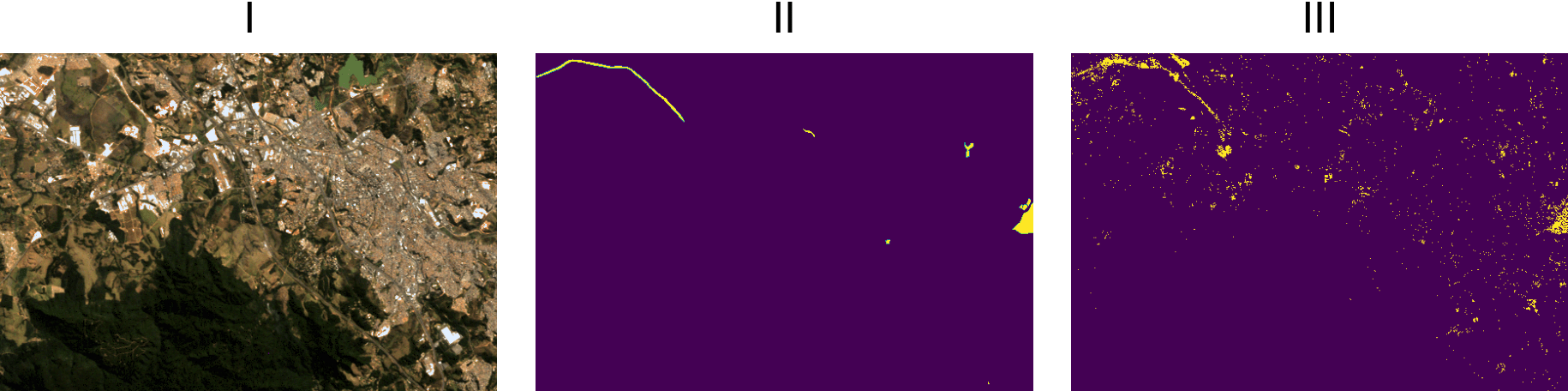}\caption{Results for Jundiaí, SP (3525904)}\end{figure}

\begin{figure}\centering\includegraphics[width=1\linewidth]{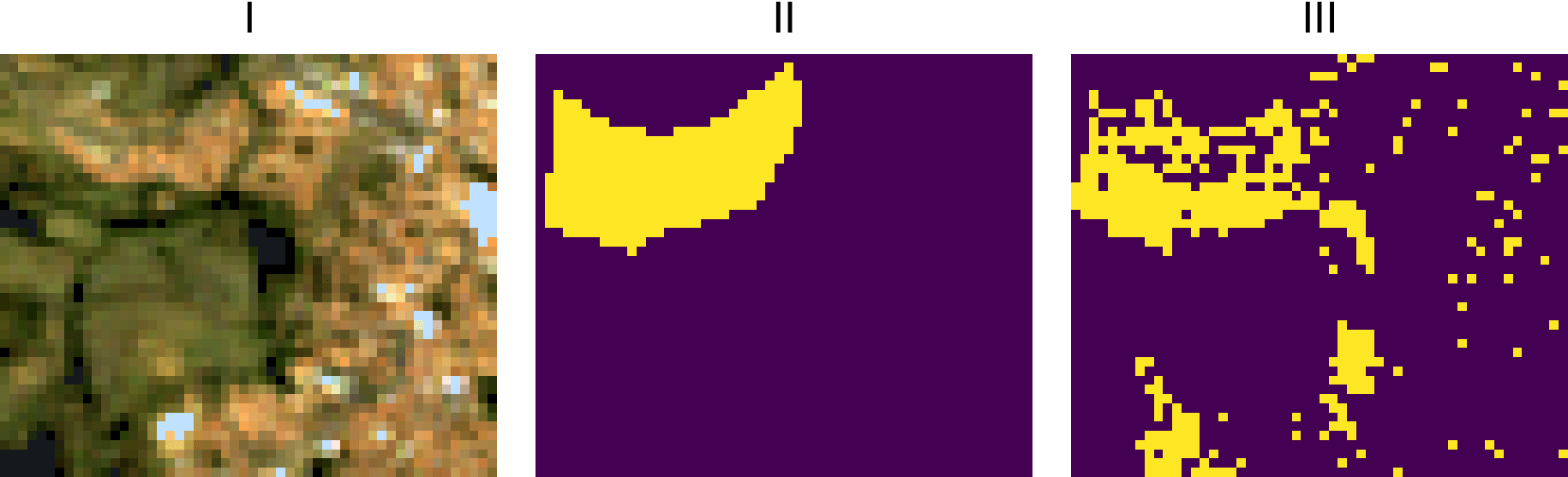}\caption{Results for Laranjal Paulista, SP (3526407)}\end{figure}

\begin{figure}\centering\includegraphics[width=1\linewidth]{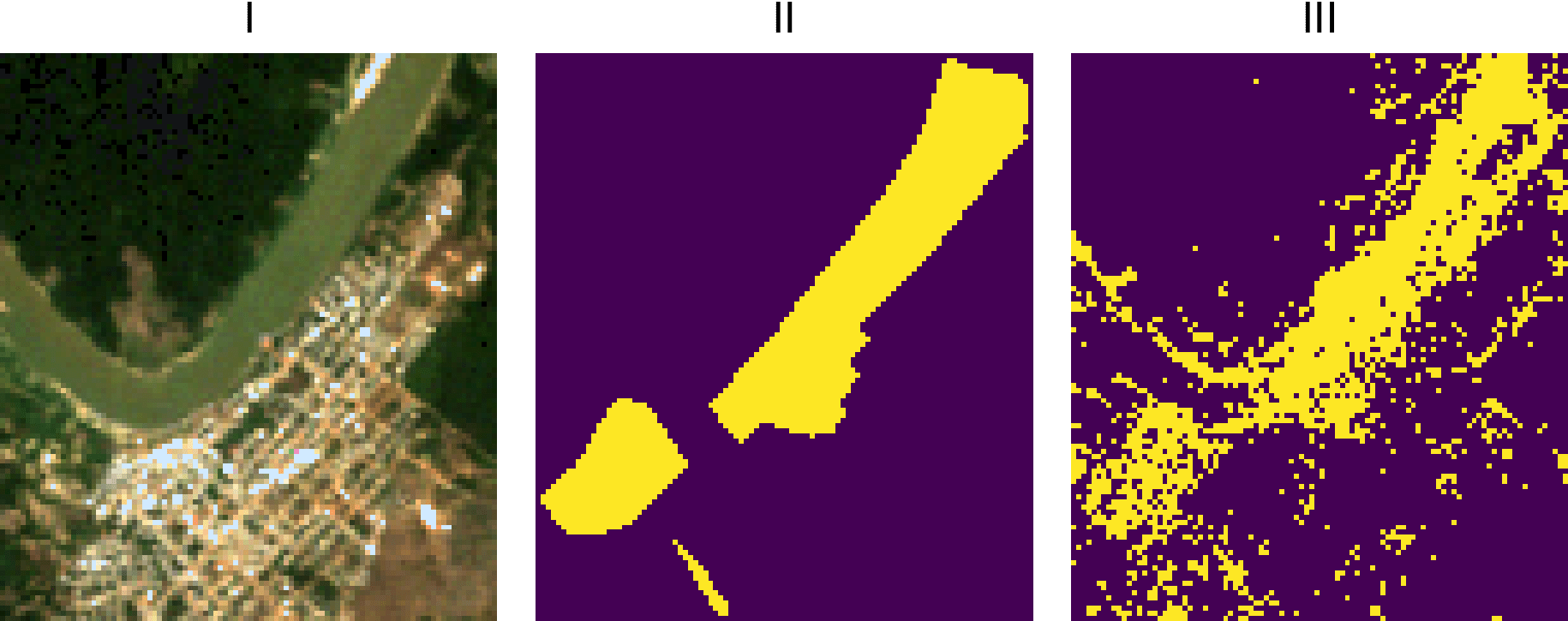}\caption{Results for Lábrea, AM (1302405)}\end{figure}

\begin{figure}\centering\includegraphics[width=1\linewidth]{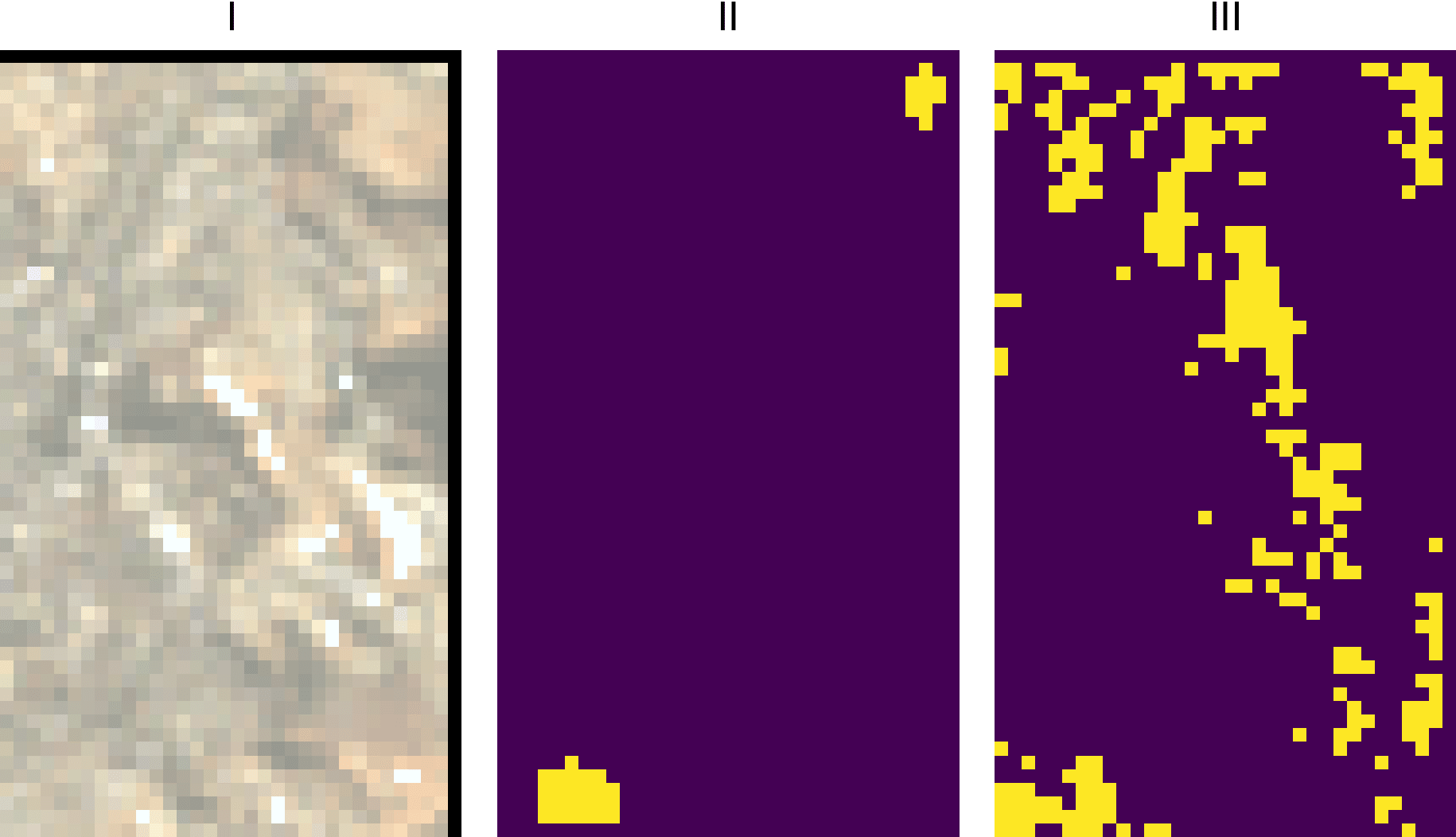}\caption{Results for Manhuaçu, MG (3139409)}\end{figure}

\begin{figure}\centering\includegraphics[width=1\linewidth]{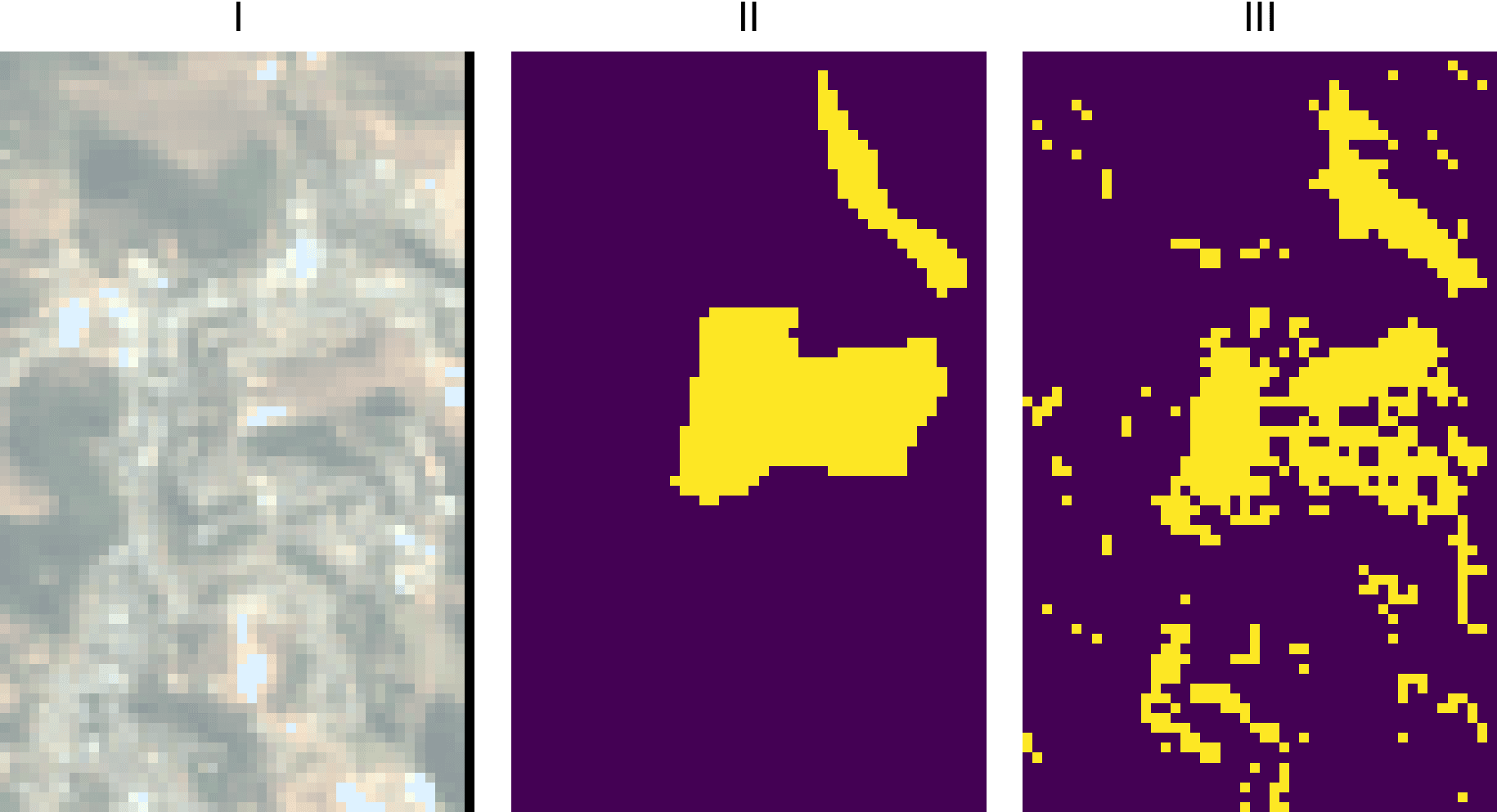}\caption{Results for Manhumirim, MG (3139508)}\end{figure}

\begin{figure}\centering\includegraphics[width=1\linewidth]{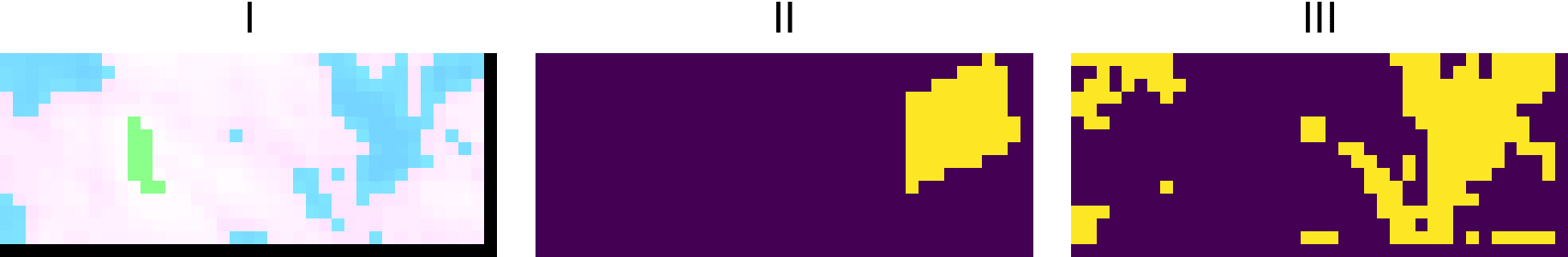}\caption{Results for Martinópolis, SP (3529203)}
\label{fig_appendix_3529203}
\end{figure}

\begin{figure}\centering\includegraphics[width=1\linewidth]{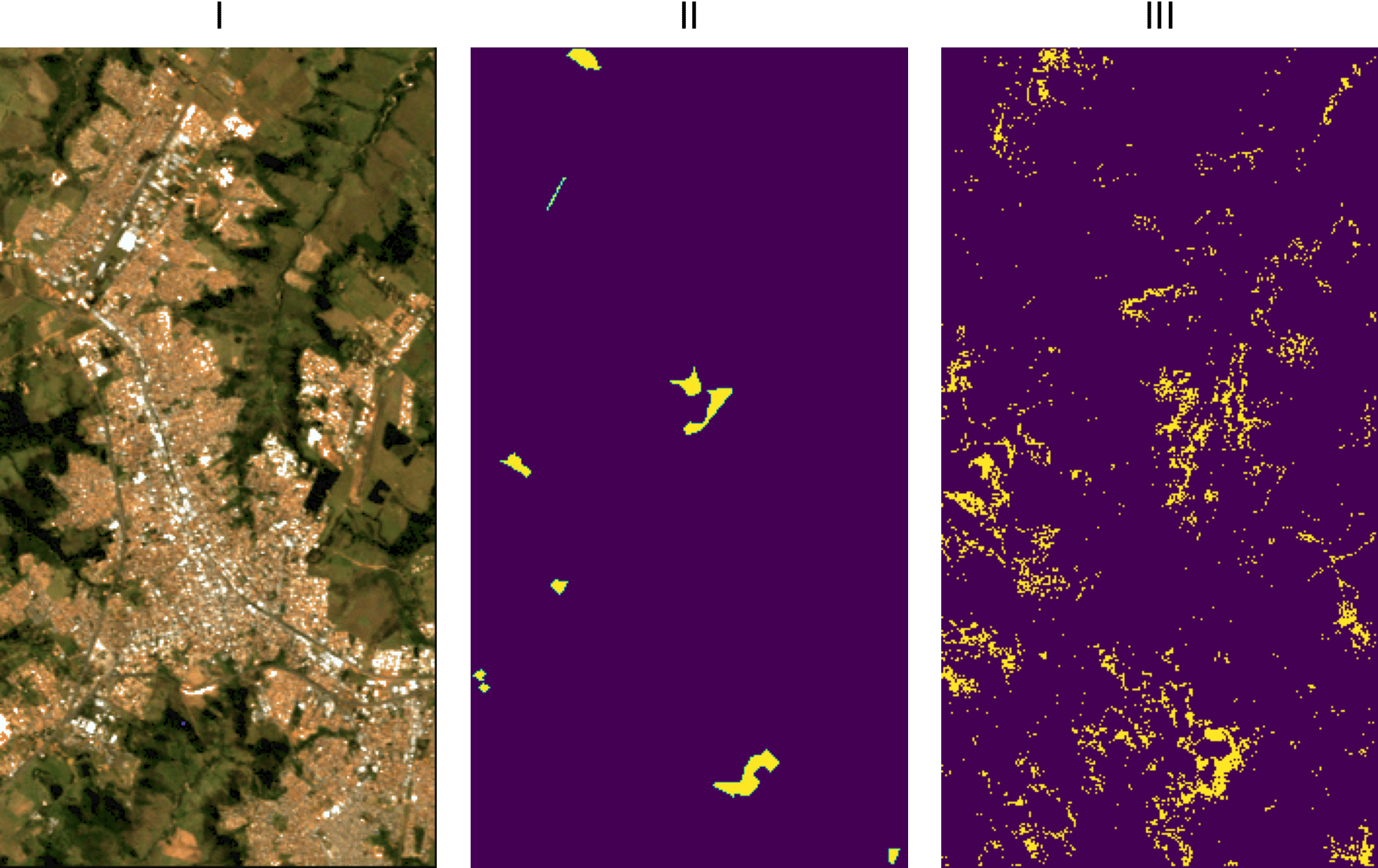}\caption{Results for Marília, SP (3529005)}\end{figure}

\begin{figure}\centering\includegraphics[width=1\linewidth]{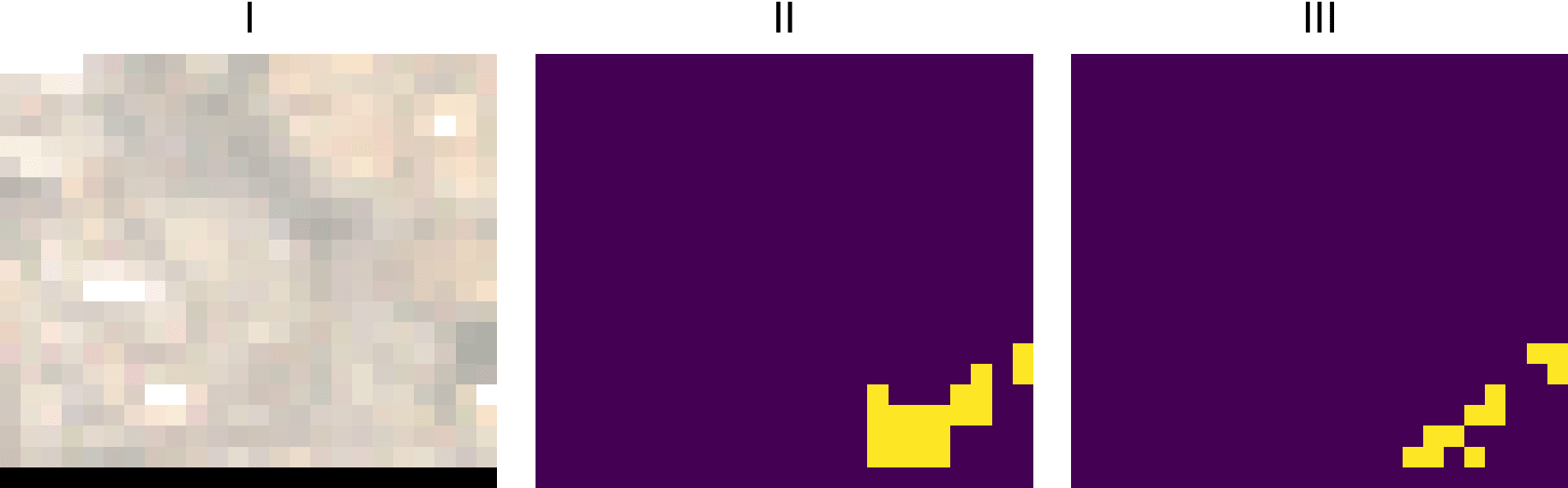}\caption{Results for Nova Friburgo, RJ (3303401)}\end{figure}

\begin{figure}\centering\includegraphics[width=1\linewidth]{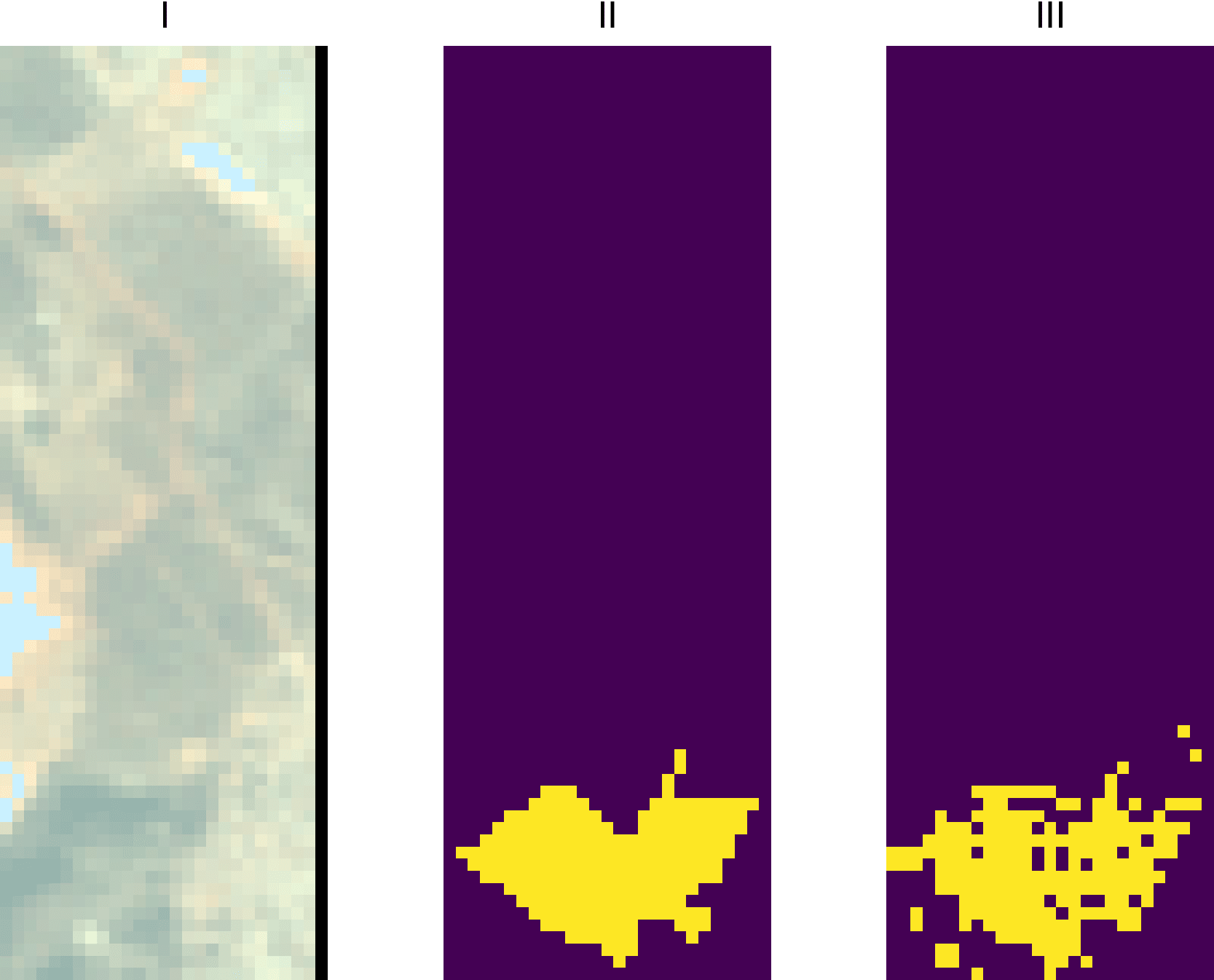}\caption{Results for Novo Gama, GO (5215231)}\end{figure}

\begin{figure}\centering\includegraphics[width=1\linewidth]{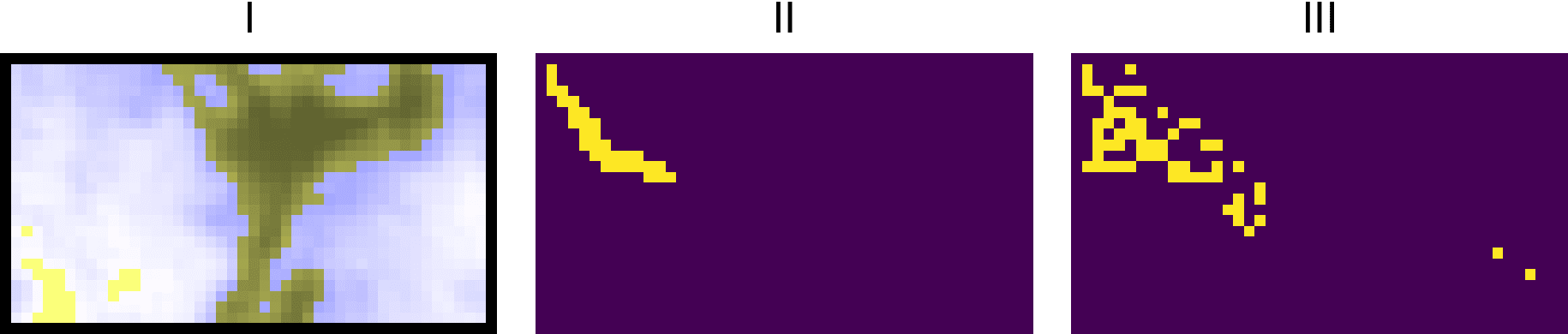}\caption{Results for Osvaldo Cruz, SP (3534609)}
\label{fig_appendix_3534609}
\end{figure}

\begin{figure}\centering\includegraphics[width=1\linewidth]{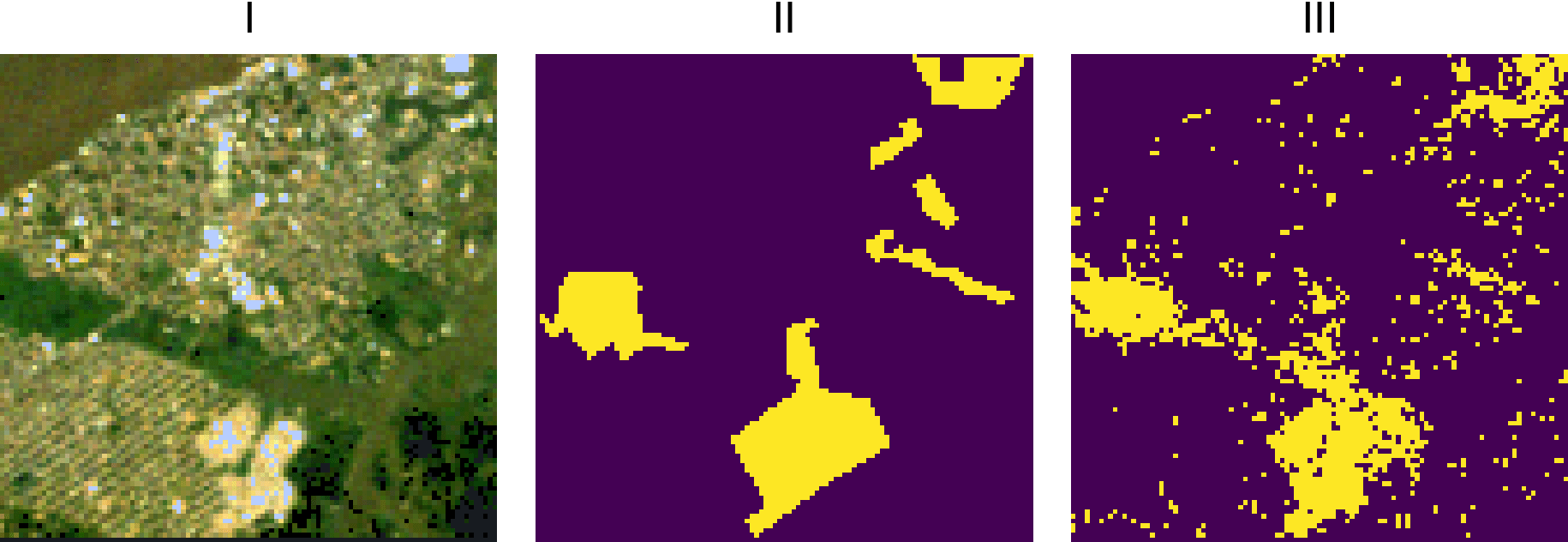}\caption{Results for Parintins, AM (1303403)}\end{figure}

\begin{figure}\centering\includegraphics[width=1\linewidth]{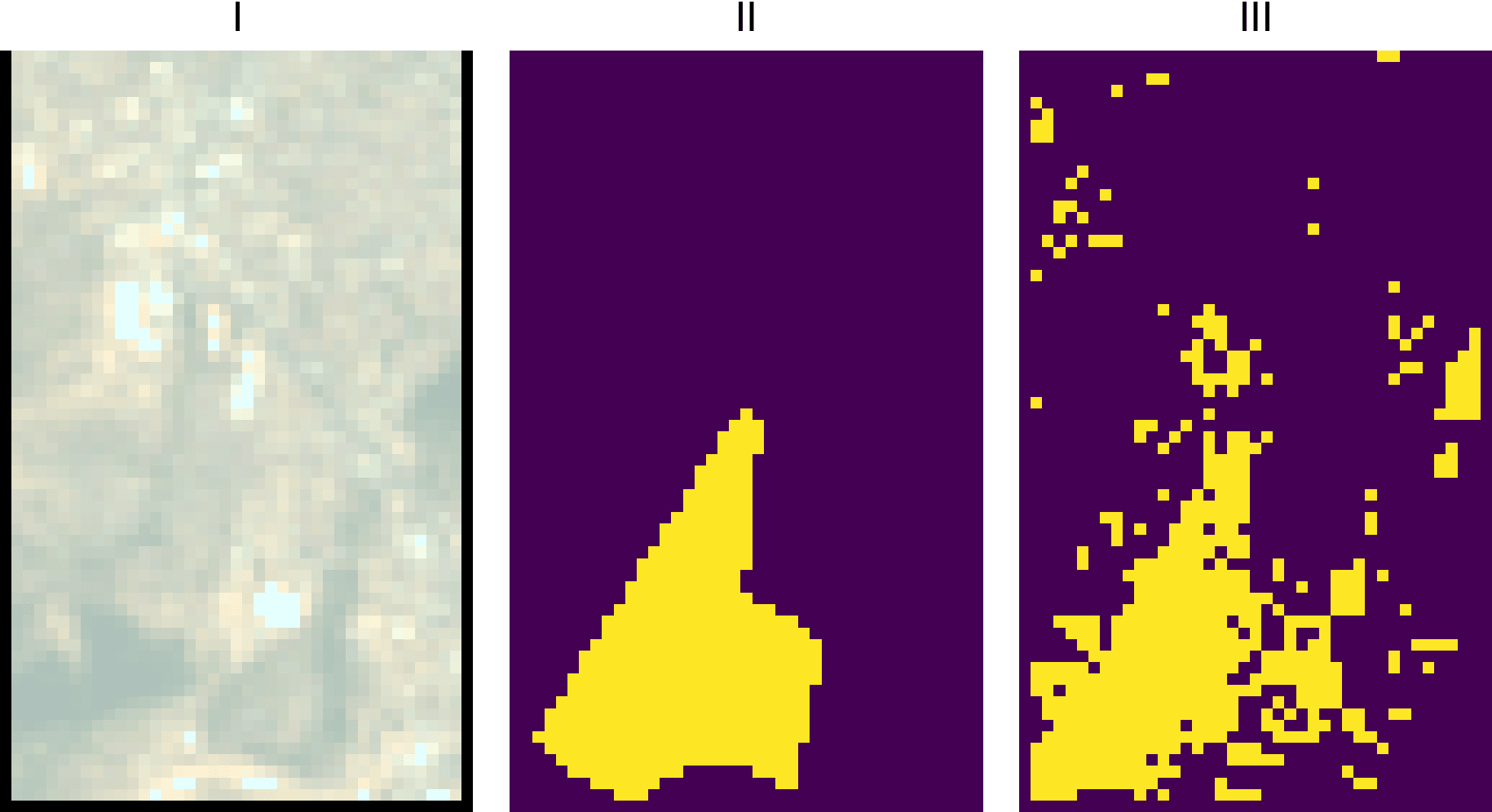}\caption{Results for Pará De Minas, MG (3147105)}\end{figure}

\begin{figure}\centering\includegraphics[width=1\linewidth]{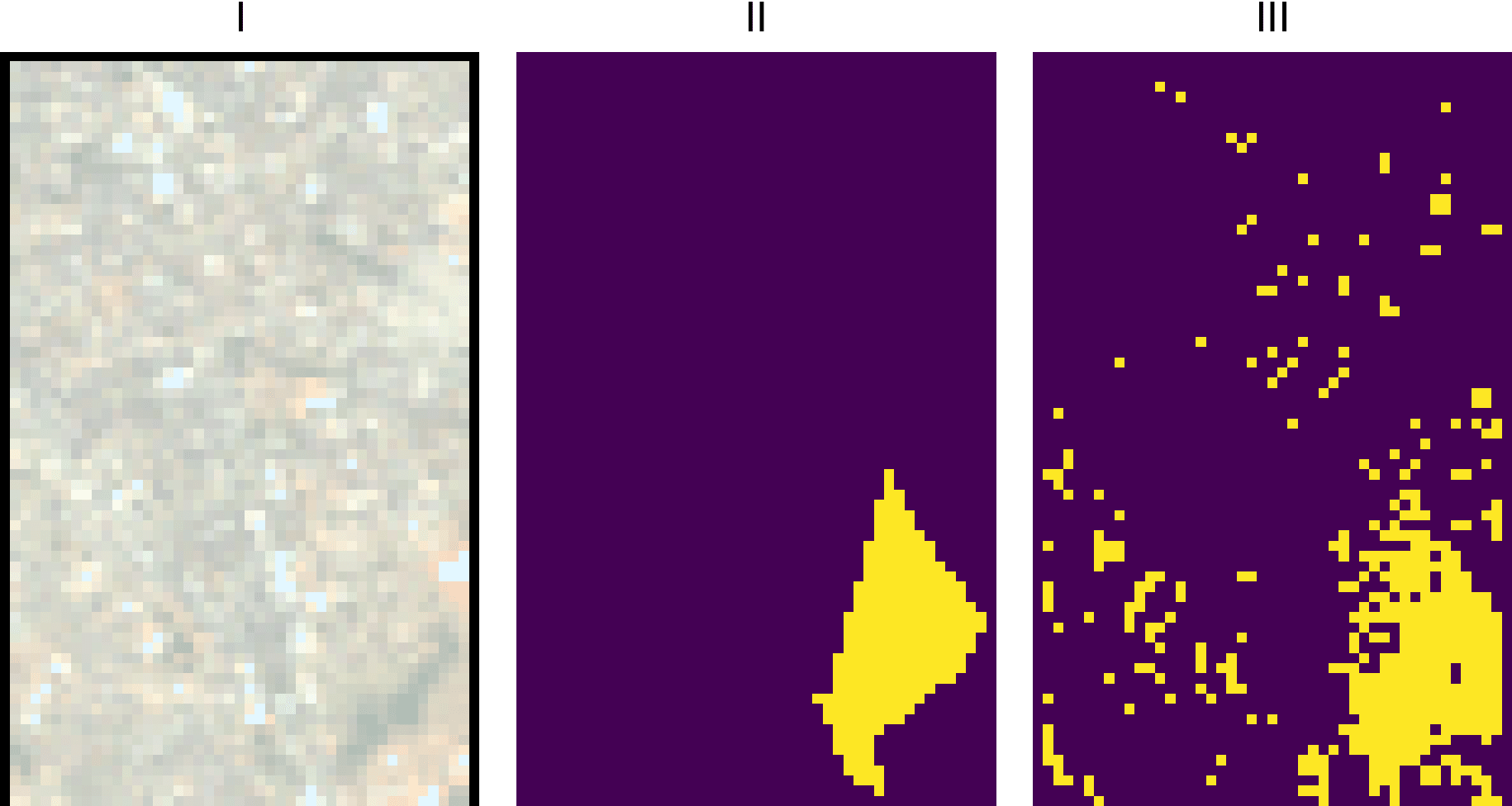}\caption{Results for Passos, MG (3147907)}\end{figure}

\begin{figure}\centering\includegraphics[width=1\linewidth]{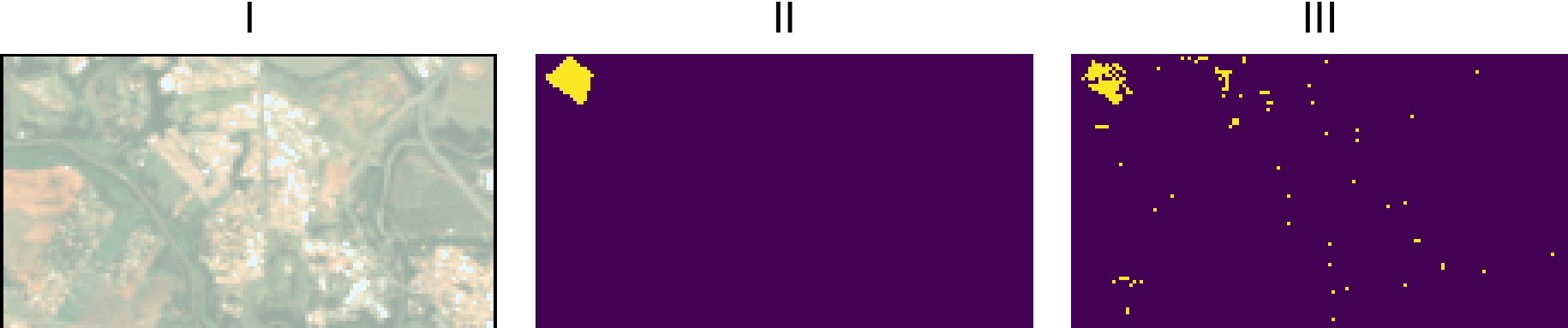}\caption{Results for Paulínia, SP (3536505)}\end{figure}

\begin{figure}\centering\includegraphics[width=1\linewidth]{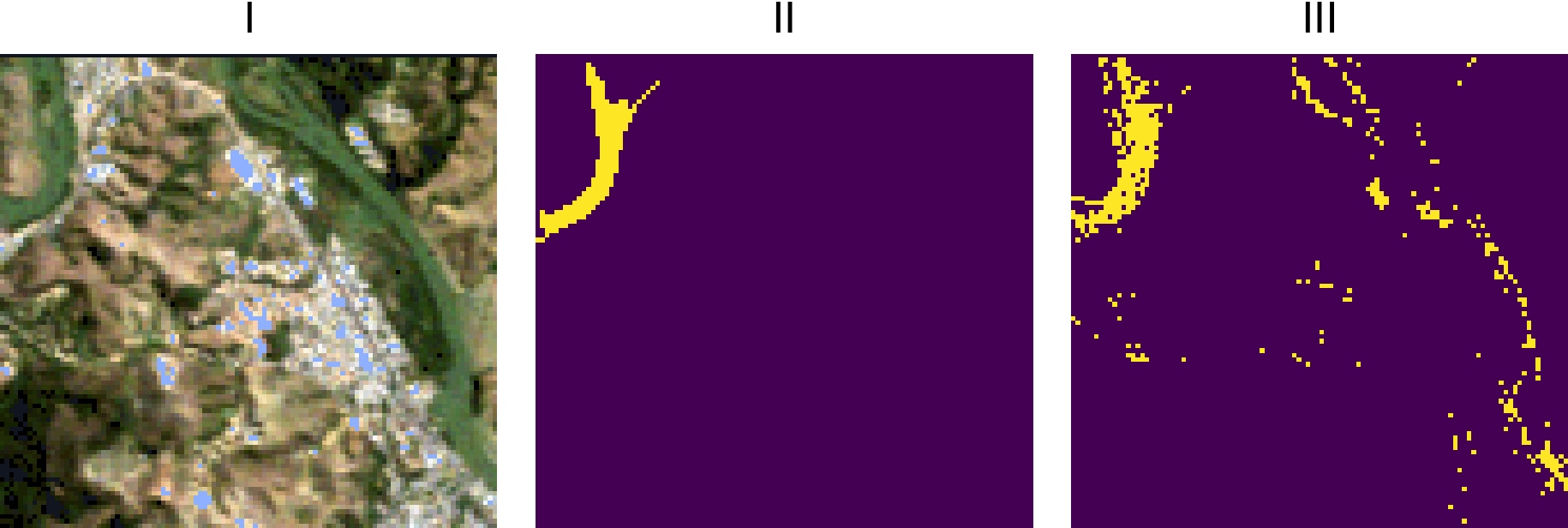}\caption{Results for Pinheiral, RJ (3303955)}\end{figure}

\begin{figure}\centering\includegraphics[width=1\linewidth]{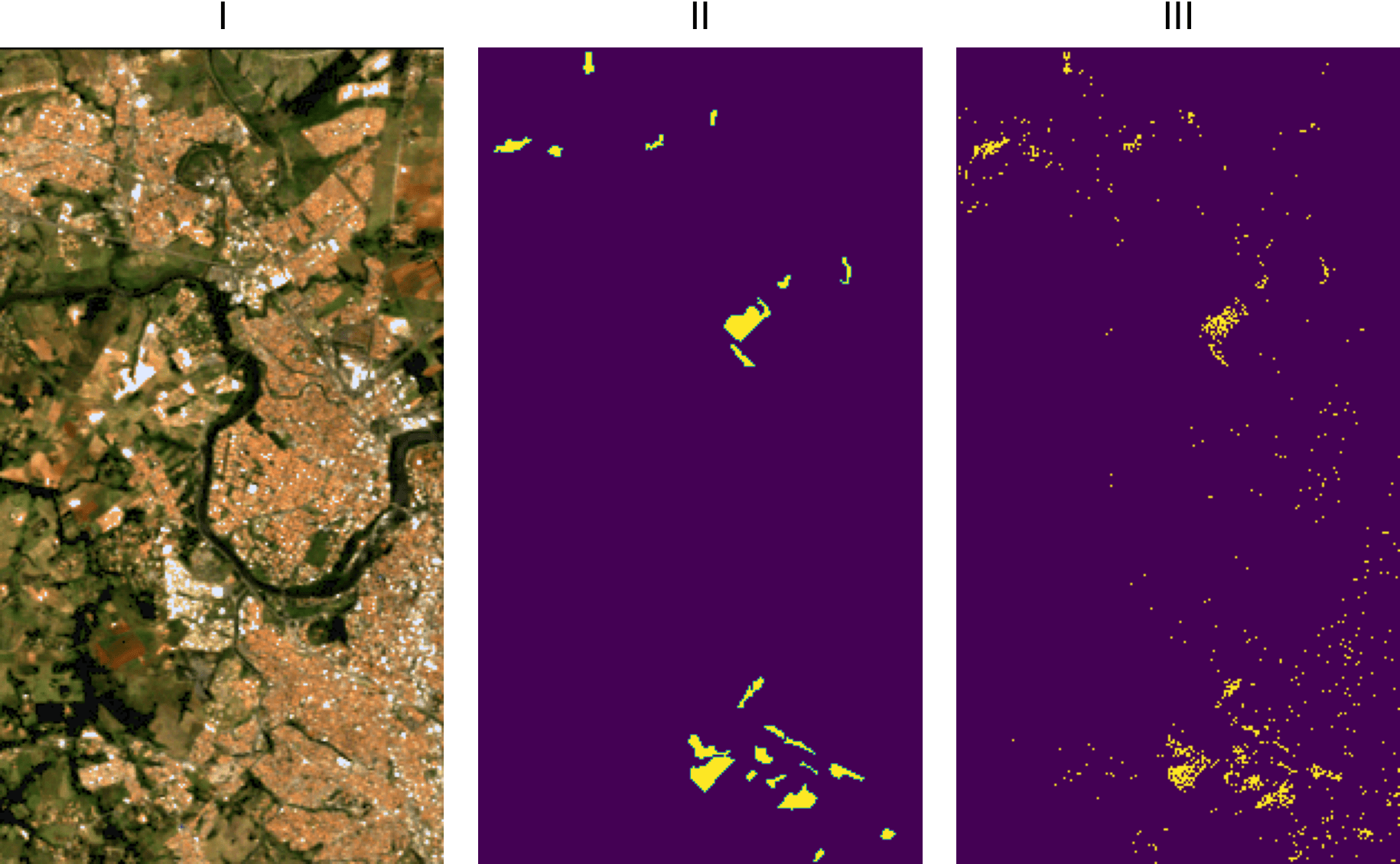}\caption{Results for Piracicaba, SP (3538709)}\end{figure}

\begin{figure}\centering\includegraphics[width=1\linewidth]{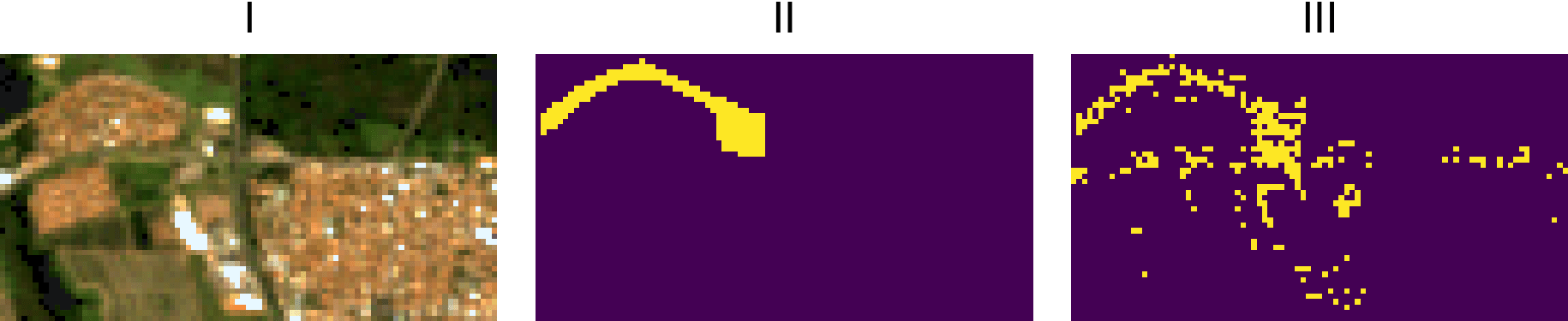}\caption{Results for Porto Ferreira, SP (3540705)}\end{figure}

\begin{figure}\centering\includegraphics[width=1\linewidth]{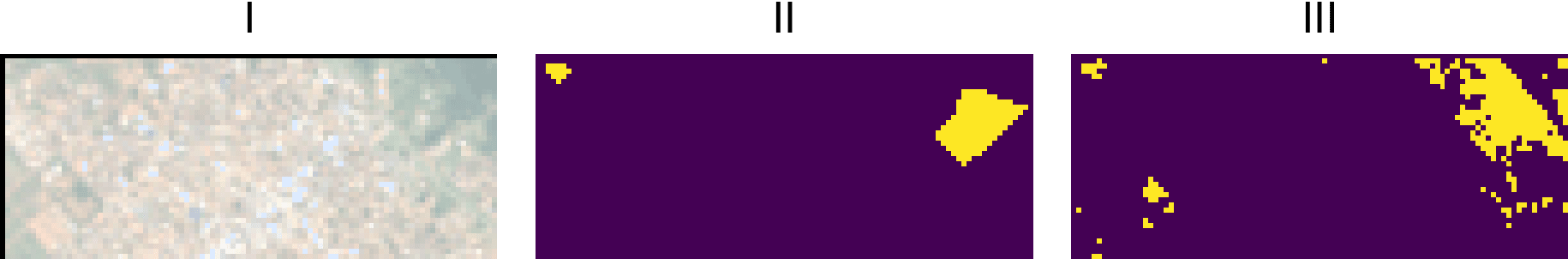}\caption{Results for Presidente Epitácio, SP (3541307)}\end{figure}

\begin{figure}\centering\includegraphics[width=1\linewidth]{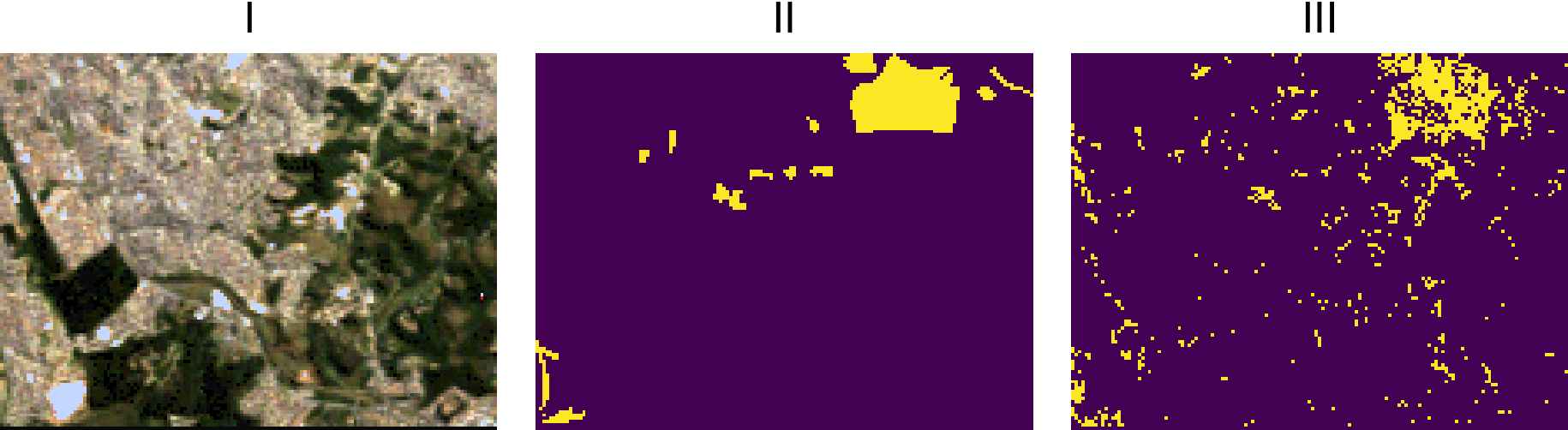}\caption{Results for Ribeirão Pires, SP (3543303)}\end{figure}

\begin{figure}\centering\includegraphics[width=1\linewidth]{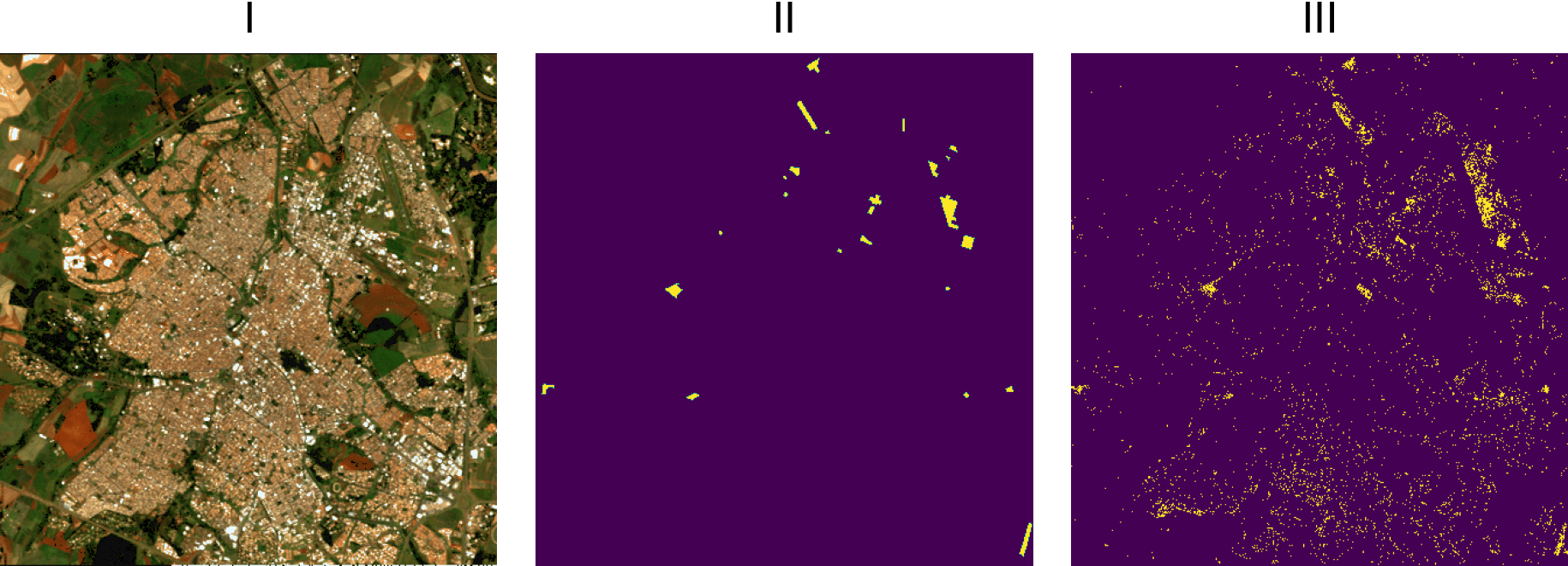}\caption{Results for Ribeirão Preto, SP (3543402)}\end{figure}

\begin{figure}\centering\includegraphics[width=1\linewidth]{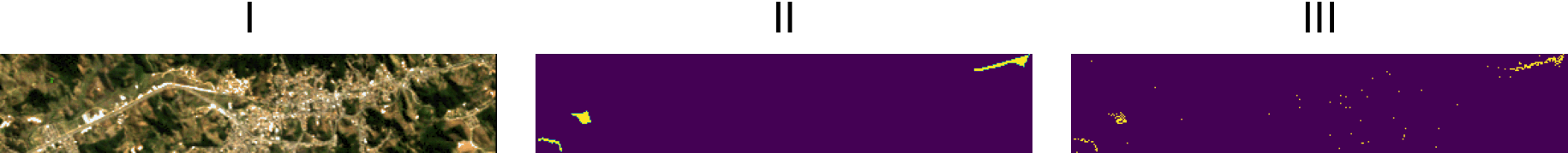}\caption{Results for Rio Bonito, RJ (3304300)}\end{figure}

\begin{figure}\centering\includegraphics[width=1\linewidth]{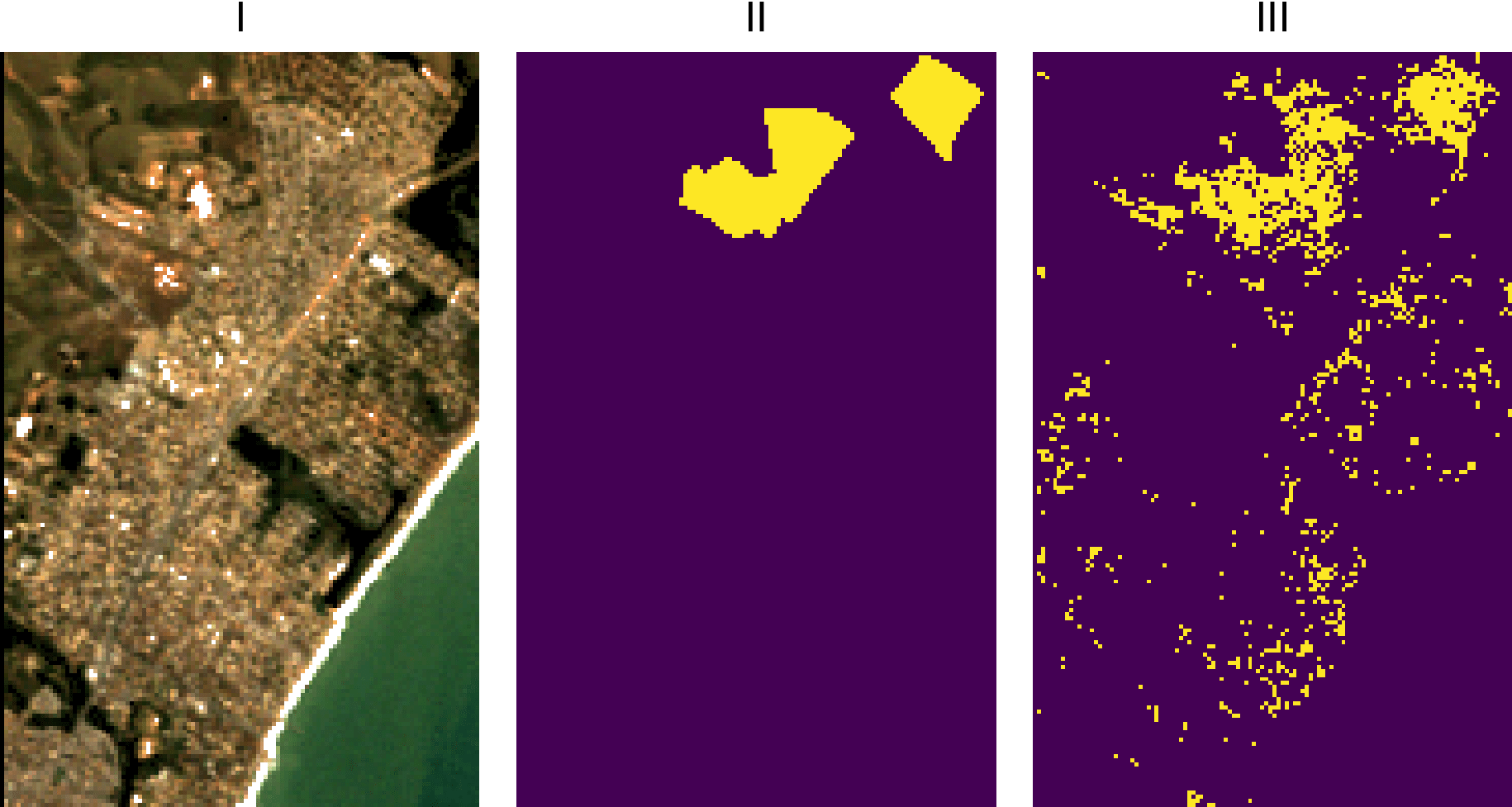}\caption{Results for Rio Das Ostras, RJ (3304524)}\end{figure}

\begin{figure}\centering\includegraphics[width=1\linewidth]{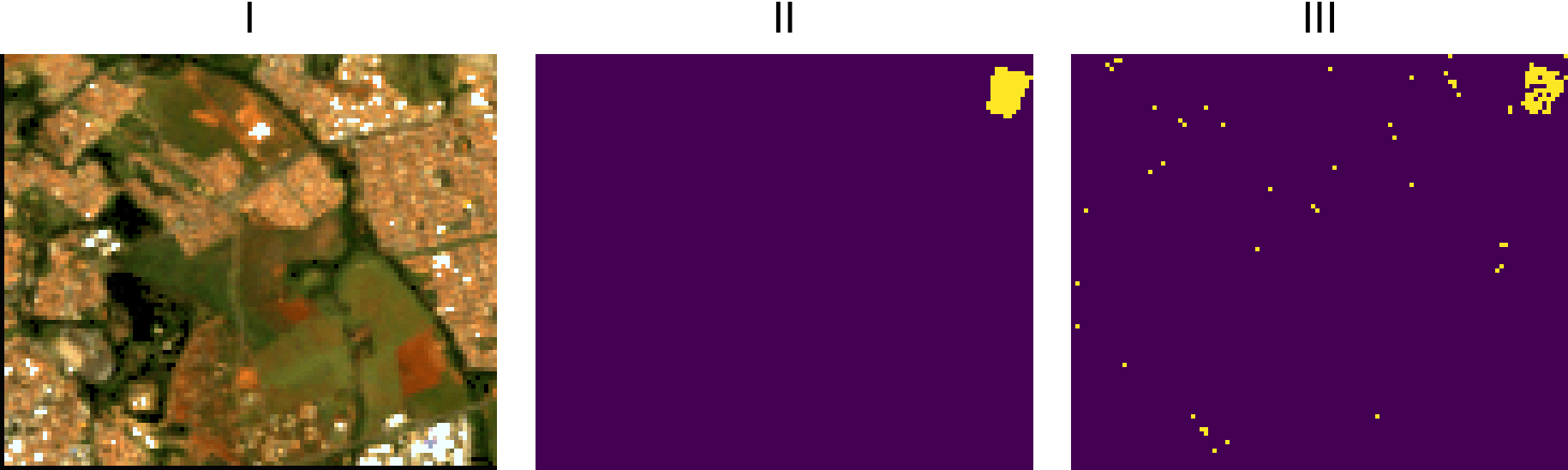}\caption{Results for Santa Bárbara D'Oeste, SP (3545803)}\end{figure}

\begin{figure}\centering\includegraphics[width=1\linewidth]{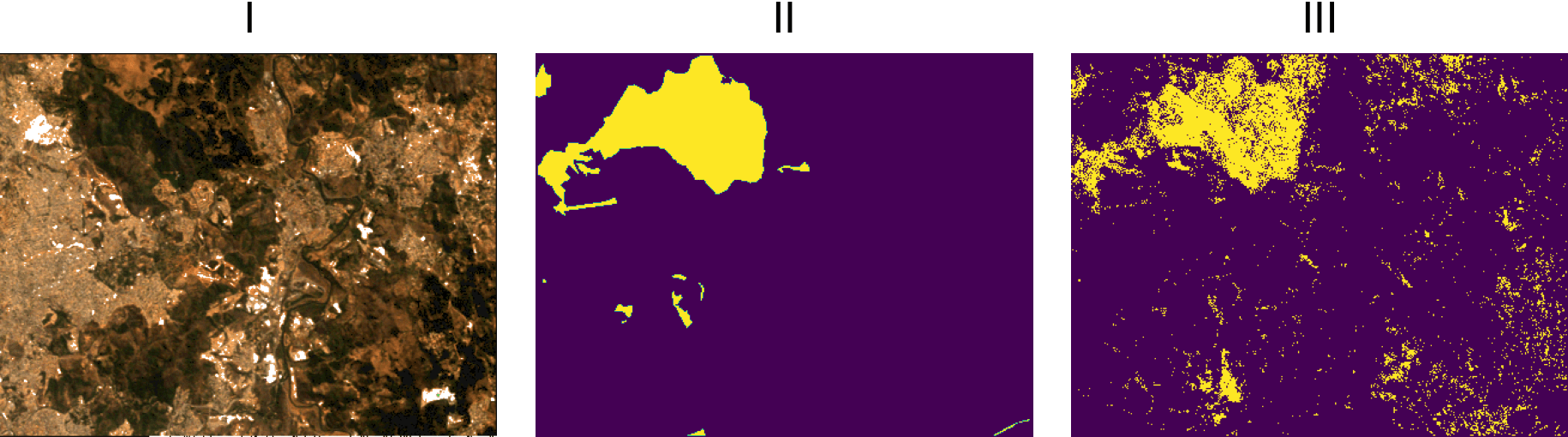}\caption{Results for Santa Luzia, MG (3157807)}\end{figure}

\begin{figure}\centering\includegraphics[width=1\linewidth]{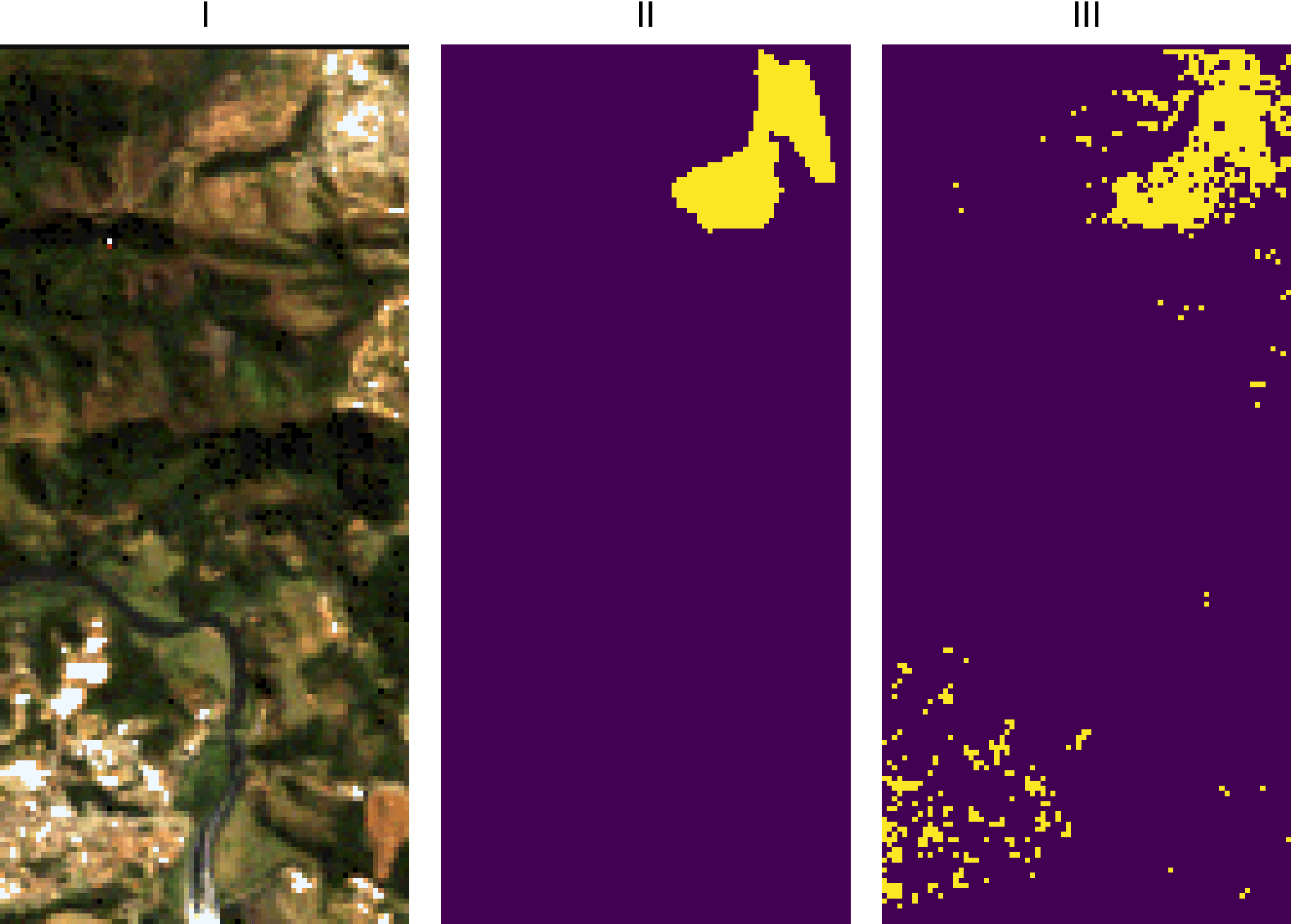}\caption{Results for Santana De Parnaíba, SP (3547304)}\end{figure}

\begin{figure}\centering\includegraphics[width=1\linewidth]{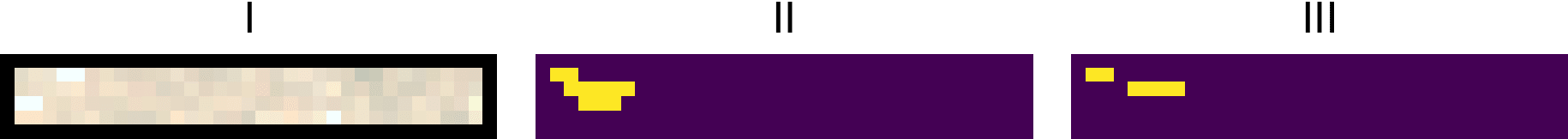}\caption{Results for Severínia, SP (3551900)}\end{figure}

\begin{figure}\centering\includegraphics[width=1\linewidth]{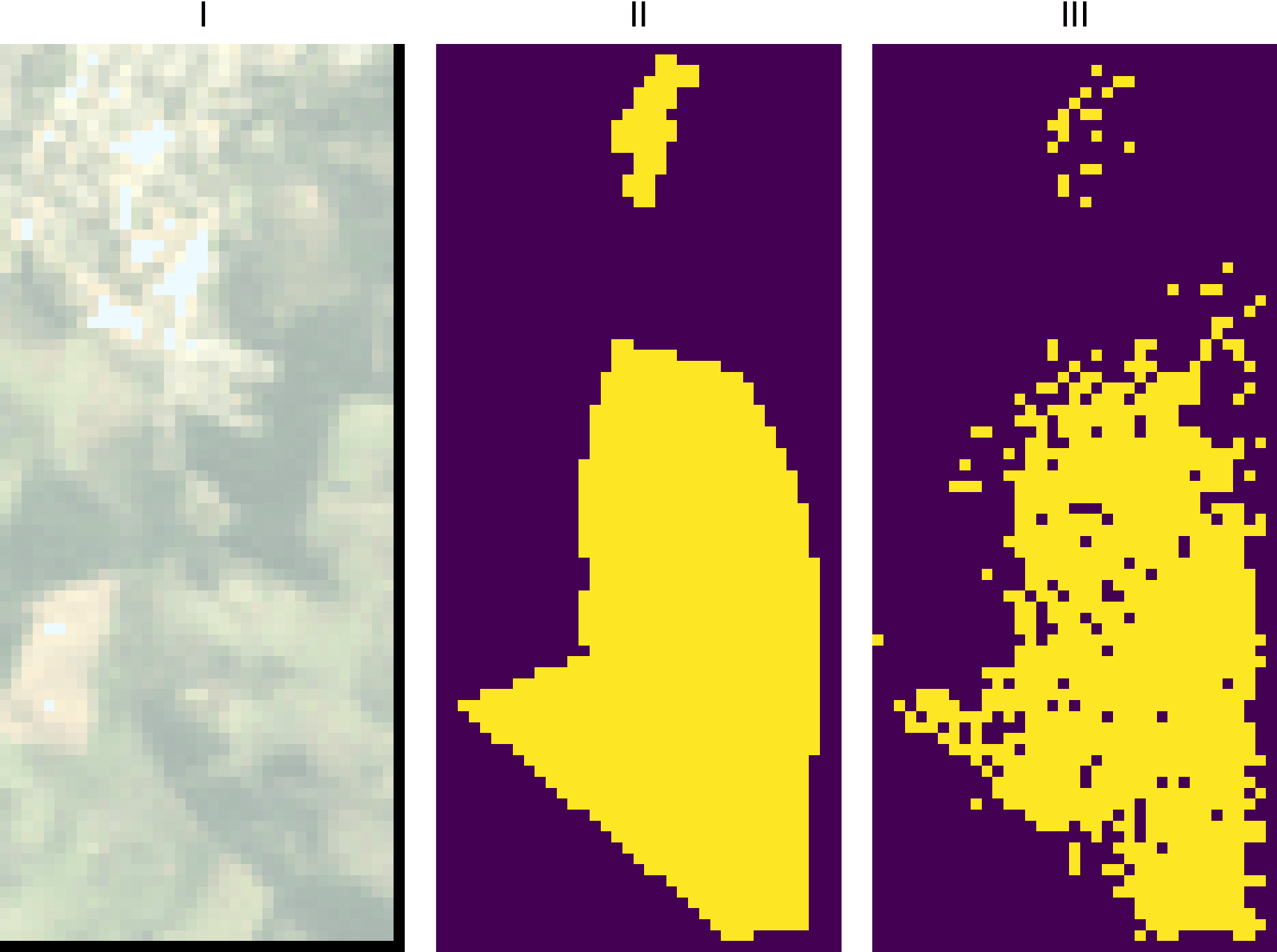}\caption{Results for Silva Jardim, RJ (3305604)}\end{figure}

\begin{figure}\centering\includegraphics[width=1\linewidth]{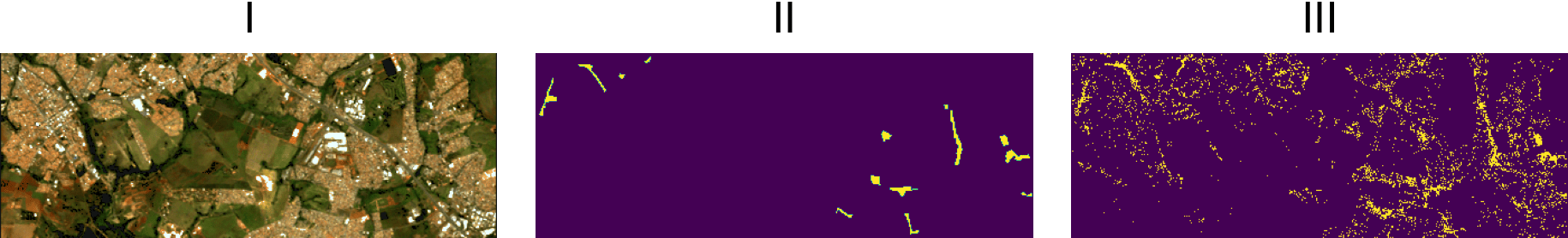}\caption{Results for Sumaré, SP (3552403)}\end{figure}

\begin{figure}\centering\includegraphics[width=1\linewidth]{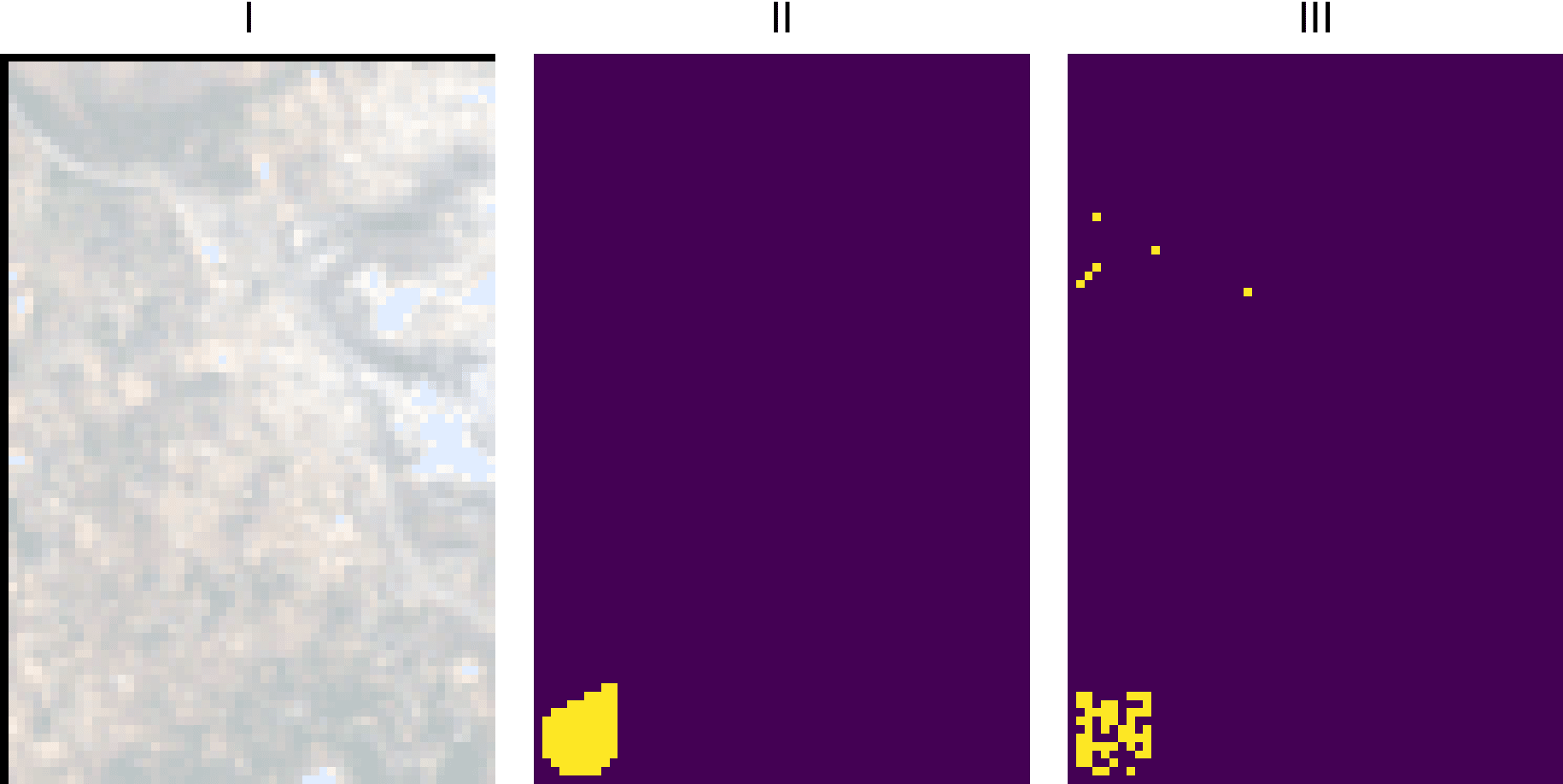}\caption{Results for São José Da Lapa, MG (3162955)}\end{figure}

\begin{figure}\centering\includegraphics[width=1\linewidth]{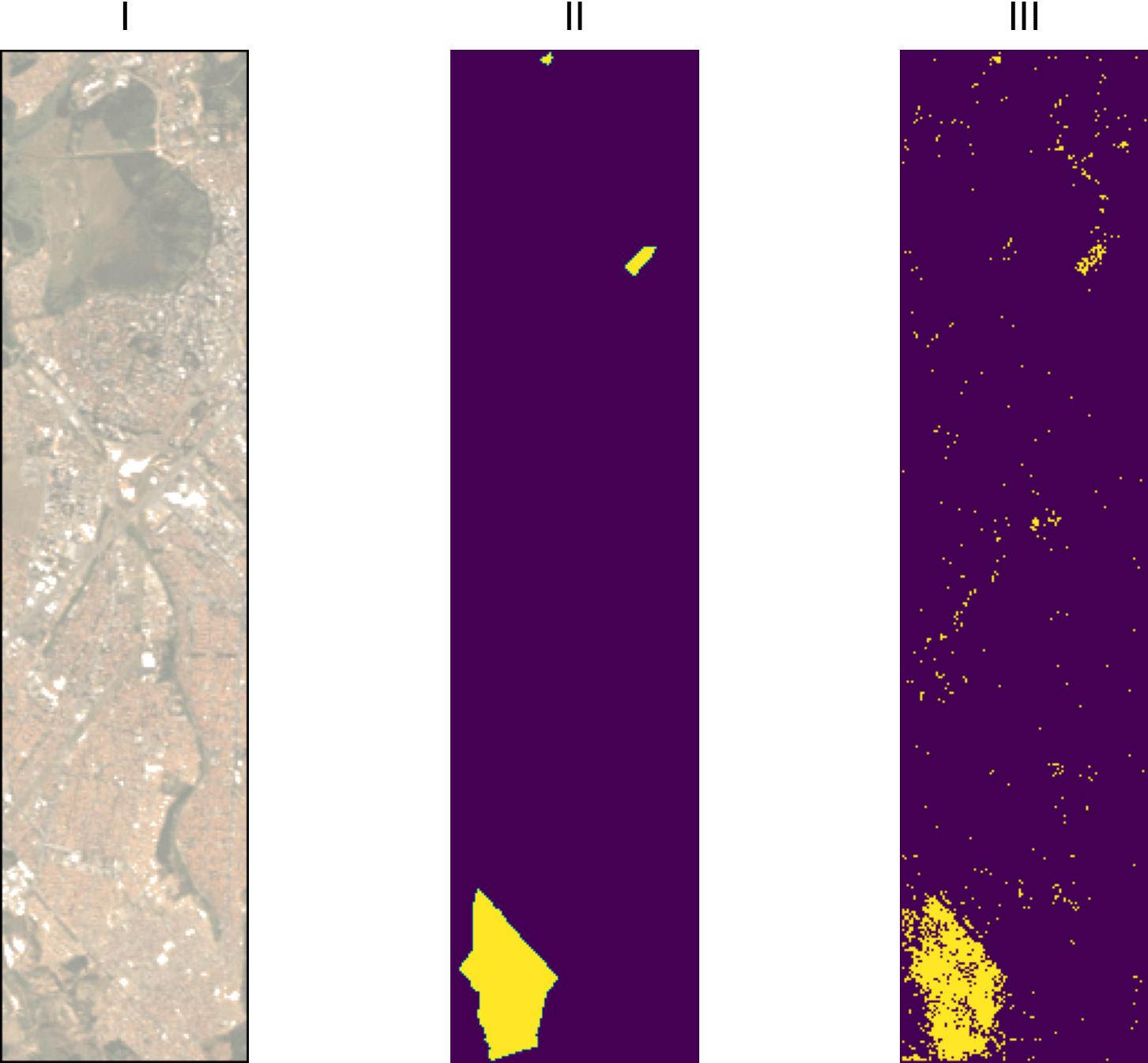}\caption{Results for São José Dos Campos, SP (3549904)}\end{figure}

\begin{figure}\centering\includegraphics[width=1\linewidth]{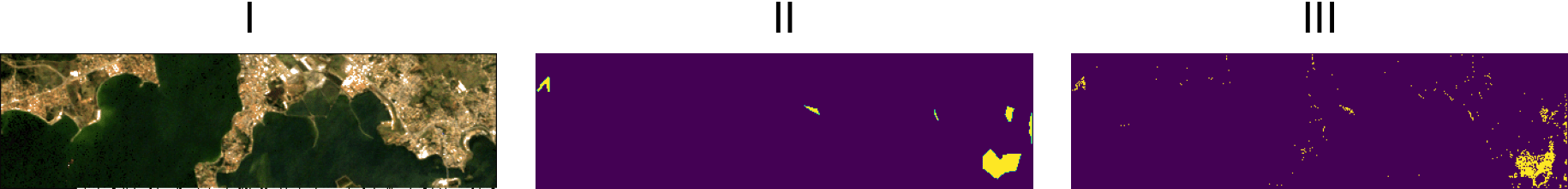}\caption{Results for São Pedro Da Aldeia, RJ (3305208)}\end{figure}

\begin{figure}\centering\includegraphics[width=1\linewidth]{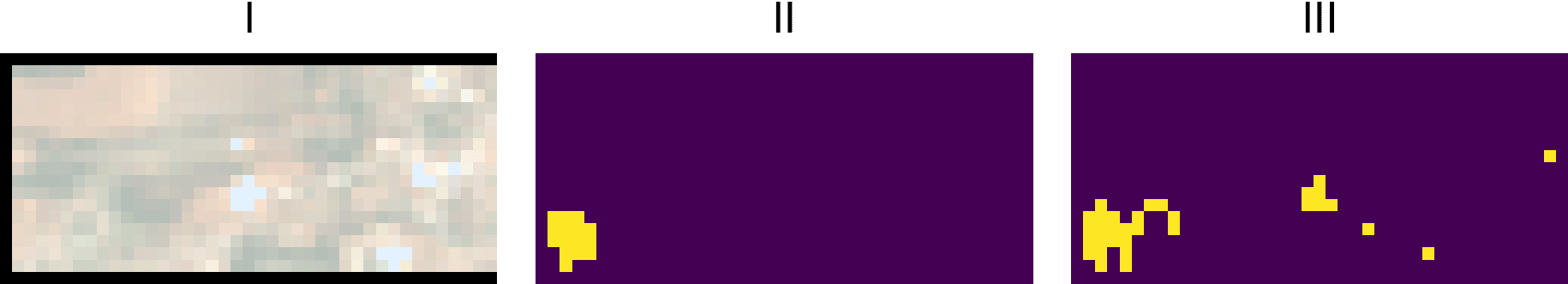}\caption{Results for Tabatinga, SP (3552700)}\end{figure}

\begin{figure}\centering\includegraphics[width=1\linewidth]{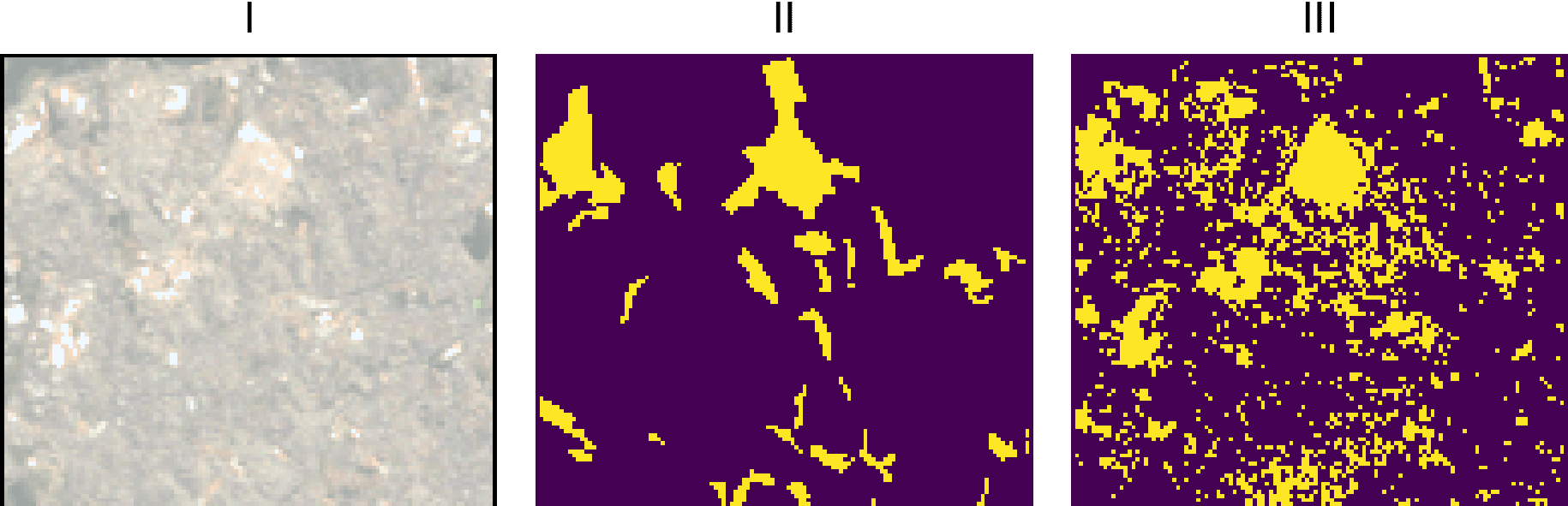}\caption{Results for Taboão Da Serra, SP (3552809)}\end{figure}

\begin{figure}\centering\includegraphics[width=1\linewidth]{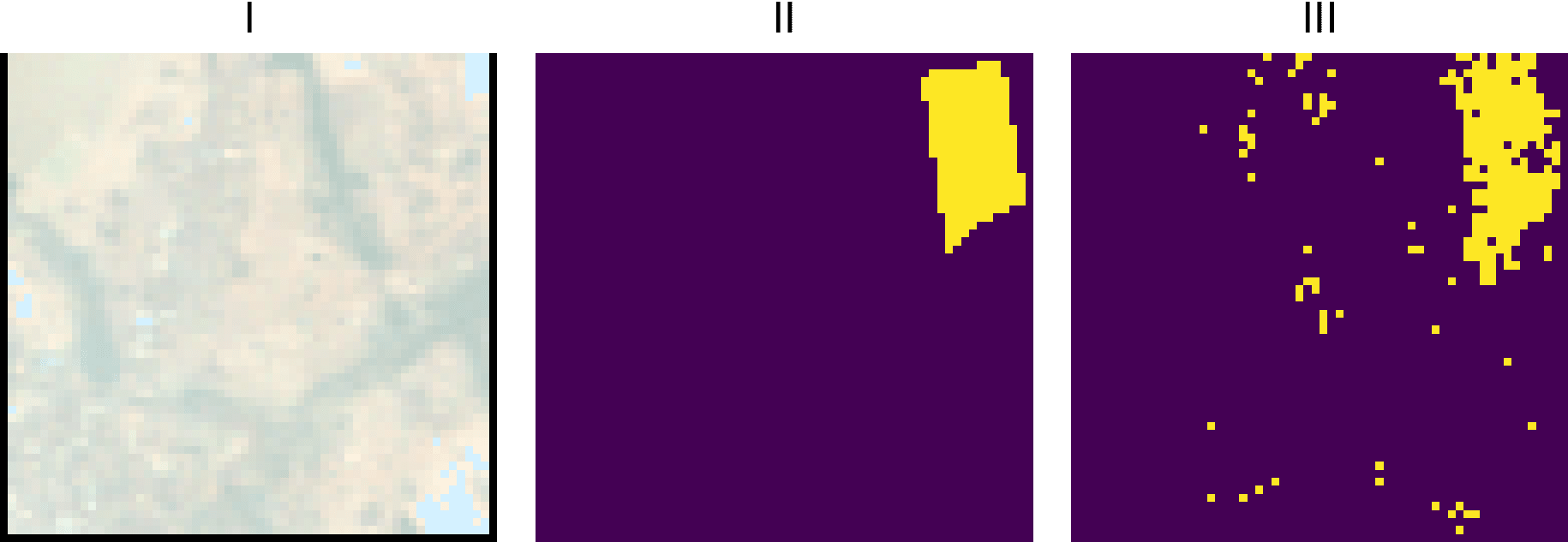}\caption{Results for Tanabi, SP (3553401)}\end{figure}

\begin{figure}\centering\includegraphics[width=1\linewidth]{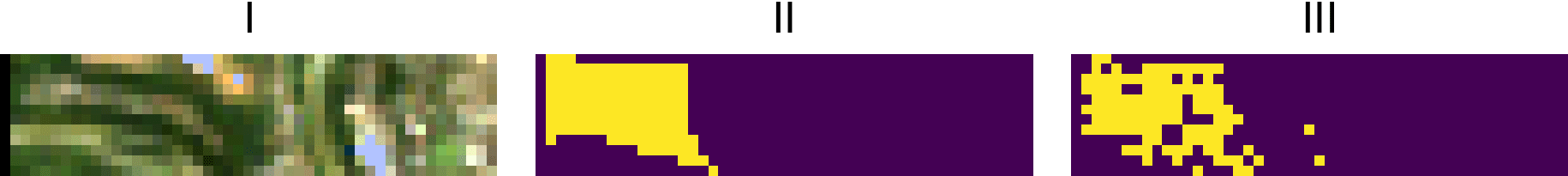}\caption{Results for Tangará, SC (4217907)}\end{figure}

\begin{figure}\centering\includegraphics[width=1\linewidth]{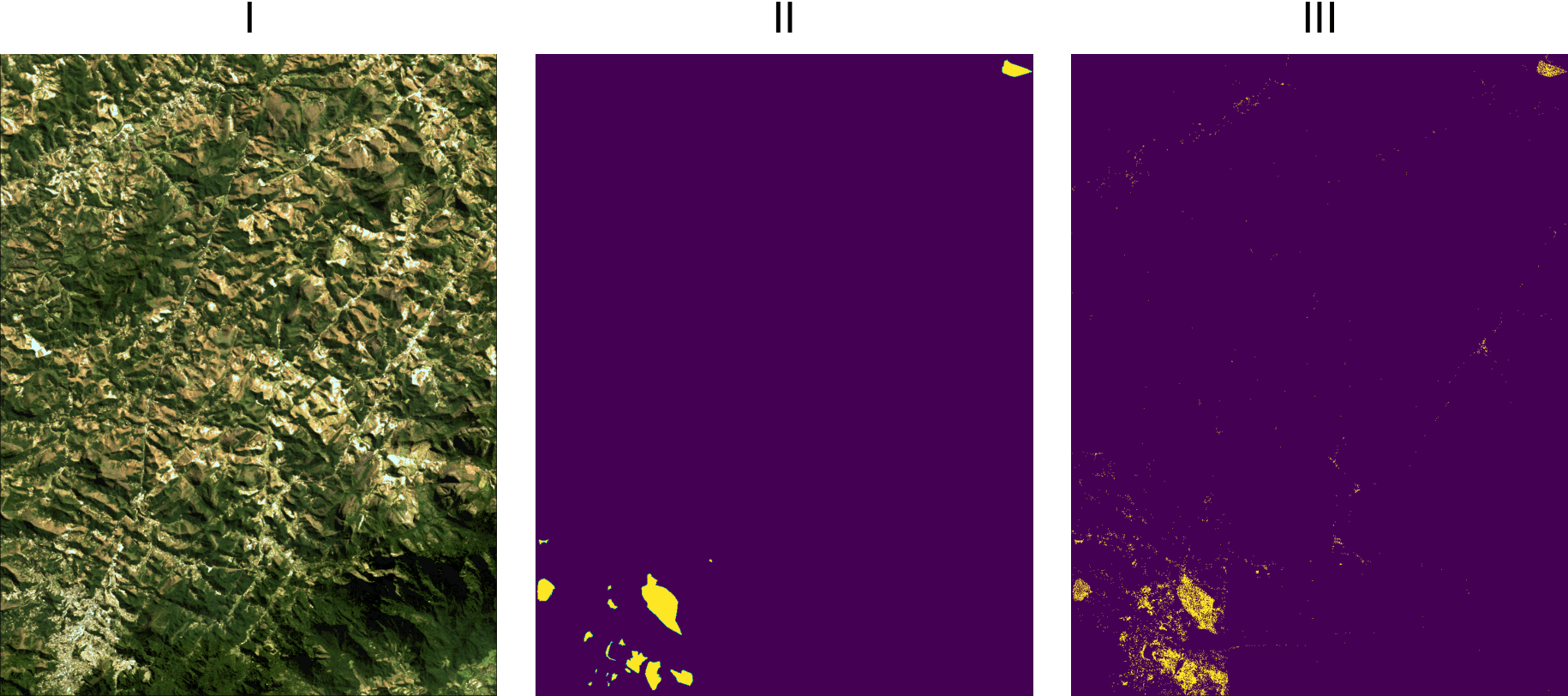}\caption{Results for Teresópolis, RJ (3305802)}\end{figure}

\begin{figure}\centering\includegraphics[width=1\linewidth]{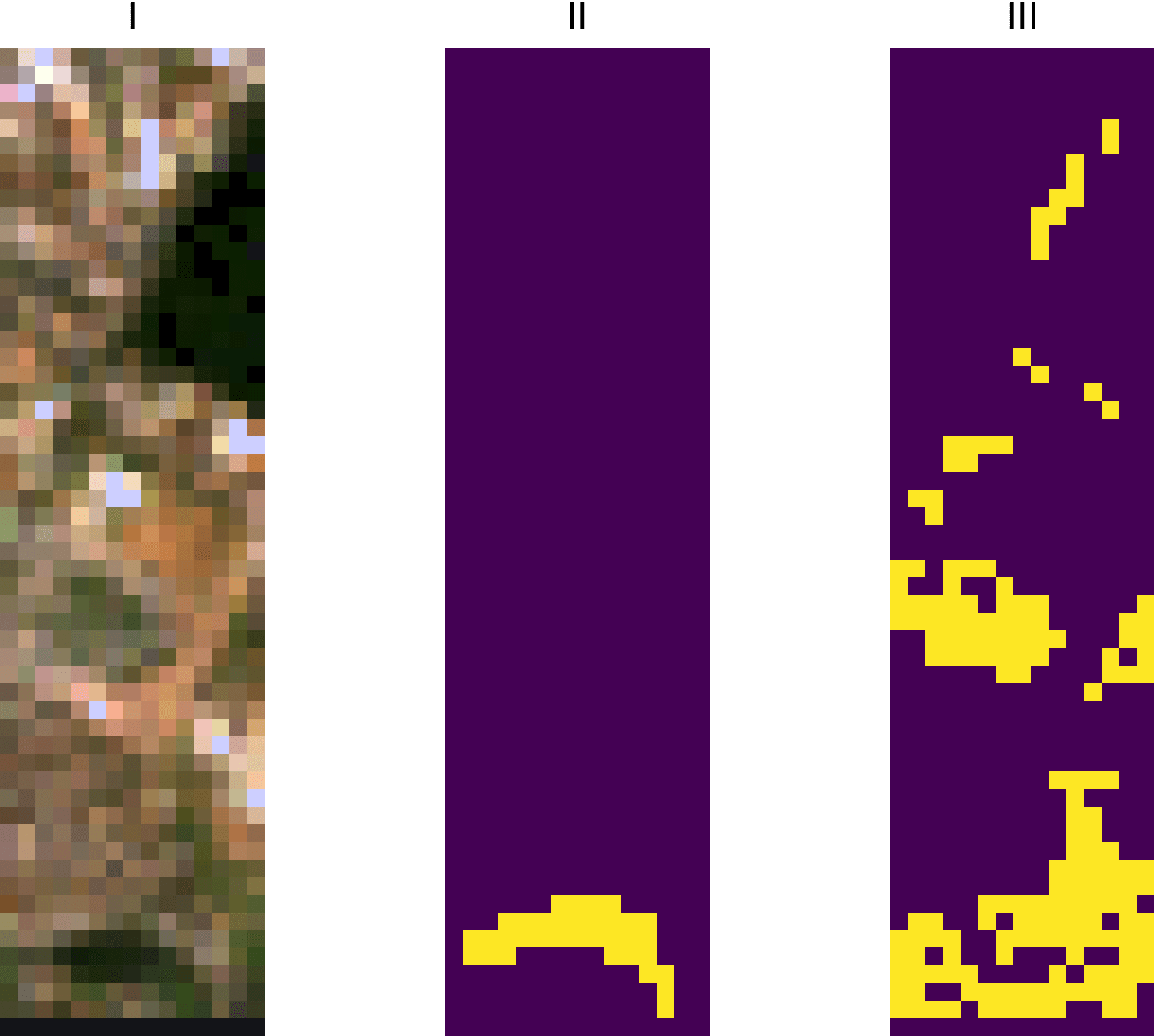}\caption{Results for Umuarama, PR (4128104)}\end{figure}

\begin{figure}\centering\includegraphics[width=1\linewidth]{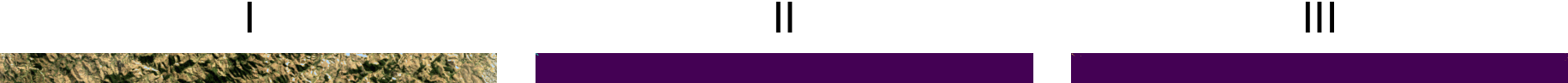}\caption{Results for Valença, RJ (3306107)}\end{figure}

\begin{figure}\centering\includegraphics[width=1\linewidth]{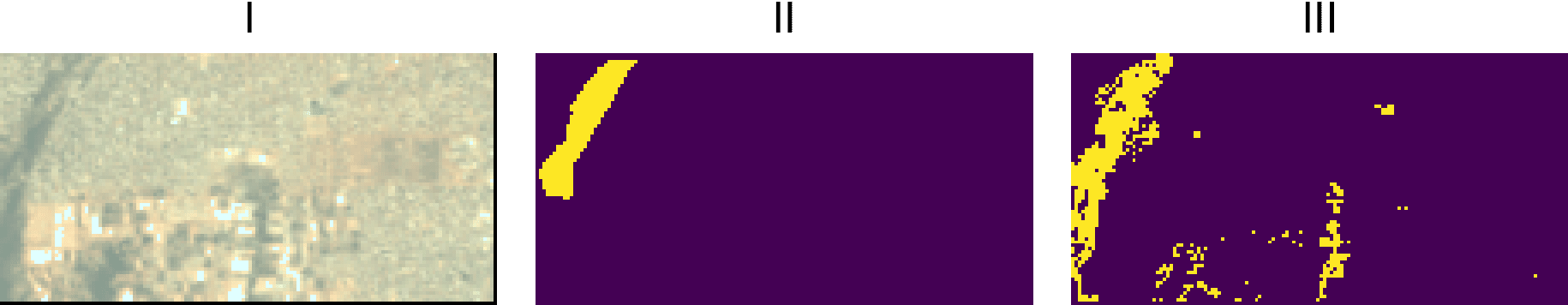}\caption{Results for Valparaíso De Goiás, GO (5221858)}\end{figure}

\begin{figure}\centering\includegraphics[width=1\linewidth]{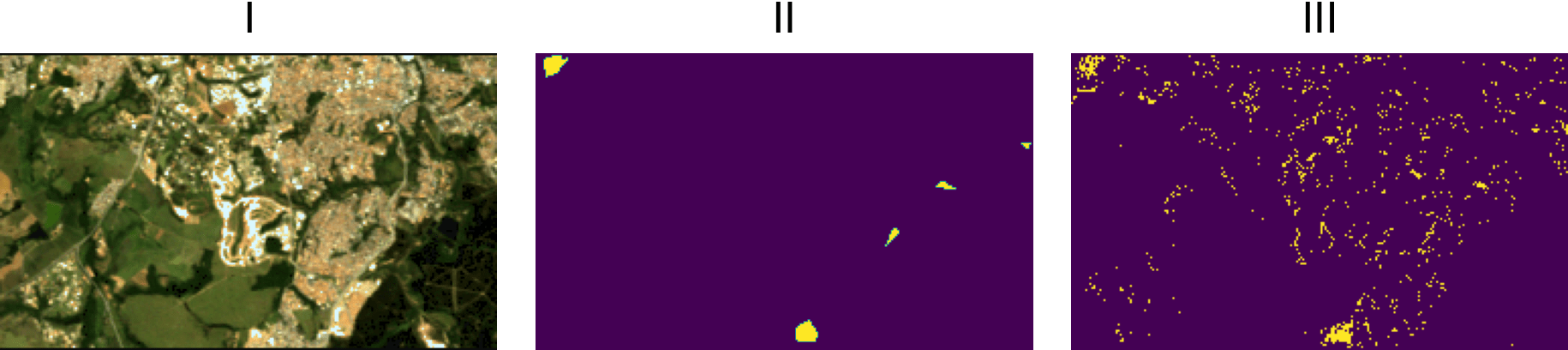}\caption{Results for Votorantim, SP (3557006)}\end{figure}

\begin{figure}\centering\includegraphics[width=1\linewidth]{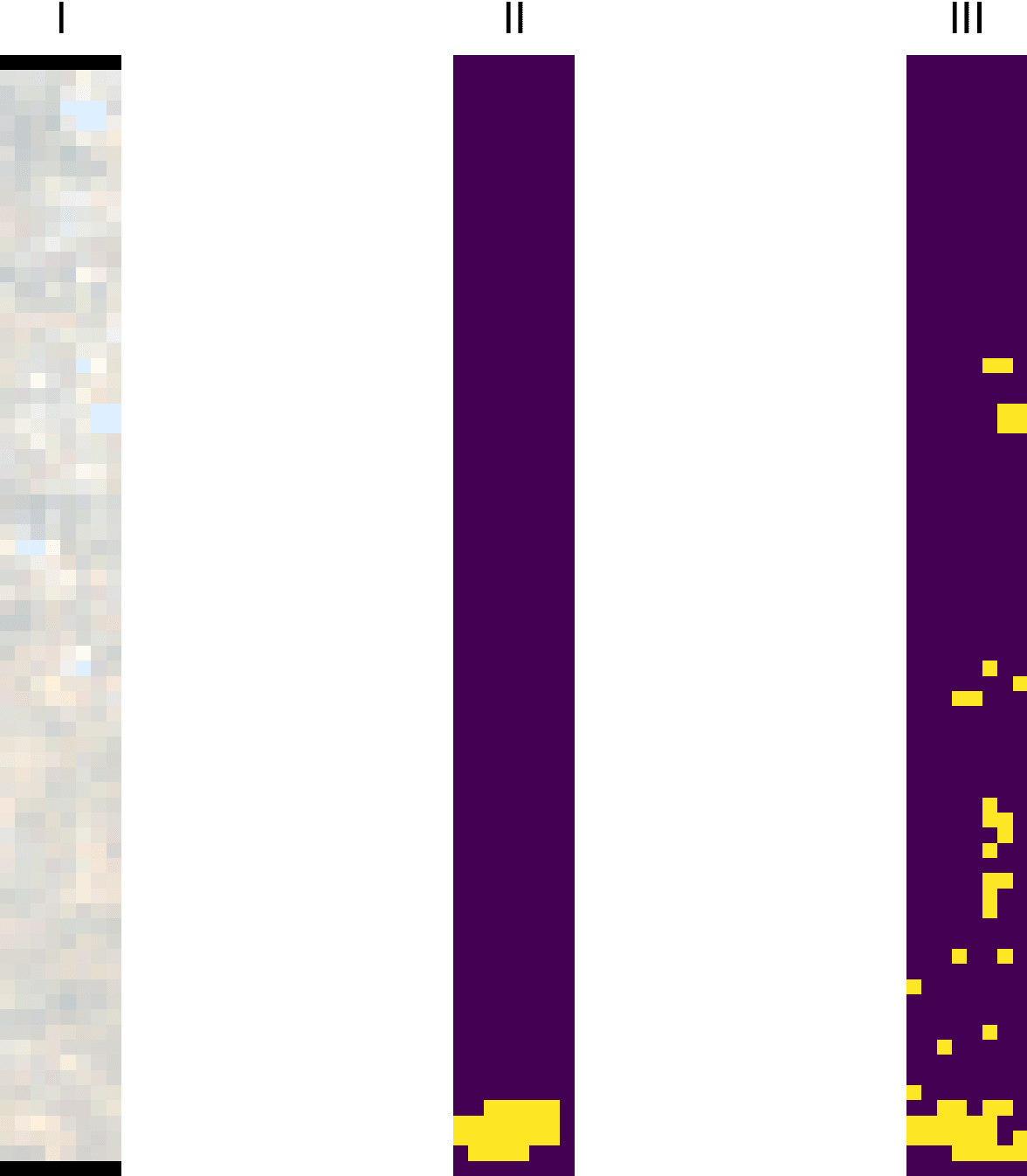}\caption{Results for Votuporanga, SP (3557105)}\end{figure}

\begin{figure}\centering\includegraphics[width=1\linewidth]{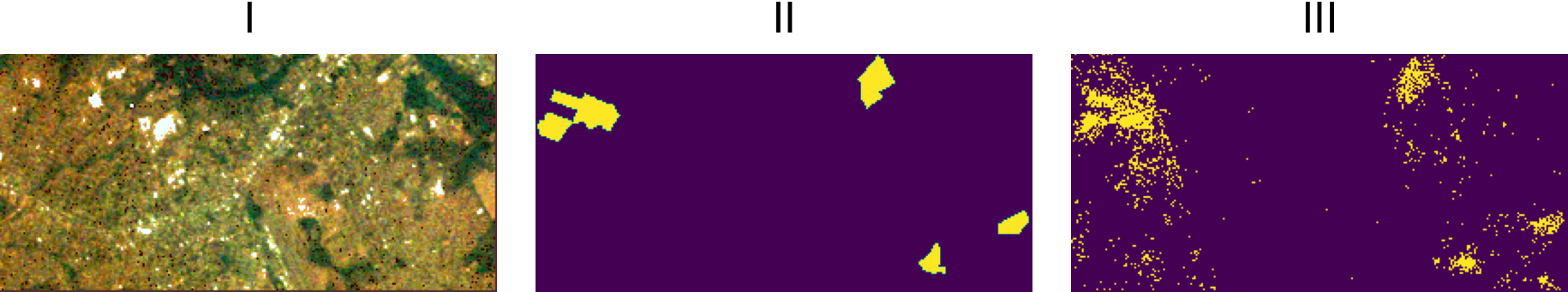}\caption{Results for Várzea Grande, MT (5108402)}\end{figure}

\begin{figure}\centering\includegraphics[width=1\linewidth]{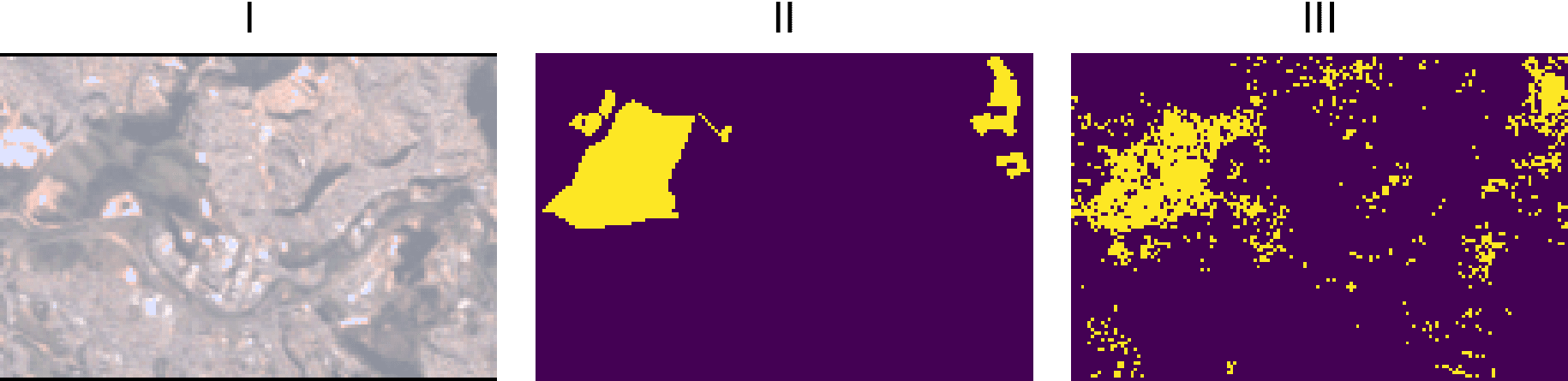}\caption{Results for Várzea Paulista, SP (3556503)}\end{figure}

\end{document}